\documentclass[10pt]{article} % For LaTeX2e
\usepackage[preprint]{tmlr}
\usepackage{graphicx}
\usepackage{float}
\usepackage[margin=1in]{geometry}
\usepackage{amsmath,amssymb,amsthm}
\usepackage{mathtools}
\usepackage{enumitem}
\usepackage{xcolor}

\usepackage{tikz}
\usetikzlibrary{calc,angles,quotes}
\usepackage{pgfplots}
\pgfplotsset{compat=1.18}
\pgfplotsset{
  every axis/.append style={
    font=\small,
    grid=major,
    grid style={gray!25},
    tick align=outside,
    title style={font=\normalsize, align=center},
    legend style={fill=none, draw=none, font=\scriptsize, legend cell align=left}
  },
  myblue/.style={blue, very thick},
  myred/.style={red, very thick, densely dashed},
  mygreen/.style={green!50!black, very thick, dashdotted},
  myorange/.style={orange, very thick, densely dotted}
}
\newtheorem{theorem}{Theorem}[section]
\newtheorem{lemma}[theorem]{Lemma}
\newtheorem{proposition}[theorem]{Proposition}
\newtheorem{corollary}[theorem]{Corollary}
\theoremstyle{definition}
\newtheorem{definition}[theorem]{Definition}
\newtheorem{example}[theorem]{Example}
\newtheorem{assumption}[theorem]{Assumption}
\theoremstyle{remark}
\newtheorem{remark}[theorem]{Remark}

\usepackage{amsmath,amsfonts,bm}

\def\eqref#1{equation~\ref{#1}}
\def\1{\bm{1}}

\DeclareMathAlphabet{\mathsfit}{\encodingdefault}{\sfdefault}{m}{sl}
\SetMathAlphabet{\mathsfit}{bold}{\encodingdefault}{\sfdefault}{bx}{n}

\newcommand{\R}{\mathbb{R}}
\newcommand{\E}{\mathbb{E}}

\newcommand{\cF}{\mathcal{F}}
\newcommand{\cK}{\mathcal{K}}
\newcommand{\cS}{\mathcal{S}}
\newcommand{\cN}{\mathcal{N}}

\newcommand{\ip}[2]{\langle #1,\,#2\rangle}
\newcommand{\norm}[1]{\lVert #1\rVert}
\newcommand{\dist}{\operatorname{dist}}

\usepackage{hyperref}
\usepackage{url}

\title{Overlooked Tangential Dilemma in Continual Learning: Stability--Plasticity Dilemma in Projection and Regularization Methods}
\author{\name Htet Myat Thant Sin \email timtsinn@gmail.com \\ \addr The University of Hong Kong \AND Jing Wang \email jing.wang@greenwich.ac.uk \\ \addr University of Greenwich \AND Atsushi Suzuki\thanks{corresponding author} \email atsushi.suzuki.rd@outlook.com \\ \addr The University of Hong Kong}

\def\month{MM}  % Insert correct month for camera-ready version
\def\year{YYYY} % Insert correct year for camera-ready version
\def\openreview{\url{https://openreview.net/forum?id=XXXX}} % Insert correct link to OpenReview for camera-ready version

\begin{document}
\usetikzlibrary{arrows.meta}
\maketitle

\begin{abstract}
Continual learning aims to balance the dilemma between stability, retaining the knowledge learnt through previous tasks, and plasticity, performing well on new tasks. However, while existing continual learning methods primarily rely on projection or regularization, their inherent limitations have not been quantitatively characterized. Based on our novel decomposition of the stability–plasticity dilemma into tangential and normal components, this paper shows that projection-based and regularization-based methods cannot address the tangential component of the dilemma, which has been overlooked by existing literature. Specifically, our novel theorems identify the cause of performance loss, by quantifying the normal dilemma in terms of the orthogonality of two tasks and the tangential dilemma in terms of the Lipschitz constant of the old task loss defined on the anchor on which projection and regularization are defined. Furthermore, we characterize how these quantities affect the way the learning schedule controls the stability–plasticity dilemma.
Our unified analysis framework based on the tangential-normal decomposition provides a geometric insight into continual learning, regarding what in the stability-plasticity dilemma can be mitigated and what persists.
\end{abstract}

\section{Introduction}
\label{sec:introduction}

\textbf{Continual learning} aims to enable a model to acquire new knowledge over a sequence of tasks while retaining knowledge acquired from previous tasks. Attempting to achieve both objectives simultaneously gives rise to the \textbf{stability-plasticity dilemma} \citep{mermillod2013}, that is, a model must be sufficiently stable to preserve its performance on previous tasks (anchor tasks) and yet sufficiently plastic to learn the tasks that it is currently learning (current task). These two requirements can conflict. If the model updates in an insufficiently constrained manner when learning its current task, it may suffer from \textbf{catastrophic forgetting}, a phenomenon where its performance on anchor tasks deteriorates substantially \citep{french1999, mccloskey1989}. Conversely if updates are overly constrained to preserve previous knowledge, then the model may struggle to learn new tasks. Understanding continual learning therefore requires not only explaining forgetting, but also characterizing the stability-plasticity dilemma. 

A range of methods have been proposed to address this dilemma, and the two major families are \textbf{gradient projection methods} and \textbf{regularization methods}. Gradient projection methods \citep{farajtabar2020, saha2021} restrict updates on a new task through projection to reduce interference with the previous tasks by removing or constraining gradient components along directions associated with previously learned tasks. On the other hand, regularization methods \citep{kirkpatrick2017, zenke2017, aljundi2018} penalize changes to parameters considered important for previous tasks, discouraging updates that may damage previously acquired knowledge. These methods, while different in mechanism, share the objective of controlling how learning a new task affects performance on previous tasks. However, they are generally studied using different mathematical formulations, which makes it difficult to compare their theoretical properties and to understand whether the same principles govern forgetting across both families of methods. A common mathematical framework is therefore needed to study their relationship and characterize the conditions under which previous-task performance can be preserved while learning new tasks.

To address this gap, we develop a \textbf{unified framework} that allows gradient-projection and regularization methods to be analyzed within the same mathematical setting. We consider a two-task scenario: one anchor task and a current task. Let $\theta$ denote the model parameters and $f_A(\theta)$ the loss on the anchor task. We define the anchor set $\mathcal{F}$ as the set of parameter values for which the anchor-task loss is acceptable.  In this setting, we express a model update as a gradient step on the current task combined with a stability term that pulls the parameters towards their projection onto $\mathcal{F}$. This formulation captures the shared
structure of the two method families: projection methods restrict updates relative to the anchor set, whereas regularization methods penalize deviations from it. Under suitable assumptions, both can be recovered as special cases of the same update scheme. More importantly, this common formulation allows us to examine how different updates affect previous-task performance using the same analysis, rather than treating the two method families separately. 

This perspective reveals that forgetting can be decomposed in two distinct ways. The idea of decomposing a quantity of interest into components is also used to study tradeoffs that occur in other areas, for example, in ``refusal and over-refusal tradeoff" in language learning models \citet{arditi2024}, where the decomposition clearly distinguishes which component mattered the most. In our formulation, for an anchor parameter $\theta_A\in \mathcal{F}$, the change in anchor-task loss can be decomposed into the following two components (also see Figure \ref{fig:decomposition})

$$
    f_A(\theta_t)-f_A(\theta_A) = \underbrace{f_A(\theta_t)-f_A(\Pi_{\mathcal{F}}(\theta_t))}_\text{normal forgetting}
    +\underbrace{f_A(\Pi_{\mathcal{F}}(\theta_t))-f_A(\theta_A)}_\text{tangential forgetting}$$

where $\Pi_{\mathcal{F}}(\theta_t)$ denotes the projection of the current parameters onto the anchor set. The first component corresponds to \textbf{normal forgetting}, which arises when the model moves away from the anchor set, and the second corresponds to \textbf{tangential forgetting}, which occurs when the projection moves within the anchor set. This distinction highlights an important limitation of controlling the model’s distance from previous-task solutions: remaining within the anchor set does not necessarily mean that previous-task performance is preserved. This is important because existing methods attribute their empirical errors primarily to approximation error in the projection or the regularization term, while assuming throughout that the anchor set is a linear subspace, so that the tangential forgetting, defined on the anchor set, would never be considered as an error source \citep{bennani2020,farajtabar2020,saha2021,wang2021}. Even when normal forgetting is eliminated or controlled, tangential forgetting may still occur if the anchor-task loss varies within the set. To characterise these two sources of forgetting, we introduce two quantities. The \textbf{normal interference level} $\epsilon$ measures the adverse component of the current-task gradient along the residual, while the \textbf{tangential Lipschitz constant} $L_A^\mathcal{F}$ measures how much the anchor-task loss can vary along the anchor set. Together, they allow us to quantify the contributions of normal and tangential interference to forgetting and to the stability–plasticity trade-off.

In summary, our paper makes three contributions, as outlined below:
\begin{enumerate}
\item \textbf{Identification of a new source of forgetting.} We identify tangential forgetting as a distinct source of catastrophic forgetting that can persist even when normal forgetting is eliminated or controlled in existing methods using projection and regularization. Using the unified framework, we decompose the change in anchor-task loss into normal and tangential components, showing why controlling displacement from the anchor set alone is insufficient to guarantee the preservation of anchor-task performance. 
\item \textbf{Formalization and Sharp Characterization of the Stability-plasticity Dilemma} We formalize the stability-plasticity dilemma for two major families of methods in continual learning. For a decaying regularization schedule, we were able to characterize the dilemma into four distinct cases: no dilemma, normal dilemma, tangential dilemma, and full dilemma. We then quantified the dilemma normal interference level $\epsilon$, the tangential Lipschitz constant $L_A^\mathcal{F}$, the projection distance limit $\delta_{\text{tang}}$ with the help of the tangential-normal decomposition. More specifically, for the affine cases, we show more precise or exact results: we establish $\alpha = 1/2$ as the sharp threshold separating regimes with decaying and non-decaying forgetting. We also derive the exact Pareto frontier between forgetting and gradient norm at every iterate.
\item \textbf{Quantifying the costs of normal and tangential interference.} We derive clear limits on the extent to which forgetting can be mitigated and the performance on current tasks induced by positive normal interference. Using the decomposition and quantities introduced by the framework, we quantified the costs by the normal interference level $\epsilon$, the tangential lipschitz constant $L_A^\mathcal{F}$, the projection distance limit $\delta_{\text{tang}}$, which clarifies the extent to which existing projection and regularization methods would be effective in continual learning. 
\end{enumerate}

\section{Related Work}
\label{sec:related-work}

This paper focuses on two families of methods, gradient projection and regularization, that regulate parameter updates to address forgetting and mitigate the stability-plasticity dilemma. Other approaches, such as replay-based methods that store or synthesize past data
\citep{lopez2017,chaudhry2019}, and architecture-based methods that allocate a model capacity per task
\citep{rusu2016} address forgetting through different mechanisms and fall outside the scope of this paper.

% There are various methods on the algorithmic literature of continual learning. In this paper, however, we primarily only consider the gradient-projection family and the regularization family.

\subsection{Gradient-projection Methods}
Gradient projection methods mitigate catastrophic forgetting in continual learning by projecting new task gradients onto the orthogonal complement of the anchor subspace. Existing methods include Orthogonal Gradient Descent \citep{farajtabar2020}, Gradient Projection Memory \citep{saha2021}, and null-space successors that build the projection from a feature covariance \citep{wang2021}, a shared low-rank null space \citep{kong2022}, a common null space of past gradients \citep{gpcns2024}, or a gradient-space split of LoRA adapters \citep{splitlora2025}. These methods by construction require the projection to be orthogonal because it ensures zero interference on the anchor subspace. As a result, existing work typically attribute the occurrence of forgetting in experiments to the approximation error of the projection, for example in Gradient Projection Memory or Orthogonal Gradient Descent\citep{farajtabar2020,saha2021}. The methods also assume that the anchor task loss is constant on the anchor subspace.

Regarding the stability-plasticity tradeoff, existing works usually provide results that are specific to their own algorithms. For example, AdNS \citep{kong2022} proves separate stability and plasticity bounds, but in terms of its null-space rank, so a larger rank improves plasticity at the cost of stability; SplitLoRA \citep{splitlora2025} splits the update into a stability loss and a plasticity loss and balances the two over a rank parameter, but its bounds are tied to the rank parameter of the specific method. On the other hand, Bennani et al.~\citep{bennani2020} prove that OGD with unlimited memory retains previous tasks exactly in the NTK setting, and Doan et al.~\citep{doan2021} introduce the NTK overlap matrix, the cosines between task feature spans, and bound forgetting by it. The linear-representation hypothesis models project onto linear directions inside the model's activation space, so the tradeoff results were rephrased in terms of its own choice of directions \citep{park2024,elhage2022,marks2023}. Hence, in most cases, although the dilemma itself is method-agnostic, attempts in previous studies remain largely method-specific. 

Prior studies hint at the feasibility of decomposing forgetting into normal forgetting and tangential forgetting. Methods such as OWM \citep{zeng2019}, TRGP \citep{lin2022trgp}, and covariance-based null-space methods \citep{wang2021,kong2022}, split the \emph{gradient} across a core and a residual \emph{linear} subspace, and TRGP observes that the projection of the weights onto the old-task subspace is frozen \citep{lin2022trgp}. By freezing updates along the directions normal to the anchor set, these approaches implicitly isolate and eliminate normal forgetting, implying that if forgetting does occur, then it may happen within the anchor set itself, that is tangential forgetting. However, to the best of our knowledge, these methods still assume that the anchor task loss is constant on the anchor subspace, so they do not consider tangential forgetting as part of their problem setting and still attribute the occurrence to the approximation error of the projection. 

While the projection being orthogonal is the defining algorithmic feature for these prior works, the understanding of the relationship between the stability-plasticity dilemma and the orthogonality of the projection remains a gap. To fill the gap, rather than choosing the orthogonality as an explicit part of the algorithm, our paper instead considers it as a condition which is related to the dilemma. We also quantify the forgetting cost when this orthogonality is violated, but also extend the analysis to the tangential forgetting setting.

\subsection{Regularization methods}

Regularization methods address forgetting by adding a soft pull toward a previous iterate, penalizing displacement from it. Because these methods typically pull to a previously iterated point, they are also called pull-to-point regularizers. Elastic Weight Consolidation \citep{kirkpatrick2017}, Synaptic Intelligence \citep{zenke2017}, and Memory Aware Synapses \citep{aljundi2018} are importance-weighted pull-to-point regularizers: they penalize distance from the single previous iterate, so the set of parameters that preserve the previous task is approximated by a point and never made explicit.

A common feature in these regularization methods is that they make the schedule either increasing or constant \citep{levinstein2025, caidiakonikolas2025}, which is related to the formulation of the anchor set as a single point. Because they only apply the pull to the previous iterate, their pull resists motion in every direction away from the previous iterate. However, such a pull cannot differentiate between the directions along which the previous task is preserved and the directions in which new task could move freely. Consequently, the pull may therefore make the update too slow, so these methods usually set the schedule constant or increasing to ensure current task convergence. The pull-to-point also reportedly reduces forgetting but does not eliminate it \citep{kirkpatrick2017,zenke2017,aljundi2018}. More recent works on regularization methods such as \citep{li2025} consider a pull towards an anchor subspace rather than a point, so that the schedule need not be non-decreasing.

Alternatively, other existing works adopt moving-anchor formulation, that is, they constantly change the point to pull, but this is also a consequence of only considering a pull to a point. Notably, such works are Li et al.~\citep{li2024}, which gives an exact forgetting-intransigence decomposition, Zhao et al.~\citep{zhao2024} which characterize the optimal matrix-valued regularizer, Levinstein et al.~\citep{levinstein2025} which prove an $\Omega(1/k)$ lower bound attained by an increasing schedule, and Cai and Diakonikolas~\citep{caidiakonikolas2025} which prove that any constant regularization leaves forgetting non-vanishing. As previously stated, because these works only consider a pull towards one point, if the anchor does not constantly change, every pull will be concentrated towards a point, so they risk the current task not converging. 

In contrast to existing works, our setting adopts a fixed set for the anchor set, where it needs not be just a point. This therefore allows us to consider the decaying schedule.

\section{Our Unified Framework}
\label{sec:framework}

\subsection{The Setting}
Throughout, $V$ is a finite-dimensional real Euclidean space with inner product $\ip{\cdot}{\cdot}$ and norm $\norm{\cdot}$. We work in a two task setting, with a current task and an anchor task. The current task is what we wish to learn, and the anchor task can be thought of as the learned task, for which we want to maintain its learned state, while learning the current task. Formally, let $\cF\subseteq V$ be a \emph{nonempty closed convex} set, which we call the
\emph{anchor set}. We define the following:

\begin{definition}[Anchor and current tasks]\label{def:tasks}
The \emph{anchor task} is a loss $f_A:V\to\R$ with a distinguished \emph{anchor parameter}
$\theta_A\in\cF$; we write $f_A^\star:=f_A(\theta_A)$ for its anchor value. The \emph{current
task} is a loss $f_C:V\to\R$ that is $L$-smooth and bounded below:
\[
\norm{\nabla f_C(\theta)-\nabla f_C(\theta')}\le L\norm{\theta-\theta'},
\qquad
\inf_V f_C=:f_C^\star>-\infty .
\]
\end{definition}

In general, the anchor set $\mathcal{F}$ can be thought of as the set of parameters which attain a good value on $f_A$. Here, it is important to not assume anything regarding $f_A$ on $\cF$, since we will discuss and distinguish the cases thoroughly. The settings in \citep{farajtabar2020,saha2021} normally assume that $f_A$ is constant on $\cF$, but we will note later that this condition is load-bearing.

As discussed in the introduction, our framework covers specifically projection methods and regularization methods. Projection methods in our framework take the form of a metric projection onto the anchor set.

\begin{definition}[Metric projection, residual]\label{def:projection}
For $\theta\in V$ the \emph{metric projection} onto $\cF$ is the unique point
\[
\Pi_{\cF}(\theta)=\operatorname*{arg\,min}_{\theta'\in\cF}\norm{\theta-\theta'},
\]
well defined because $\cF$ is closed and convex. The \emph{residual} of $\theta$ is
\[
r(\theta):=\theta-\Pi_{\cF}(\theta),
\]
and the \emph{distance} is $d(\theta):=\norm{r(\theta)}=\dist(\theta,\cF)$.
\end{definition}

The projection above satisfies the following properties:

\begin{proposition}[Projection properties]\label{lem:projprops}
For all $\theta\in V$:
\begin{enumerate}[label=(\roman*),leftmargin=1.6em]
\item $\ip{r(\theta)}{\theta'-\Pi_{\cF}(\theta)}\le 0$ for every $\theta'\in\cF$; in particular
$r(\theta)\in\cN_{\cF}(\Pi_{\cF}(\theta))$, the normal cone of $\cF$ at $\Pi_{\cF}(\theta)$.
\item $\Pi_{\cF}$ is nonexpansive: $\norm{\Pi_{\cF}(\theta)-\Pi_{\cF}(\theta')}\le\norm{\theta-\theta'}$.
\item $\Pi_{\cF}(\Pi_{\cF}(\theta))=\Pi_{\cF}(\theta)$ (idempotence).
\end{enumerate}
\end{proposition}

We use the following form of the regularized update:

\begin{definition}[The regularized update]\label{def:update}
Fix step sizes $\eta_t>0$ and regularizer strengths $\lambda_t\ge0$. Given a stochastic
gradient oracle $g_t$ for $f_C$, the iterates are
\begin{equation}\label{eq:update}
\theta_{t+1}=\theta_t-\eta_t g_t-\lambda_t\, r(\theta_t)
=\theta_t-\eta_t g_t-\lambda_t\bigl(\theta_t-\Pi_\cF(\theta_t)\bigr),
\qquad t\ge1,
\end{equation}
with $\theta_1$ deterministic. The second term is the \emph{plasticity} term (it descends
$f_C$); the third is the \emph{stability} term (it contracts the residual toward $\cF$).
\end{definition}

\begin{remark}[The update is vanilla gradient descent on a regularized objective]\label{rem:vanilla-gd}
The stability term is itself a gradient: for $\theta\notin\cF$ one has
$\nabla\bigl(\tfrac12 d(\theta)^2\bigr)=d(\theta)\,\nabla d(\theta)$, and
$\nabla d(\theta)=r(\theta)/d(\theta)$ (the residual is normal to $\cF$ at the projection), so
\[
\nabla\Bigl(\tfrac12 d(\theta)^2\Bigr)=r(\theta).
\]
Consequently \eqref{eq:update} is exactly \emph{vanilla gradient descent} with step $\eta_t$ on
the time-varying regularized objective
\[
\Phi_t(\theta)=f_C(\theta)+\frac{\lambda_t}{\eta_t}\,\tfrac12 d(\theta)^2 ,
\qquad
\theta_{t+1}=\theta_t-\eta_t\,\nabla\Phi_t(\theta_t).
\]

This relates our framework to the vanilla-GD-with-regularization setting present in existing works on the
linear-model \citep{evron2022,ding2024,lin2023}.
\end{remark}

The feature of defining the regularized update rule in \eqref{eq:update} is that we are able to recover the update rules of both regularization and projection methods.

\begin{example}[Orthogonal Gradient Descent \citep{farajtabar2020}]\label{ex:ogd}
OGD stores the output (logit) gradients of the anchor task and projects each current-task
gradient onto the orthogonal complement of their span $S$:
\[
\theta_{t+1}=\theta_t-\eta_t\,(I-P)\,g_t,
\qquad
P=\Pi_S,\qquad
S=\operatorname{span}\{\nabla_\theta f_A(x_{A,i},\theta_A)\}_i .
\]
Our framework can recover the OGD update rule by defining the following anchor set, where the anchor-task logits are constant.
\[
\cF=\theta_A+\ker P=\{\theta:\ P(\theta-\theta_A)=0\},
\]
whose residual is $r(\theta)=P(\theta-\theta_A)$. The update is \eqref{eq:update} with
$\lambda_t=0$ and the gradient replaced by its tangent projection $(I-P)g_t$. Because
$(I-P)g_t\in\ker P$, the update has no component along the residual, so it imposes
$P\nabla f_C=0$ exactly; the residual is frozen rather than contracted,
which is the hard counterpart of the soft pull $-\lambda_t r(\theta_t)$.
\end{example}

\begin{example}[Elastic Weight Consolidation \citep{kirkpatrick2017}]\label{ex:ewc}
EWC penalizes the squared distance to the anchor parameter $\theta_A$, weighted by the diagonal
Fisher information $F=\operatorname{diag}(F_i)$:
\[
\theta_{t+1}=\theta_t-\eta_t\,g_t-\eta_t\lambda\,F\,(\theta_t-\theta_A),
\]
for fixed $\lambda$. In our framework the anchor set is the singleton
$\cF=\{\theta_A\}$, whose residual is $r(\theta)=\theta-\theta_A$, and the update is
\eqref{eq:update} with the stability term $\lambda_t r(\theta_t)$ replaced by the
Fisher-weighted residual $\eta_t\lambda\,F\,r(\theta_t)$ (a diagonal preconditioning of the
residual). The anchor set is a single point rather than the set of parameters on which the
anchor task is preserved, hence why it is called a "pull-to-point" method.
\end{example}

More instances of how our framework can recover the existing methods can be found in Appendix \ref{app:update-examples}. Moving back to our framework, we assume the following standard stochastic-oracle model, which is also employed in \citep{bennani2020,evron2022}.

\begin{assumption}[Oracle]\label{ass:oracle}
There is a filtration $(\cF_t)_{t\ge0}$ such that $g_t$ is $\cF_t$-measurable, and
\[
\E[g_t\mid\cF_{t-1}]=\nabla f_C(\theta_t),
\qquad
\E[\norm{g_t}^2\mid\cF_{t-1}]\le\sigma^2
\]
almost surely, for constants $\sigma^2<\infty$.
\end{assumption}

We also fix the following schedule for the update rule:

\begin{equation}\label{eq:schedule}
\eta_t=\eta_0 t^{-1/2},\qquad \lambda_t=\lambda_0 t^{-\alpha},
\qquad \eta_0>0,\ \ 0<\lambda_0\le1,\ \ 0\le\alpha<1 .
\end{equation}

\subsection{Catastrophic Forgetting}
In existing work, forgetting is often discussed in terms of a drop in task accuracy. In this paper, we treat forgetting more explicitly, and the type of forgetting that we wish to prevent is the most catastrophic, that is, \emph{catastrophic forgetting}. Formally, we define it as the following:

\begin{definition}[Catastrophic forgetting]\label{def:forgetting}
Let the anchor task be learned up to \(\theta_A\). We refer to
\(f_A(\theta_t)-f_A(\theta_A)\) as the signed change in anchor loss.
Write \([x]_+:=\max\{x,0\}\). Fix a tolerance \(C>0\). We say that
\emph{catastrophic forgetting} occurs if, under subsequent updates on the
current task,
\[
\mathbb E\big[(f_A(\theta_t)-f_A(\theta_A))_+\big] > C
\qquad\text{for some }t\ge1 .
\]
Forgetting \emph{vanishes} if, for every \(C>0\), the expected positive
part eventually stays below \(C\); equivalently,
\[
\mathbb E\big[(f_A(\theta_t)-f_A(\theta_A))_+\big]\longrightarrow0
\qquad\text{as }t\to\infty.
\]
Forgetting \emph{fails to vanish} if
\(\limsup_{t\to\infty}\mathbb E[(f_A(\theta_t)-f_A(\theta_A))_+]>0\).
It \emph{persists} if the stronger condition
\(\liminf_{t\to\infty}\mathbb E[(f_A(\theta_t)-f_A(\theta_A))_+]>0\)
holds. Forgetting is \emph{unbounded} if
\[
\limsup_{t\to\infty}\mathbb E\big[(f_A(\theta_t)-f_A(\theta_A))_+\big]
=+\infty .
\]
\end{definition}

Throughout this paper, we will study unbounded catastrophic forgetting, by identifying the cases and conditions under which it occurs and those under which it can be prevented. As a baseline, this definition necessitates an unregularized update, that is,  either persistent gradient bias or zero-mean noise alone makes the drift unbounded in expectation (Theorem~\ref{thm:inevitable} in the appendix). 

Having defined catastrophic forgetting, we now rigorously state what the dilemma means in our framework.

\begin{definition}[Stability--plasticity dilemma]\label{def:dilemma}
Consider the update \eqref{eq:update} with the schedule \eqref{eq:schedule},
and fix \(\eta_0,\lambda_0>0\). For \(\alpha\in[0,1)\), we say the
\emph{stability--plasticity dilemma occurs at \(\alpha\)} if the following
two objectives are not both attained:
\begin{enumerate}
    \item (Stability) Forgetting vanishes:
    $\mathbb E\bigl[(f_A(\theta_t)-f_A(\theta_A))_+\bigr]\longrightarrow0
    \quad\text{as }t\to\infty.$
    
    \item (Plasticity) The current-task gradient is repeatedly attainable
    at arbitrarily late times:
    $\liminf_{t\to\infty}
    \mathbb E\bigl[\|\nabla f_C(\theta_t)\|^2\bigr]=0.$
    
\end{enumerate}
We say the dilemma is \emph{unavoidable} if it occurs at every
\(\alpha\in[0,1)\).
\end{definition}

\begin{remark}[Plasticity as repeated attainability]\label{rem:plasticity-liminf}
In general, plasticity is the ability to learn the current task. In our setting, we measure progress on the current task by the gradient of its loss. The plasticity condition in Definition \ref{def:dilemma} says that for every \(\varepsilon>0\) and every \(T_0\ge1\), there is
some \(t\ge T_0\) with $\mathbb E\|\nabla f_C(\theta_t)\|^2<\varepsilon$. Thus the expected squared current-task gradient becomes smaller than any
positive threshold infinitely often. Equivalently, no finite time after which the expected squared gradient remains at least some
\(\delta>0\) exists. The condition therefore excludes a single early good iterate, and it is stronger than a cumulative minimum over
\(1\le t\le T\), which can be attained at \(t=1\), but weaker than
pointwise convergence to zero, that is, the gradient may rise again after a good iterate.
\end{remark}
\section{Stability--Plasticity Dilemma}
\label{sec:stability-plasticity}
Before we characterize the dilemma in full detail, we provide a brief overview of the two definitions that will be used to study and quantify the dilemma. These two definitions are \emph{normal interference} and \emph{approximate flatness}. 

\begin{definition}[Normal interference]\label{def:interference-general}
Let $\cF\subseteq V$ be nonempty closed convex with metric projection $\Pi_\cF$ and residual
$r(\theta)=\theta-\Pi_\cF(\theta)$. We say the current task exhibits \emph{normal
interference} of level $\varepsilon>0$ if, along the trajectory, $r(\theta_t)\neq0$ and
\begin{equation}\label{eq:interference-general}
\ip{\nabla f_C(\theta_t)}{r(\theta_t)}\;\le\;-\varepsilon\,\norm{r(\theta_t)}
\qquad\text{for all }t\ge1\ \text{a.s.}
\end{equation}
\end{definition}

For this definition above, writing $\hat r_t=r(\theta_t)/\norm{r(\theta_t)}$ for the outward unit normal,
the gradient has a component of size at least $\varepsilon$ pointing \emph{against} the
residual ($\ip{\nabla f_C(\theta_t)}{\hat r_t}\le-\varepsilon$). We call the boundary case $\ip{\nabla f_C(\theta_t)}{r(\theta_t)}=0$ \emph{gradient-residual orthogonality}, which will be discussed later in detail. In this sense, we may also refer to Definition \ref{def:interference-general} as \emph{approximate gradient-residual orthogonality}.

\begin{definition}[Approximate flatness]\label{def:approx-flat}
Let $\theta_A\in\cF$. The \emph{tangential Lipschitz constant} of $f_A$ along $\cF$ is
\[
L_A^\mathcal{F}:=\sup_{\substack{\theta,\theta'\in\cF\\ \theta\neq \theta'}}
\frac{\lvert f_A(\theta)-f_A(\theta')\rvert}{\norm{\theta-\theta'}}
\;\le\;L_A .
\]
We say $f_A$ is \emph{$\mu$-approximately flat} on $\cF$ if $L_A^\mathcal{F}\le\mu$. Exact flatness
($f_A|_\cF\equiv f_A(\theta_A)$) is the boundary case $L_A^\mathcal{F}=0$; every $L_A$-Lipschitz $f_A$
satisfies $L_A^\mathcal{F}\le L_A$.
\end{definition}

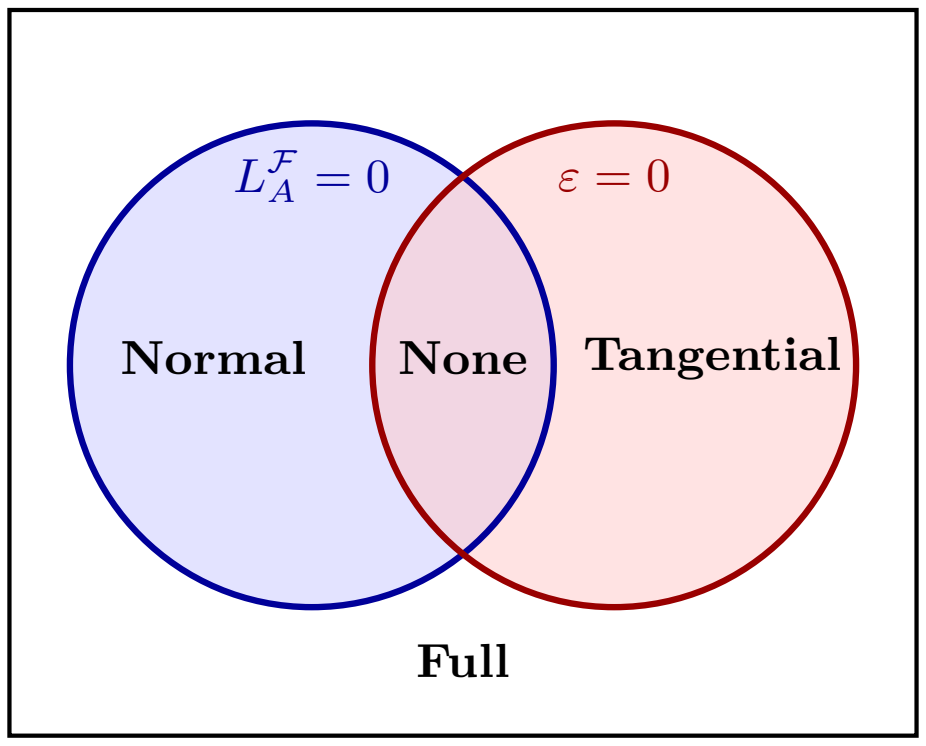
\begin{figure}[H]
\centering
\begin{tikzpicture}
  \useasboundingbox (-3.0,-2.45) rectangle (3.0,2.35);
  \fill[blue!20, opacity=0.55] (-1.0,0) circle (1.6);
  \fill[red!20,  opacity=0.55] (1.0,0)  circle (1.6);
  \draw[blue!60!black, very thick] (-1.0,0) circle (1.6);
  \draw[red!60!black,  very thick] (1.0,0)  circle (1.6);

  \node[blue!60!black, font=\small] at (-1.0, 1.25) {$L_A^\mathcal{F}=0$};
  \node[red!60!black,  font=\small] at (1.0, 1.25)  {$\varepsilon=0$};

  \node[font=\small\bfseries] at (-1.65, 0.05) {Normal};
  \node[font=\small\bfseries] at (1.65, 0.05)  {Tangential};
  \node[font=\small\bfseries] at (0, 0.05)     {None};
  \node[font=\small\bfseries] at (0, -1.95)    {Full};

  \draw[black, thick] (-3.0,-2.45) rectangle (3.0,2.35);
\end{tikzpicture}
\caption{The taxonomy of the stability--plasticity dilemma. The left circle contains the
tasks with a flat anchor ($L_A^\mathcal{F}=0$), the right circle the tasks with gradient-residual
orthogonality ($\varepsilon=0$). Their intersection is the no-dilemma case, the special
case in which both mechanisms are absent. The two crescents are the normal dilemma
($\varepsilon>0$, $L_A^\mathcal{F}=0$) and the tangential dilemma ($\varepsilon=0$, $L_A^\mathcal{F}>0$). The
region outside both circles is the full dilemma ($\varepsilon>0$, $L_A^\mathcal{F}>0$), the general
case in which both mechanisms are present.}
\label{fig:dilemma-diag}
\end{figure}

Our paper essentially argues that the combination of the cases $\epsilon$ and $L_A^\mathcal{F}$ determine the four cases of the stability-plasticity dilemma, which can be summarized in Figure \ref{fig:dilemma-diag}.

% \begin{figure}[H]
% \centering
% \label{fig:dilemma-diag}
% \includegraphics[width=3in]{figures/dilemma_diag.png}
% \caption{The $2\times2$ taxonomy of the stability--plasticity dilemma. The horizontal axis is
% the adverse normal interference level $\varepsilon$ and the vertical axis is the tangential
% non-flatness $L_A^\mathcal{F}$. bottom-left $(\varepsilon=0,L_A^\mathcal{F}=0)$: no dilemma (Theorem~\ref{thm:possibility}).
% Top-left $(\varepsilon=0,L_A^\mathcal{F}>0)$: tangential dilemma (Theorem~\ref{thm:approx-flat-impossibility}).
% Bottom-right $(\varepsilon>0,L_A^\mathcal{F}=0)$: normal dilemma (Theorem~\ref{thm:dilemma-general}).
% Top-right $(\varepsilon>0,L_A^\mathcal{F}>0)$: full dilemma (Theorem~\ref{thm:approx-flat-dilemma}).
% }
% \end{figure}

Figure \ref{fig:dilemma-diag} demonstrates the different notions of the dilemma, and this section, we will elaborate on these different notions.

\subsection{No dilemma}
The natural case to consider is not necessarily the case that the dilemma occurs, but it is the conditions under which the dilemma cannot occur. This subsection concerns the bottom-left cell of Figure~\ref{fig:dilemma-diag}. We first assume that $f_A$ is constant on $\cF$, so every $\theta\in\cF$ is equally good for the anchor task. We first state that the residual $d(\theta)$ as defined in Definition \ref{def:projection} controls the forgetting.

\begin{lemma}[Residual controls forgetting]\label{lem:forget}
 If $f_A$ is flat on $\mathcal{F}$ and $L_A$-Lipschitz on
$V$, then for all $\theta$,
\[
f_A(\theta)-f_A(\theta_A)=f_A(\theta)-f_A(\Pi_\cF(\theta))
\le L_A\norm{\theta-\Pi_\cF(\theta)}=L_A\,d(\theta).
\]
\end{lemma}

\begin{proof}
Since $\Pi_\cF(\theta)\in\cF$ and $f_A$ is constant on $\cF$,
$f_A(\Pi_\cF(\theta))=f_A(\theta_A)$. Lipschitz continuity gives the inequality.
\end{proof}

The above result is expected since the residual measures how far away the current task is from the anchor task. Now assume we wish to learn the current task parameter $\theta_t$ to $\theta^{*}$, which attains a good value on $f_C$, while attempting to preserve the anchor state at each stage in the learning process. In prior research, it is said that attempting to attain the two at the same time creates the stability-plasticity dilemma, since one expects to pay a tradeoff between preserving the anchor state (stability) and learning (plasticity). However, we note an ideal condition in which the tradeoff does not occur.

\begin{definition}[Gradient-residual orthogonality]\label{def:mo}
The pair $(f_C,\cF)$ satisfies \emph{gradient-residual orthogonality} along the trajectory
if
\begin{equation}\label{eq:mo}
\ip{\nabla f_C(\theta_t)}{r(\theta_t)}=0
\qquad\text{for all }t\ge1\ \text{a.s.},
\end{equation}
i.e.\ the current-task gradient is orthogonal to the residual (the normal displacement from
$\cF$).
\end{definition}

The above condition says $\nabla f_C(\theta_t)$ is tangent to $\mathcal{F}$ at $\Pi_{\mathcal{F}}(\theta_t)$, which in other words means the update moves the iterate along the anchor set, but never away from it. This condition is also equivalent to definition \ref{def:interference-general} when $\epsilon =0$. We show an illustration of this condition in Figure \ref{fig:orthogonality-abstract}:

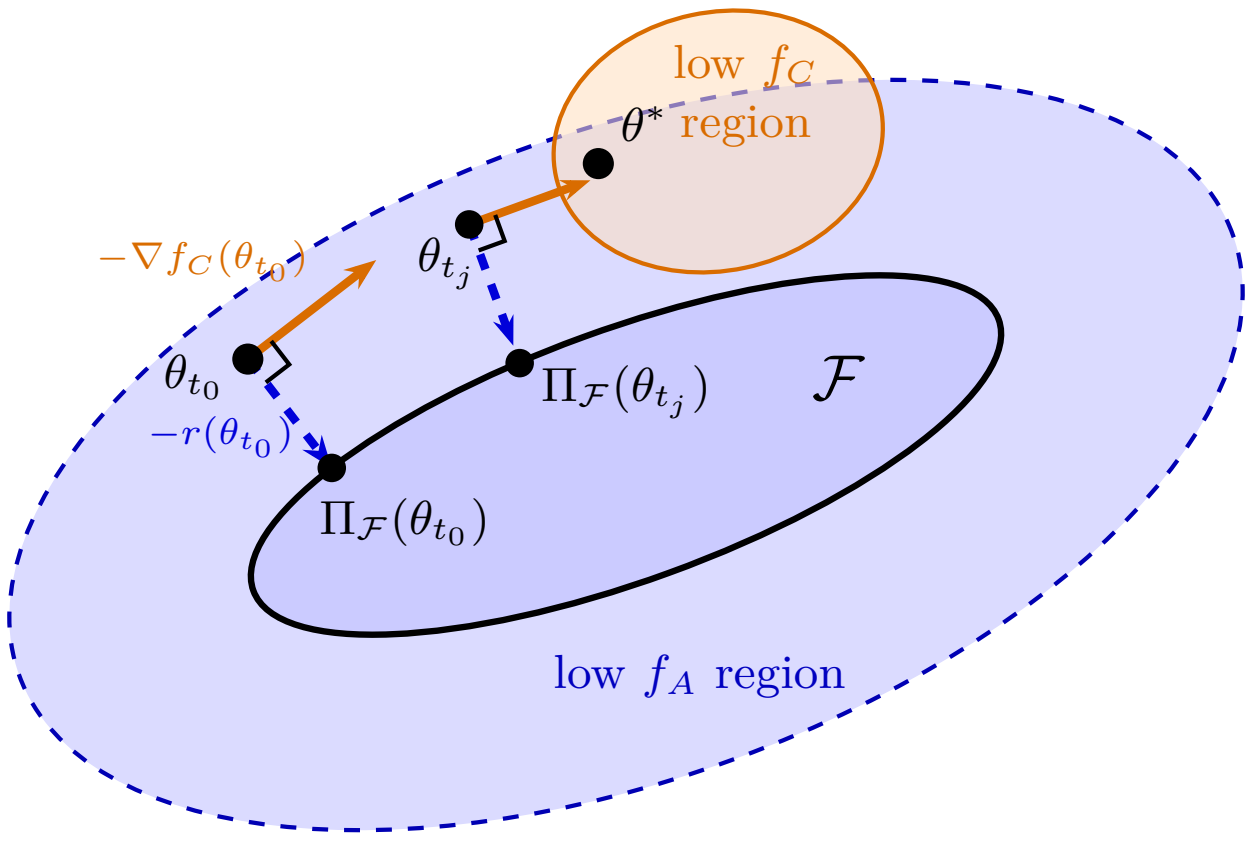
\begin{figure}[H]
\centering
\begin{tikzpicture}[scale=1.22]

  % --- Low f_A region (outer tilted oval, concentric on F) ---
  \begin{scope}[rotate=20]
    \fill[blue!14] (0,0) ellipse (3.5 and 1.75);
    \draw[blue!70!black, dashed, thick] (0,0) ellipse (3.5 and 1.75);
  \end{scope}
  \node[blue!75!black, font=\small] at (0.4, -1.2) {low $f_A$ region};

  % --- Anchor set F (inner tilted oval, semi-axes 2.15 and 0.68) ---
  \begin{scope}[rotate=20]
    \fill[blue!28, opacity=0.45] (0,0) ellipse (2.15 and 0.68);
    \draw[black, very thick] (0,0) ellipse (2.15 and 0.68);
  \end{scope}
  \node[black, font=\large] at (1.15, 0.42) {$\mathcal{F}$};

  % --- Low f_C region (tilted oval overlapping low f_A, disjoint from F) ---
  \begin{scope}[shift={(0.5, 1.7)}, rotate=-78]
    \fill[orange!25, opacity=0.55] (0,0) ellipse (0.7 and 0.9);
    \draw[orange!85!black, thick] (0,0) ellipse (0.7 and 0.9);
  \end{scope}
  \node[orange!85!black, font=\small, align=center] at (0.65, 1.95) {low $f_C$ \\ region};

  % --- First iterate theta_{t_0} and its exact projection Pi_F(theta_{t_0}) (full opacity) ---
  \coordinate (P0)    at (-2.05,  0.52);
  \coordinate (Proj0) at (-1.595, -0.070); % exact orthogonal projection onto F

  % Unit normal along (Proj0 - P0) = (0.6105, -0.7920)
  % Unit tangent (orthogonal)        = (0.7920,  0.6105)
  \coordinate (G0) at ($(P0) + (0.7920*0.88, 0.6105*0.88)$);

  % Residual arrow -r(theta_{t_0}) directly to Pi_F(theta_{t_0})
  \draw[blue!85!black, dashed, ultra thick, -{Stealth[length=6pt, width=4.5pt]}]
      (P0) -- (Proj0);
  \node[blue!85!black, font=\scriptsize, anchor=east]
      at (-1.7, 0.1) {$-r(\theta_{t_0})$};

  % Gradient arrow -grad f_C(theta_{t_0}) orthogonal to residual (not aimed at theta*)
  \draw[orange!85!black, ultra thick, -{Stealth[length=6pt, width=4.5pt]}]
      (P0) -- (G0);
  \node[orange!85!black, font=\scriptsize, anchor=south east]
      at (-1.62, 0.84) {$-\nabla f_C(\theta_{t_0})$};

  % Right-angle marker at theta_{t_0}
  \draw[black, thick]
      ($(P0) + (0.16*0.6105, -0.16*0.7920)$)
      -- ($(P0) + (0.16*0.6105 + 0.16*0.7920, -0.16*0.7920 + 0.16*0.6105)$)
      -- ($(P0) + (0.16*0.7920, 0.16*0.6105)$);

  \fill[black] (P0) circle (2.4pt);
  \node[black, font=\small, anchor=south east] at (-2.07, 0.2) {$\theta_{t_0}$};

  \fill[black] (Proj0) circle (2.2pt);
  \node[black, font=\small, anchor=north] at (-1.2, -0.13) {$\Pi_{\mathcal{F}}(\theta_{t_0})$};

  % --- Subsequent iterate theta_{t_j} ---
  % Normal to F (-70 deg): (0.342, -0.940); Tangent (+20 deg): (0.940, 0.342)
  \begin{scope}[opacity=1]
    \coordinate (Pj) at (-0.85, 1.25);
    \draw[blue!85!black, dashed, ultra thick, -{Stealth[length=5.5pt, width=4pt]}]
        (Pj) -- ($(Pj) + (0.7*0.342, -0.7*0.940)$);
    \draw[orange!85!black, ultra thick, -{Stealth[length=5.5pt, width=4pt]}]
        (Pj) -- ($(Pj) + (0.70*0.940, 0.70*0.342)$);
    \draw[black, thick]
        ($(Pj) + (0.15*0.342, -0.15*0.940)$)
        -- ($(Pj) + (0.15*0.342 + 0.15*0.940, -0.15*0.940 + 0.15*0.342)$)
        -- ($(Pj) + (0.15*0.940, 0.15*0.342)$);
    \fill[black] (Pj) circle (2.2pt);
    \node[black, font=\small, anchor=south east] at (-0.7, 0.8) {$\theta_{t_j}$};
    \fill[black] ($(Pj) + (0.8*0.342, -0.8*0.940)$) circle (2.2pt);
    \node[black, font=\small, anchor= south] at (0, 0.1){$\Pi_\mathcal{F}(\theta_{t_j})$};
  \end{scope}

  % --- Final target theta* in the overlap of low f_A and low f_C ---
  \fill[black] (-0.15, 1.58) circle (2.4pt);
  \node[black, font=\small, anchor=south west] at (-0.13, 1.60) {$\theta^*$};

\end{tikzpicture}
\caption{Abstract geometry of the anchor set $\mathcal{F}$, the surrounding low-$f_A$
region (blue), and the low-$f_C$ region (orange), which overlaps low $f_A$ outside
$\mathcal{F}$ around $\theta^*$. At the initial iterate $\theta_{t_0}$ inside the
low-$f_A$ region, $-r(\theta_{t_0})$ points along the normal toward its orthogonal
projection $\Pi_{\mathcal{F}}(\theta_{t_0})$ on $\mathcal{F}$, while the plasticity step
$-\nabla f_C(\theta_{t_0})$ is orthogonal to the residual rather than pointing directly
toward $\theta^*$. A subsequent iterate $\theta_{t_j}$ ($j > 0$, shown at reduced
opacity) illustrates the same orthogonal decomposition as the trajectory approaches
$\theta^*$.}
\label{fig:orthogonality-abstract}
\end{figure}

\begin{remark}
    In Figure \ref{fig:orthogonality-abstract}, we have $f_A(\Pi_\cF(\theta_t))=f_A(\theta_A)$, since we assume $f_A$ is constant on $\mathcal{F}$. This means $\theta^*$ need not be close to $\theta_A$; what the gradient-residual orthogonality condition asks of the iterate is only that it moves along the anchor set, and in the figure $\theta_t$ and $\theta^*$ lie on the same normal fibre, so that $\norm{r(\theta^*)}=\norm{r(\theta_t)}$ for all $t$.
\end{remark}

\begin{remark}[Gradient Projection Methods]
    In the affine case $\cF=\theta_A+\cK$ with $P$ the projection onto
$\cS=\cK^\perp$, one has $r(\theta)=P(\theta-\theta_A)$, and
\[
\ip{\nabla f_C(\theta_t)}{r(\theta_t)}
=\ip{\nabla f_C(\theta_t)}{P(\theta_t-\theta_A)}
=\ip{P\nabla f_C(\theta_t)}{\theta_t-\theta_A},
\]
so \eqref{eq:mo} holds whenever $P\nabla f_C(\theta_t)=0$, i.e.\ the current-task gradient
lies in the kernel $\cK$ along which $f_A$ is flat.
\end{remark}

We show that this condition gives no tradeoff.

\begin{theorem}[No dilemma under gradient-residual orthogonality]\label{thm:possibility}
Let \(\cF\subseteq V\) be nonempty closed convex, let \(f_C\) be \(L\)-smooth and
bounded below, and let \(f_A\) be \(L_A\)-Lipschitz and constant on \(\cF\).
Let Assumption~\ref{ass:oracle} hold, let \eqref{eq:schedule} hold with
\(0<\lambda_0\le1\), and suppose gradient-residual orthogonality \eqref{eq:mo}
holds along the trajectory generated by \eqref{eq:update}. Then:
\begin{enumerate}[label=(\roman*),leftmargin=1.6em]
\item \emph{Drift decay.} For a constant \(C>0\),
\[
\mathbb E[d(\theta_t)]
\le d(\theta_1)\prod_{s<t}(1-\lambda_s)
+C\sigma\,t^{-(1-\alpha)/2}
=O\!\bigl((d(\theta_1)+\sigma)\,t^{-(1-\alpha)/2}\bigr).
\]
\item \emph{Forgetting prevention (vanishing forgetting).} Since \(f_A\) is
flat on \(\cF\) and \(L_A\)-Lipschitz,
\[
\mathbb E\bigl[(f_A(\theta_t)-f_A(\theta_A))_+\bigr]
\le L_A\,\mathbb E[d(\theta_t)]
=O\!\bigl(L_A(d(\theta_1)+\sigma)\,t^{-(1-\alpha)/2}\bigr)\to0.
\]
\item \emph{Convergence.} The weighted average satisfies
\[
\frac{\sum_{t=1}^T\eta_t\,\mathbb E\|\nabla f_C(\theta_t)\|^2}
{\sum_{t=1}^T\eta_t}
=O\!\left(
\frac{f_C(\theta_1)-f_C^\star+d(\theta_1)^2}{\eta_0\,T^{1/2}}
+\frac{L\sigma^2\log T}{T^{1/2}}
\right).
\]
In particular,
\[
\min_{1\le t\le T}\mathbb E\|\nabla f_C(\theta_t)\|^2
=O\!\left(
\frac{f_C(\theta_1)-f_C^\star}{\eta_0\,T^{1/2}}
+\frac{L\sigma^2\log T}{T^{1/2}}
\right),
\qquad
\liminf_{t\to\infty}\mathbb E\|\nabla f_C(\theta_t)\|^2=0.
\]
The convergence rate is independent of \(\alpha\).
\end{enumerate}
Hence there is no stability--plasticity dilemma in the sense of
Definition~\ref{def:dilemma}.
\end{theorem}

Theorem \ref{thm:possibility} isolates gradient-residual orthogonality as the condition under which the two objectives do not compete. The stability term contracts the residual at the rate
$t^{-(1-\alpha)/2}$ dictated by $\alpha$, and the plasticity term descends the current task at the standard stochastic rate $O(T^{-1/2}\log T)$; because the gradient has no component along the residual, neither term interferes with the other, and the convergence rate no longer depends on $\alpha$.

\begin{remark}[The two rates are classical; the simultaneity is not]\label{rem:classical-rates}
The convergence rate (iii) is the standard smooth nonconvex stochastic rate of
\citet{ghadimi2013}, and the drift decay (i) is the bias of a slowly decaying contraction,
the same object as the tracking error of a slowly varying parameter in stochastic
approximation \citep{benveniste1990,kushner2003} and adaptive filtering \citep{widrow1976};
Moulines and Bach~\citep{moulines2011} give the constant-step special case of the same
bias. What is specific to the gradient-residual orthogonal case is that the two hold
\emph{simultaneously} and \emph{independently of} $\alpha$: the drift floor that would
otherwise couple them (Theorem~\ref{thm:dilemma-general}) is absent.
\end{remark}

It is worth considering whether the gradient-residual orthogonality condition can be satisfied non-trivially, since the condition can be restrictive, and in many cases it is vacuously satisfied. A full characterization of when gradient-residual orthogonality holds is given in Appendix~\ref{app:mo-characterization}. We note that the affine special case $P\nabla f_C=0$ is the constraint that the projection methods of Section~\ref{sec:related-work} enforce. We now provide some examples of non-vacuous $\mathcal{F}$, $f_C$ and $f_A$, and in addition, where neither $f_C$ nor $f_A$ is $\ell_2$.

\begin{example}[Quartic angular potential on the sphere; non-$\ell_2$]\label{ex:quartic-sphere}
Let $V=\mathbb{R}^2$ and $\mathcal{F}=S_R=\{\theta:\|\theta\|=R\}$, with
$f_A(\theta)=\tfrac12(\|\theta\|-R)^2$ (flat on $S_R$). Fix a target direction
$w\in S_R$ and define the non-quadratic current task
\[
f_C(\theta)=\varphi\bigl(\Pi_{\mathcal{F}}(\theta)\bigr),
\qquad
\varphi(x)=\tfrac12\Bigl(1-\frac{\langle x,w\rangle}{R^2}\Bigr)^2,
\qquad\text{i.e.}\qquad
f_C(\theta)=\tfrac12\Bigl(1-\frac{\langle\theta,w\rangle}{R\|\theta\|}\Bigr)^2 .
\]
With $\theta=(\rho\cos\phi,\rho\sin\phi)$ this is
$f_C(\theta)=\tfrac12(1-\cos\phi)^2$, a function of the angle only, quadratic in
$1-\cos\phi$ (hence quartic in $\phi$ near $\phi=0$), non-$\ell_2$ in $\theta$, and
non-convex on the circle. Its gradient is
\[
\nabla f_C(\theta)=\frac{(1-\cos\phi)\sin\phi}{\rho}
\begin{pmatrix}-\sin\phi\\ \cos\phi\end{pmatrix},
\]
orthogonal to $\theta$, so gradient-residual orthogonality \eqref{eq:mo} holds globally and exactly
(by Proposition~\ref{prop:mo-structure}\textup{(ii)}, since $f_C=\varphi\circ\Pi_{\mathcal{F}}$).
On $\{\|\theta\|\ge R/2\}$ the loss is smooth with bounded Hessian and bounded below by $0$.
The dynamics decouple: the radius obeys
$\rho_{t+1}-R=(1-\lambda_t)(\rho_t-R)+O(\eta_t^2)\to0$, while the angle descends
$\tfrac12(1-\cos\phi)^2$,
\[
\phi_{t+1}=\phi_t-\eta_t\frac{(1-\cos\phi_t)\sin\phi_t}{\rho_t^2}+O(\eta_t^2),
\]
so $\phi_t\to0$ for any $\phi_1\in(0,\pi)$. Forgetting
$\tfrac12\mathbb{E}[(\rho_t-R)^2]\to0$ and $\nabla f_C\to0$ hold simultaneously for every
$\alpha\in[0,1)$: a non-quadratic, non-convex current task with no dilemma.
\end{example}

\begin{example}[Holomorphic pair with a curved anchor: $\nabla f_C$ is tangent to $\mathcal{F}$]\label{ex:holomorphic}
Identify $\theta=(x,y)\in\R^2$ with $z=x+iy$, and write $f(z)=e^z$ in real and imaginary
parts as $u(x,y)=e^x\cos y$ and $v(x,y)=e^x\sin y$. The Cauchy--Riemann equations give, at
every $\theta$,
\[
\nabla u=e^x(\cos y,\,-\sin y),
\qquad
\nabla v=e^x(\sin y,\,\cos y),
\qquad
\ip{\nabla u}{\nabla v}=0,
\qquad
\norm{\nabla u}=\norm{\nabla v}=e^x>0 .
\]
Take the anchor $\theta_A=(0,0)$ and the anchor set
\[
\mathcal{F}=\{\theta:\,u(\theta)=u(\theta_A)\}=\{e^x\cos y=1\},
\]
a curved, non-convex level curve through the origin with curvature $\kappa=1$ at
$\theta_A$. Define the anchor loss and the current task as
\[
f_A(\theta)=\tfrac12\bigl(e^x\cos y-1\bigr)^2,
\qquad
f_C(\theta)=\tfrac12\,e^{2x}\sin^2 y,
\]
so that $f_A$ is flat on $\mathcal{F}$ (it vanishes there) and $f_C\ge0$ is bounded below.
Since $\nabla f_C(\theta)=v(\theta)\,\nabla v(\theta)$ is parallel to $\nabla v(\theta)$,
it is orthogonal to $\nabla u(\theta)$ at every $\theta$. Because the residual
$r(\theta)=\theta-\Pi_{\mathcal{F}}(\theta)$ is normal to the level curve of $u$ at the
projection point, gradient-residual orthogonality holds exactly on $\mathcal{F}$ (where
$r(\theta)=0$ and $\nabla f_C$ is tangent to the curve), while off the set, in a
neighborhood of $\theta_A$,
\[
\ip{\nabla f_C(\theta)}{r(\theta)}=O\bigl(\kappa\,d(\theta)^2\bigr),
\qquad
d(\theta)=\norm{r(\theta)},
\]
that is, the normal component of the current-task gradient vanishes to second order in
the drift. Note, however, that the anchor set is not convex, so the theorems of this section will not apply
verbatim, but the projection is the local one of a tubular neighborhood, and this example nonetheless illustrates the geometric condition \eqref{eq:mo}. 
\end{example}

\begin{example}[Random-feature (NTK) anchor is flat]\label{ex:ntk-flat}
In the random-feature model with a linear head, task $A$ has feature matrix $\Psi_A$, and the
anchor set is $\cF=\theta_A+\ker\Psi_A$. Note that this anchor is affine and flat. The logits
$\Psi_A\theta$ are constant on $\cF$, so $f_A$ is constant there ($L_A^\mathcal{F}=0$), so the logit change is
\(\Psi_A(\theta-\theta_A)=\Psi_A r(\theta)\), while
\(r(\theta)=P_{S_A}(\theta-\theta_A)\) is the parameter-space residual.
The anchor loss is flat because \(\Psi_A r(\theta)=0\) on \(\cF\).
\end{example}

\subsection{Normal dilemma}
In this subsection, we relax
gradient-residual orthogonality to normal interference at level $\varepsilon>0$
(Definition~\ref{def:interference-general}), while keeping flatness ($L_A^\mathcal{F}=0$). Writing
$\hat r_t=r(\theta_t)/\norm{r(\theta_t)}$ for the outward unit normal, the interference
condition says the gradient has a component of size at least $\varepsilon$ pointing against
the residual, and in particular $\norm{\nabla f_C(\theta_t)}\ge\varepsilon$. We show that this
condition is sufficient for the dilemma to occur.

\begin{theorem}[Stability--plasticity dilemma]\label{thm:dilemma-general}
Let $\cF\subseteq V$ be nonempty closed convex. Assume Assumption~\ref{ass:oracle}, the
schedule \eqref{eq:schedule}, and normal interference \eqref{eq:interference-general} at
level $\varepsilon>0$. Then, with $d_t=\dist(\theta_t,\cF)$:
\begin{enumerate}[label=(\alph*),leftmargin=1.6em]
\item \emph{Stability floor.}
\begin{equation}\label{eq:stability-floor-general}
\E[d_t]\;\ge\;\frac{\varepsilon\,\eta_0}{\lambda_0}\,t^{\alpha-1/2}\,(1+o(1)),
\end{equation}
and for the canonical anchor loss $f_A(\theta)=\tfrac12 d(\theta)^2$ (constant on $\cF$),
\[
\E[f_A(\theta_t)-f_A(\theta_A)]=\tfrac12\E[d_t^2]
\ge\tfrac12\Bigl(\frac{\varepsilon\eta_0}{\lambda_0}\Bigr)^2 t^{2\alpha-1}\,(1+o(1)).
\]
Consequently forgetting does \emph{not} vanish for $\alpha\ge\tfrac12$: it is $\Omega(1)$ at
$\alpha=\tfrac12$ and $\Omega(t^{2\alpha-1})\to\infty$ for $\alpha>\tfrac12$.
\item \emph{Plasticity floor.} $\min_{1\le t\le T}\E\norm{\nabla f_C(\theta_t)}\ge\varepsilon .$

\end{enumerate}
Therefore, if $\varepsilon>0$, \emph{no} choice of $\alpha\in[0,1)$ achieves both vanishing
forgetting and vanishing gradient. Hence, the stability--plasticity dilemma, in the sense of definition \ref{def:dilemma}, is unavoidable under
normal interference, for any anchor set.
\end{theorem}

Note that because the normal interference condition is imposed for all $t\geq 1$, it is a relatively strong condition. It therefore poses a natural question of whether the gradient-residual orthogonality condition, $\ip{\nabla f_C(\theta_t)}{r(\theta_t)}=0$, could be weakened to an approximate version, so that the dilemma could be avoided. If true, this means the gradient-residual orthogonality condition introduced in Definition \ref{def:mo} can be weakened. We show, however, that this hope cannot be realized.

\begin{proposition}[No fixed-level normal interference for \(\alpha>1/2\)]\label{prop:no-supercritical-normal}
Under the standing assumptions of Definition~\ref{def:tasks},
Assumption~\ref{ass:oracle}, and the schedule \eqref{eq:schedule}, if
\(\alpha>1/2\), there is no trajectory satisfying normal interference
\eqref{eq:interference-general} at a fixed level \(\varepsilon>0\).
\end{proposition}

Stated sharper, we obtain the following:

\begin{theorem}[The dilemma is worst-case under approximate orthogonality]\label{thm:dilemma-approx}
Fix a slack $\varepsilon'>0$ and $\alpha\in[0,1)$. For \emph{every} $\varepsilon\in(0,\varepsilon']$
there exists an $L_C$-smooth convex loss $f_C$ (not necessarily bounded below) --- namely
\[
f_C(\theta)=-\varepsilon\,\theta_1+\tfrac12\bigl(\theta_2^2+\cdots+\theta_d^2\bigr)
\]
in coordinates in which $\cF=\{\theta_1=0\}$ --- that satisfies the $\varepsilon'$-approximate
gradient-residual orthogonality condition along the trajectory it induces,
\begin{equation}\label{eq:approx-mo-cond}
\bigl\lvert\bigl\langle\nabla f_C(\theta_t),\ n_t\bigr\rangle\bigr\rvert\;\le\;\varepsilon',
\qquad n_t=\frac{r(\theta_t)}{\norm{r(\theta_t)}},
\end{equation}
yet attains the \emph{full} dilemma floor of Theorem~\ref{thm:dilemma-general} at level
$\varepsilon$:
\[
d_t\;=\;\frac{\varepsilon\,\eta_0}{\lambda_0}\,t^{\alpha-1/2}\,(1+o(1)),
\qquad
f_A(\theta_t)-f_A(\theta_A)\;=\;\frac12\Bigl(\frac{\varepsilon\eta_0}{\lambda_0}\Bigr)^2t^{2\alpha-1}(1+o(1)),
\]
for $f_A=\tfrac12 d(\cdot)^2$, and $\norm{\nabla f_C(\theta_t)}\to\varepsilon$, so the gradient
does not vanish. Taking $\varepsilon=\varepsilon'$ (or any $\varepsilon$ arbitrarily close to
$\varepsilon'$) yields the tightest instance.
\end{theorem}

The above theorem shows that the no-dilemma guarantee Theorem \ref{thm:possibility} is fragile in the strongest sense, that is, the exact condition $\ip{\nabla f_C}{r}=0$ is a single point in the class of tasks, and every $\varepsilon'$-neighborhood of it, the $\varepsilon'$-approximate orthogonality in equation \eqref{eq:approx-mo-cond}, contains a task (the linear normal task $-\varepsilon\theta_1+\tfrac12\norm{\theta_{2:d}}^2$) that attains the full dilemma floor. Moreover, it shows that the sign (and not the magnitude) of the normal component is what matters, since approximate orthogonality bounds $\lvert\ip{\nabla f_C}{n_t}\rvert$ but does not rule out the persistently adverse sign $\ip{\nabla f_C}{n_t}=-\varepsilon$.

Synthesizing Theorems \ref{thm:possibility} and \ref{thm:dilemma-approx}, we attain the following:

\begin{corollary}[Exact gradient-residual orthogonality, and its worst-case sharpness]\label{thm:no-tradeoff}
Let \(\cF\subseteq V\) be nonempty closed convex, and let \(f_A\) be flat
on \(\cF\). Consider the update in \eqref{eq:update} with the schedule in
\eqref{eq:schedule}. Say that the update \emph{attains both objectives}
at exponent \(\alpha\in[0,1)\) if
\[
\mathbb E\bigl[(f_A(\theta_t)-f_A(\theta_A))_+\bigr]\to0
\qquad\text{and}\qquad
\liminf_{t\to\infty}
\mathbb E\|\nabla f_C(\theta_t)\|^2=0.
\]

\emph{(i) Sufficiency.} Assume additionally that \(f_C\) is \(L\)-smooth
and bounded below and that \(f_A\) is \(L_A\)-Lipschitz. If
\(\langle\nabla f_C(\theta_t),r(\theta_t)\rangle=0\) for all \(t\), then
both objectives are attained at every \(\alpha\in[0,1)\), with
\[
\mathbb E\bigl[(f_A(\theta_t)-f_A(\theta_A))_+\bigr]
=O\!\bigl(t^{-(1-\alpha)/2}\bigr)
\]
(Theorem~\ref{thm:possibility}).

\emph{(ii) Sharpness in the enlarged class.} For every
\(\varepsilon'>0\) and every \(\alpha\in[0,1)\), there exist an
\(L\)-smooth convex function \(f_C\) (not necessarily bounded below) and
\(f_A(\theta)=\frac12d(\theta)^2\) such that
\[
\bigl|\langle\nabla f_C(\theta_t),n_t\rangle\bigr|
\le\varepsilon'
\qquad\text{for all }t,
\]
but the two objectives cannot both be attained at that \(\alpha\)
(Theorem~\ref{thm:dilemma-approx}).

The sufficiency assertion in (i) is for the bounded-current-task and
\(L_A\)-Lipschitz class; the sharpness assertion in (ii) is for the
enlarged class of Theorem~\ref{thm:dilemma-approx}.
\end{corollary}

\begin{proof}
Part~\textup{(i)} is Theorem~\ref{thm:possibility}. Part~\textup{(ii)}
is Theorem~\ref{thm:dilemma-approx}. In part~\textup{(i)} the current
task is bounded below and the anchor loss is \(L_A\)-Lipschitz, while in
part~\textup{(ii)} the construction uses an unbounded-below \(f_C\) and
the canonical \(f_A=\frac12d^2\).
\end{proof}

To illustrate the results, we present the following example in a high dimensional setting.

\begin{example}[Random-feature (NTK) two-task classification]\label{ex:random-features}
Fix a smooth nonlinearity \(\phi\), a random matrix \(W_0\in\R^{m\times n}\), and the feature map
\(\psi(x)=\phi(W_0x)\in\R^m\); the model is the linear head \(f_\theta(x)=\theta^\top\psi(x)\).
Take \(n_A=n_B=1\), with a common unit feature
\(\psi(x_A)=\psi(x_B)=u\), \(\|u\|=1\), and labels
\(y_A=-1\), \(y_B=+1\). Write \(\Psi_A=\Psi_B=u^\top\). The anchor and current losses are
\[
f_A(\theta)=\log\bigl(1+e^{\theta^\top u}\bigr),
\qquad
f_C(\theta)=\log\bigl(1+e^{-\theta^\top u}\bigr).
\]
Both losses are convex, \(L\)-smooth, and bounded below by \(0\);
\(f_A\) is \(L_A\)-Lipschitz with \(L_A=1\). With
\(\cF=\theta_A+\ker\Psi_A=\theta_A+u^\perp\), the anchor loss is flat on
\(\cF\). For \(z_A:=\theta_A^\top u\) and
\(x_t:=\langle u,\theta_t-\theta_A\rangle\),
\[
r(\theta_t)=x_tu,\qquad d(\theta_t)=|x_t|,
\qquad
\Psi_A(\theta_t-\theta_A)=\Psi_A r(\theta_t)=x_t.
\]
The current-task gradient is
\(\nabla f_C(\theta_t)=(\sigma(\theta_t^\top u)-1)u\), and
\[
x_{t+1}=(1-\lambda_t)x_t+\eta_t\bigl(1-\sigma(z_A+x_t)\bigr).
\]
Let \(0\le\alpha\le1/2\) and start from \(x_1>0\). Since
\(x_t>0\) and \(1-\sigma(z_A+x_t)\le1\),
\[
x_{t+1}\le(1-\lambda_t)x_t+\eta_t.
\]
The solution of this upper recursion is bounded for
\(\alpha\le1/2\), so \(x_t\le M\) for some finite \(M\). Hence
\[
1-\sigma(z_A+x_t)\ge1-\sigma(z_A+M)=:\varepsilon>0,
\]
and
\[
\langle\nabla f_C(\theta_t),r(\theta_t)\rangle
=-(1-\sigma(z_A+x_t))x_t
\le-\varepsilon x_t
=-\varepsilon\|r(\theta_t)\|.
\]
Thus normal interference holds at the fixed level \(\varepsilon>0\).
The resulting normal-coordinate floor is
\[
x_t\ge\frac{\varepsilon\eta_0}{\lambda_0}
t^{\alpha-1/2}(1+o(1)),
\]
while
\[
\|\nabla f_C(\theta_t)\|
=1-\sigma(z_A+x_t)\ge\varepsilon.
\]
Hence, for \(\alpha=1/2\) the anchor-loss gap
\(f_A(\theta_t)-f_A(\theta_A)\) stays positive (its derivative in
\(x_t\) is at least \(\sigma(z_A)\)), and for \(\alpha<1/2\) the gradient
does not vanish. Thus the two objectives cannot both be attained.
\end{example}

\subsubsection{Quadratic conflict in the affine case}
We now consider $\cF=\theta_A+\ker(P)$ where $P$ is an orthogonal projection, and
write $\cS:=(\ker P)^\perp$ for the anchor-relevant subspace. To avoid confusion
with notation from the general case, we shall use $x_t$ as the residual for the
affine case, which in this instance takes the specific form
$x_t=P(\theta_t-\theta_A)\in\cS$; its $u$-coordinate $\ip{x_t}{u}$ is the scalar
observable used below.

A \emph{quadratic conflict} is the pair of an affine anchor
$\cF=\theta_A+\ker P$ and a quadratic current task
\[
f_C(\theta)=\tfrac12\norm{\theta-\theta_C^\star}^2
\qquad\text{with}\qquad
P(\theta_A-\theta_C^\star)\neq0,
\]
that is, a quadratic loss whose optimum lies off the anchor in the
anchor-relevant directions. Fix a unit vector $u\in\cS$ and set $\delta:=\ip{\theta_A-\theta_C^\star}{u}$. The case of interest is $\delta\neq0$. Projecting the update \eqref{eq:update} onto $u$ gives
\[
\ip{x_{t+1}}{u}
=(1-\lambda_t)\ip{x_t}{u}-\eta_t\ip{g_t}{u}.
\]
With the deterministic gradient $g_t=\nabla f_C(\theta_t)=\theta_t-\theta_C^\star$,
we have
\[
\ip{g_t}{u}
=\ip{\theta_t-\theta_A}{u}+\ip{\theta_A-\theta_C^\star}{u}
=\ip{x_t}{u}+\delta,
\]
and hence
\begin{equation}\label{eq:recursion-u}
\ip{x_{t+1}}{u}=(1-\lambda_t-\eta_t)\ip{x_t}{u}-\eta_t\,\delta
\qquad\text{for all }t\ge1.
\end{equation}
The quantities of interest are related to $\ip{x_t}{u}$ by
\begin{equation}\label{eq:observables-u}
f_A(\theta_t)-f_A(\theta_A)=\tfrac12\norm{x_t}^2\ge\tfrac12\ip{x_t}{u}^2,
\qquad
\ip{\nabla f_C(\theta_t)}{u}=\ip{x_t}{u}+\delta ,
\end{equation}
where the inequality uses $\norm{x_t}\ge\lvert\ip{x_t}{u}\rvert$ and the identity
is the definition of $\delta$.

Before fixing the schedule \eqref{eq:schedule}, we note a schedule-independent fact about \eqref{eq:recursion-u}, stated as Proposition~\ref{prop:schedule-free} in the appendix, that is, no choice of nonnegative schedules can drive both the normal coordinate and the gradient component to zero, because the two targets $x_t=0$ and $x_t=-\delta$ are incompatible for $\delta\neq0$.

\begin{corollary}[Exact Pareto frontier]\label{cor:pareto}
At any limit point $x^\ast$ the achievable pair $(\text{forgetting},\text{gradient})
=(\tfrac12x^{\ast2},\ x^\ast+\delta)$ lies on the exact frontier
\[
\text{forgetting}=\tfrac12\,(\text{gradient}-\delta)^2 .
\]
Minimizing forgetting ($x^\ast=0$) forces gradient $=\delta\neq0$; minimizing the gradient
($x^\ast=-\delta$) forces forgetting $=\delta^2/2>0$. The regularizer strength interpolates
along this frontier and never attains both endpoints.
\end{corollary}

Now, we present the dilemma with exact dynamics for the schedule introduced in equation \eqref{eq:schedule}.

\begin{theorem}[Exact limits for quadratic conflicts]\label{thm:quadratic-conflict}
Let \(P\) be an orthogonal projection, \(\cF=\theta_A+\ker P\),
$f_A(\theta)=\tfrac12\|P(\theta-\theta_A)\|^2,
f_C(\theta)=\tfrac12\|\theta-\theta_C^\star\|^2,$
with
$v:=P(\theta_A-\theta_C^\star)\neq0.$
Use the deterministic oracle \(g_t=\nabla f_C(\theta_t)=\theta_t-\theta_C^\star\).
Put
$x_t:=P(\theta_t-\theta_A),
y_t:=(I-P)(\theta_t-\theta_C^\star).$
Then
\[
x_{t+1}=(1-\lambda_t-\eta_t)x_t-\eta_t v,
\qquad
y_{t+1}=(1-\eta_t)y_t,
\]
and, as \(t\to\infty\),
\[
x_t\longrightarrow
\begin{cases}
0,&\alpha<\tfrac12,\\[2pt]
-\dfrac{\eta_0}{\lambda_0+\eta_0}v,&\alpha=\tfrac12,\\[4pt]
-v,&\alpha>\tfrac12,
\end{cases}
\qquad
y_t\longrightarrow0.
\]
Consequently
\[
\nabla f_C(\theta_t)=x_t+v+y_t
\longrightarrow
\begin{cases}
v,&\alpha<\tfrac12,\\[2pt]
\dfrac{\lambda_0}{\lambda_0+\eta_0}v,&\alpha=\tfrac12,\\[4pt]
0,&\alpha>\tfrac12.
\end{cases}
\]
Moreover,
\[
f_A(\theta_t)-f_A(\theta_A)=\tfrac12\|x_t\|^2
\longrightarrow
\begin{cases}
0,&\alpha<\tfrac12,\\[2pt]
\dfrac12\left(\dfrac{\eta_0}{\lambda_0+\eta_0}\right)^2\|v\|^2,&\alpha=\tfrac12,\\[4pt]
\dfrac12\|v\|^2,&\alpha>\tfrac12.
\end{cases}
\]
For every \(\alpha\in[0,1)\), at least one of the two objectives in
Definition~\ref{def:dilemma} fails. Hence the dilemma is unavoidable.
\end{theorem}

\subsection{Tangential dilemma}
\label{sec:tangential-forgetting}
Previous subsection shows how sharp gradient-residual orthogonality is in terms of preventing the stability plasticity dilemma in the flat setting. However, in much of prior research on
projection-methods, gradient-residual orthogonality is assumed or imposed, yet forgetting is
still observed in practice. This indicates that the forgetting may be occurring elsewhere, leading us to relax the flatness assumption on the anchor set $\mathcal{F}$. Indeed, this relaxation
is natural to consider, since in practice it is difficult to find an anchor set $\cF$ on
which all $\theta\in\cF$ are minimizers of $f_A$: overparameterized models, non-convex losses,
and finite data all make the flat locus $\cF$ difficult to characterize, and the parameters
available after training are typically near-optimal rather than optimal. What one wishes to
preserve is therefore not a set of minimizers but a set of parameters on which $f_A$ takes
values deemed acceptable, and such a set is in general one on which $f_A$ varies. Recalling
Definition~\ref{def:forgetting}, a part of $f_A(\theta_t)-f_A(\theta_A)$ is now non-negligible.

\subsubsection{Two-axis decomposition and the pseudometric}

Consider the setting where $\theta_A\in \cF$ attains a good value on $f_A$, while we wish to learn $f_C$ from $\theta_t$ at time $t$. In this case, the forgetting term, defined as $f_A(\theta_t)-f_A(\theta_A)$ can be decomposed through the projection onto the anchor set. More specifically, it can be decomposed into the following:

$$f_A(\theta_t)-f_A(\theta_A)=\big[f_A(\theta_t)-f_A(\Pi_{\cF}(\theta_t))\big] + \big[f_A(\Pi_{\cF}(\theta_t))-f_A(\theta_A)\big]$$

\begin{figure}[h]

\begin{center}
%\framebox[4.0in]{$\;$}
\includegraphics[width=3in]{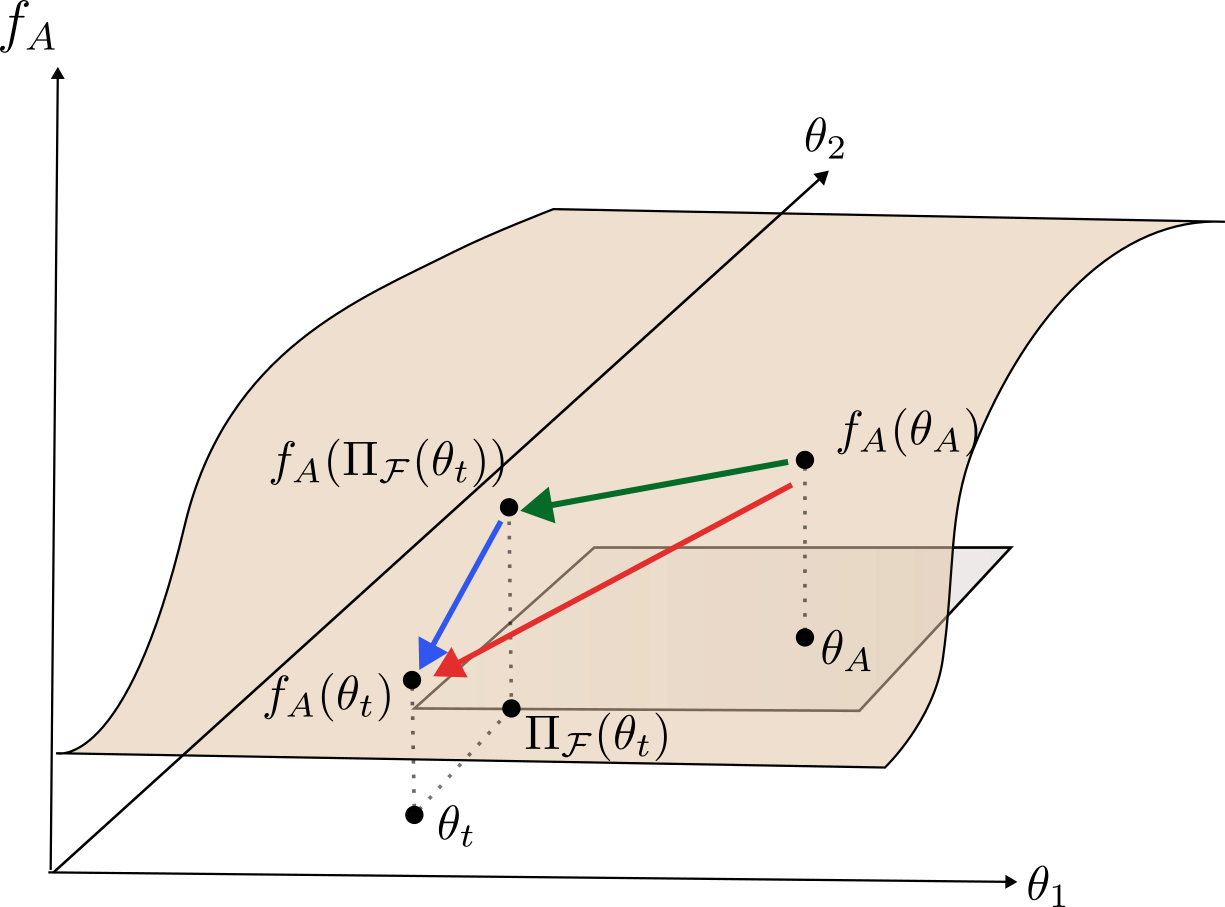}
\end{center}
\caption{An example with $V=\mathbb{R}^2$, and $\cF$ is the shaded quadrilateral, illustrating the decomposition of forgetting into the normal part, controlled by the residual $r(\theta_t)=\theta_t-\Pi_\cF(\theta_t)$, and the tangential part within the anchor set, which is not within the reach of the residual. The parameter $\theta$ in this example is written as $\theta=(\theta_1,\theta_2)$.}
\label{fig:decomposition}
\end{figure}

We call the term $f_A(\theta_t)-f_A(\Pi_\cF(\theta_t))$ \emph{normal-forgetting}, since this term deals with the forgetting outside of the anchor set $\mathcal{F}$, and we call the term $f_A(\Pi_\cF(\theta_t))-f_A(\theta_A)$  \emph{tangential-forgetting}, since it is the forgetting term that is within $\mathcal{F}$. When $f_A$ is constant on $\mathcal{F}$, tangential forgetting vanishes: since $\Pi_\cF(\theta_t)\in\mathcal{F}$, we have $f_A(\Pi_\cF(\theta_t))=f_A(\theta_A)$. When $f_A$ is not constant on $\mathcal{F}$, however, tangential forgetting need not be negligible. This is illustrated in Figure~\ref{fig:decomposition}.

Since tangential forgetting occurs inside the anchor set, the regularizer of
Definition~\ref{def:update} cannot contract it: the stability term
$-\lambda_t r(\theta_t)$ pulls $\theta_t$ back toward $\Pi_\cF(\theta_t)$, but it does not change $\Pi_\cF(\theta_t)$ itself, and therefore cannot pull the
projection back toward $\theta_A$. Quantifying tangential forgetting therefore
requires a measure of drift within $\mathcal{F}$ itself, which the residual $r(\theta_t)$
is insufficient to characterize, since it vanishes on $\mathcal{F}$. Hence, in order to measure this we introduce the following \emph{projected distance} induced by the projection:
\[
\delta_{\cF}(\theta,\theta'):=\norm{\Pi_{\cF}(\theta)-\Pi_{\cF}(\theta')}.
\]
Note that the this is a pseudometric because it is symmetric, satisfies the triangle inequality, and vanishes precisely on pairs with equal projections (so it does \emph{not} separate points in the same fibre $\Pi_{\cF}^{-1}(\theta)$). However, to accommodate for a more general class of pseudometrics, we define the following:

\begin{definition}[Admissible pseudometric]\label{def:pseudometric}
A map $\rho:V\times V\to\R_{\ge0}$ is an \emph{admissible pseudometric} for $\cF$ if:
\begin{enumerate}[label=(A\arabic*),leftmargin=1.6em]
\item $\rho$ is a pseudometric: $\rho(x,x)=0$, $\rho(\theta,\theta')=\rho(\theta',\theta)$, and
$\rho(\theta,\theta^*)\le\rho(\theta,\theta')+\rho(\theta',\theta^*)$ for all $\theta,\theta',\theta^*\in V$;
\item there are constants $0<c_\rho\le C_\rho<\infty$ such that for all $\theta,\theta'\in V$,
\begin{equation}\label{eq:admissible}
c_\rho\,\delta_{\cF}(\theta,\theta')\;\le\;\rho(\theta,\theta')\;\le\;C_\rho\,\delta_{\cF}(\theta,\theta').
\end{equation}
\end{enumerate}
\end{definition}

Condition~\eqref{eq:admissible} says that $\rho$ and the projected distance $\delta_\cF$ are Lipschitz equivalent: $\rho$ measures exactly the projected geometry. With the above definitions, we are able to state the following results.

\begin{lemma}[Normal--tangential decomposition of forgetting]\label{lem:nonflat-decomp}
Let $f_A$ be $L_A$-Lipschitz and let $\theta_A\in\cF$. For every $\theta$,
\[
f_A(\theta)-f_A(\theta_A)\;\le\;L_A\,d(\theta)+L_A\,\delta_\cF(\theta,\theta_A),
\]
where $d(\theta)=\norm{\theta-\Pi_\cF(\theta)}$ is the normal (residual) drift and
$\delta_\cF(\theta,\theta_A)=\norm{\Pi_\cF(\theta)-\theta_A}$ is the tangential (projected)
drift. The flatness assumption $f_A|_\cF\equiv f_A(\theta_A)$
is exactly the case
$f_A(\Pi_\cF(\theta))-f_A(\theta_A)=0$ in which the tangential term vanishes.
\end{lemma}

\begin{proof}
$f_A(\theta)-f_A(\theta_A)
=[f_A(\theta)-f_A(\Pi_\cF(\theta))]+[f_A(\Pi_\cF(\theta))-f_A(\theta_A)]
\le L_A\norm{\theta-\Pi_\cF(\theta)}+L_A\norm{\Pi_\cF(\theta)-\theta_A}$.
\end{proof}

\begin{remark}[Only the lower-bound is relevant]\label{rem:bilipschitz-role}
Since $c_\rho\delta_\cF\le\rho$, the tangential forgetting of
Lemma ~\ref{lem:nonflat-decomp} is bounded by $\tfrac{L_A}{c_\rho}\rho(\theta_t,\theta_A)$.
Hence, only this half of the bi-Lipschitz condition is used in the stability--plasticity
analysis.
\end{remark}

\subsubsection{Gradient-residual orthogonality alone is not enough}
Upon introducing the pseudometric, we gained the insight that forgetting is controlled by the tangential forgetting drift, which is in turn controlled by the pseudometric $\delta_F$, and that the regularizer as defined in \eqref{eq:update}, which covers the regularization updates used in prior research, only controls the normal component of forgetting. Through this intuition, we state the following result which indicates that the gradient-residual orthogonality condition (introduced in Definition \ref{def:mo}) alone may not be sufficient to avoid the plasticity-stability dilemma.

\begin{theorem}[Non-flat forgetting: stability decays, plasticity accumulates]\label{thm:nonflat}
Let $f_A$ be $L_A$-Lipschitz on $V$ (not necessarily flat on $\cF$). Under Assumption~\ref{ass:oracle},
the schedule \eqref{eq:schedule}, and gradient-residual orthogonality \eqref{eq:mo},
\[
\E\bigl[f_A(\theta_t)-f_A(\theta_A)\bigr]
\;\le\;L_A\,\E[d(\theta_t)]+L_A\,\E[\delta_\cF(\theta_t,\theta_A)]
\;\le\;L_A\,O\bigl(\sigma\,t^{-(1-\alpha)/2}\bigr)
+L_A\Bigl(\delta_\cF(\theta_1,\theta_A)+\sigma\sum_{s<t}\eta_s\Bigr).
\]
The \emph{normal} forgetting tends to $0$ at rate $O(\sigma\,t^{-(1-\alpha)/2})$, while the
\emph{tangential} forgetting is at most
$L_A\bigl(\delta_\cF(\theta_1,\theta_A)+\sigma\sum_{s<t}\eta_s\bigr)=O(\sqrt t)$ and is
\emph{not} driven to zero by the regularizer. If in addition the projected iterates
converge in $L^1$ to some $\theta_C^\cF\in\cF$, i.e.\
$\E[\delta_\cF(\theta_t,\theta_C^\cF)]\to0$, then
\[
\limsup_{t\to\infty}\ \E\bigl[f_A(\theta_t)-f_A(\theta_A)\bigr]
\;\le\;L_A\,\delta_\cF(\theta_C^\cF,\theta_A).
\]
A sufficient condition for this $L^1$-convergence (affine anchor, pullback current task with
strongly convex restriction, deterministic oracle) is Lemma~\ref{lem:tangential-convergence}
in the appendix.
\end{theorem}

Note that this non-flat case still contains the normal component, where the normal forgetting is handled by Theorem~\ref{thm:dilemma-general}; since we have introduced two components, both tangential and normal, we expect to a version of the dilemma, where both normal and tangential forgetting occurs. This, however, we defer to section \ref{sec:full-dilemma}. We now turn our attention to quantifying the tangential part precisely first.

\subsubsection{The sharp tangential price}
One way to interpret the results above is that tangential forgetting creates a ``price", which is or less a precise quantity for
relaxing flatness, and we now make that precisely determine that quantity. The tangential Lipschitz constant
$L_A^\mathcal{F}$ of Definition~\ref{def:approx-flat} refines 
Lemma~\ref{lem:nonflat-decomp} with a sharper constant for the tangential term.

\begin{proposition}[Sharp normal--tangential decomposition]\label{prop:sharp-decomp}
Let $f_A$ be $L_A$-Lipschitz on $V$, and let $L_A^\mathcal{F}$ be its tangential Lipschitz constant on
$\cF$ (Definition~\ref{def:approx-flat}). Then for every $\theta\in V$,
\[
f_A(\theta)-f_A(\theta_A)\;\le\;L_A\,d(\theta)+L_A^\mathcal{F}\,\delta_\cF(\theta,\theta_A),
\]
where $d(\theta)=\norm{\theta-\Pi_\cF(\theta)}$ and
$\delta_\cF(\theta,\theta_A)=\norm{\Pi_\cF(\theta)-\theta_A}$.
\end{proposition}
\begin{proof}
Since $\Pi_\cF(\theta)\in\cF$ and $\theta_A\in\cF$,
\[
f_A(\theta)-f_A(\theta_A)
=\bigl[f_A(\theta)-f_A(\Pi_\cF(\theta))\bigr]
+\bigl[f_A(\Pi_\cF(\theta))-f_A(\theta_A)\bigr]
\;\le\;L_A\norm{\theta-\Pi_\cF(\theta)}
+L_A^\mathcal{F}\norm{\Pi_\cF(\theta)-\theta_A},
\]
where the first term uses $L_A$-Lipschitz continuity on $V$ and the second uses the definition
of $L_A^\mathcal{F}$ (both arguments lie in $\cF$).
\end{proof}

We now state the following results.

\begin{theorem}[Possibility under approximate flatness]\label{thm:approx-flat-possibility}
Let $\cF\subseteq V$ be nonempty closed convex. Let $f_A$ be $L_A$-Lipschitz on $V$ with
tangential Lipschitz constant $L_A^\mathcal{F}$ on $\cF$ (Definition~\ref{def:approx-flat}), and let
$f_C$ be $L$-smooth and bounded below. Under Assumption~\ref{ass:oracle}, the schedule
\eqref{eq:schedule}, and gradient-residual orthogonality \eqref{eq:mo},
\[
\E\bigl[f_A(\theta_t)-f_A(\theta_A)\bigr]
\;\le\;L_A\,\E[d(\theta_t)]+L_A^\mathcal{F}\,\E[\delta_\cF(\theta_t,\theta_A)]
\;\le\;L_A\,O\bigl(\sigma\,t^{-(1-\alpha)/2}\bigr)
+L_A^\mathcal{F}\Bigl(\delta_\cF(\theta_1,\theta_A)+\sigma\sum_{s<t}\eta_s\Bigr),
\]
where the normal term is bounded by Theorem~\ref{thm:possibility}\textup{(i)} and the
tangential term by Lemma~\ref{lem:normal-only}. The normal forgetting tends to $0$, while the
tangential forgetting is at most $L_A^\mathcal{F}$ times the tangential path length
$\delta_\cF(\theta_1,\theta_A)+\sigma\sum_{s<t}\eta_s$.
\end{theorem}

\begin{corollary}[Sharp tangential limit]\label{cor:approx-flat-limit}
Under the hypotheses of Theorem~\ref{thm:approx-flat-possibility}, if the projected iterates
converge in $L^1$ to some $\theta_C^\cF\in\cF$, i.e.\
$\E[\delta_\cF(\theta_t,\theta_C^\cF)]\to0$, then
\[
\limsup_{t\to\infty}\ \E\bigl[f_A(\theta_t)-f_A(\theta_A)\bigr]
\;\le\;L_A^\mathcal{F}\,\delta_\cF(\theta_C^\cF,\theta_A).
\]
\end{corollary}

\begin{theorem}[Impossibility: the tangential drift persists for every $\mu>0$]\label{thm:approx-flat-impossibility}
Let $V$ be any inner-product space with $\dim V\ge2$, let $n$ be a unit vector,
$\cF=\{\theta:\ip{n}{\theta-\theta_A}=0\}$ the hyperplane through $\theta_A$, and let $u\perp n$
be a unit vector (a tangent direction of $\cF$). Under the schedule \eqref{eq:schedule}, for
every $\mu>0$ and $\delta_{\mathrm{tang}}>0$ there exist a $\mu$-approximately flat $f_A$ and
a gradient-residual orthogonal current task $f_C$ such that, along the trajectory of \eqref{eq:update},
\[
\delta_\cF(\theta_t,\theta_A)\;\longrightarrow\;\delta_{\mathrm{tang}},
\qquad
d(\theta_t)\;\longrightarrow\;0,
\qquad
f_A(\theta_t)-f_A(\theta_A)\;\longrightarrow\;\mu\,\delta_{\mathrm{tang}},
\]
deterministically. In particular the forgetting limit is $0$ if and only if $\mu=0$
(equivalently, $f_A$ is exactly flat on $\cF$).
\end{theorem}

\subsection{Full dilemma}
\label{sec:full-dilemma}
This subsection treats the case where both normal
interference ($\varepsilon>0$) and non-flatness ($L_A^\mathcal{F}>0$) are present. When both normal and tangential interference are active, we have the following dilemma.

\begin{theorem}[Non-flat dilemma]\label{thm:nonflat-dilemma}
Let \(\cF\subseteq V\) be closed convex and let \(f_A\) be
\(L_A\)-Lipschitz with \(\theta_A\in\cF\). Under
Assumption~\ref{ass:oracle}, the schedule \eqref{eq:schedule}, and normal
interference \eqref{eq:interference-general} at level
\(\varepsilon>0\):
\begin{enumerate}[label=(\roman*),leftmargin=1.6em]
\item \emph{Normal axis.}
\[
\mathbb E[d(\theta_t)]
\ge\frac{\varepsilon\eta_0}{\lambda_0}
t^{\alpha-1/2}(1+o(1)).
\]
If \(f_A\) satisfies
\(f_A(\theta)-f_A(\Pi_\cF(\theta))\ge c_{\mathrm n}d(\theta)\), then
\[
\mathbb E\bigl[f_A(\theta_t)-f_A(\Pi_\cF(\theta_t))\bigr]
\ge c_{\mathrm n}\frac{\varepsilon\eta_0}{\lambda_0}
t^{\alpha-1/2}(1+o(1)),
\]
and this normal-forgetting floor does not vanish for
\(\alpha\ge\frac12\).

\item \emph{Tangential axis.}
Put \(z_t:=\Pi_\cF(\theta_t)\). If
\(z_t\to z_\infty\in\cF\) in \(L^1\), then
\[
\mathbb E\bigl[f_A(z_t)-f_A(\theta_A)\bigr]
\longrightarrow f_A(z_\infty)-f_A(\theta_A).
\]
In particular, if \(f_A(z_\infty)>f_A(\theta_A)\), the tangential
component of forgetting has a strictly positive limit. If \(f_A\) is
\(\mu\)-strongly convex on \(\cF\) with minimizer \(\theta_A\), then
\[
f_A(\Pi_\cF(\theta_t))-f_A(\theta_A)
\ge\frac{\mu}{2}\,
\delta_\cF(\theta_t,\theta_A)^2.
\]

\item \emph{Plasticity floor.}
\[
\min_{1\le t\le T}\mathbb E\|\nabla f_C(\theta_t)\|
\ge\varepsilon.
\]
\end{enumerate}
Consequently, the two objectives in
Definition~\ref{def:dilemma} cannot both be attained for any
\(\alpha\in[0,1)\).
\end{theorem}

The reason why the forgetting does not vanish in the non-flat anchor set setting for any
$\alpha\in[0,1)$ is that for $\alpha\ge\tfrac12$ the normal part carries the floor above, while for
\emph{all} $\alpha$ the tangential part persists (it is the plasticity measured by the
pseudometric). Hence, flatness is exactly the assumption that removes the tangential term and reduces
forgetting to the normal part of Theorem~\ref{thm:dilemma-general}. To illustrate the theorem, we provide the following example.

\begin{example}[Two-axis conflict with a quartic tangential anchor; non-flat]\label{ex:nonflat-quartic}
Let $V=\R^2$, $\cF=\{\theta_1=a\}$, and $\theta_A=(a,b)$. Then $\Pi_\cF(\theta)=(a,\theta_2)$,
$r(\theta)=(\theta_1-a,0)$, and $\delta_\cF(\theta,\theta_A)=\lvert\theta_2-b\rvert$. Let the
anchor loss be \emph{non-flat and non-quadratic} in the tangential coordinate,
\[
f_A(\theta)=\tfrac12(\theta_1-a)^2+\tfrac14(\theta_2-b)^4,
\]
which on $\cF$ equals $\tfrac14(\theta_2-b)^4$, and let
\[
f_C(\theta)=\tfrac12(\theta_1-c_1)^2+\tfrac14(\theta_2-c_2)^4,\qquad c_1\neq a,\ c_2\neq b .
\]
The coordinates decouple. On the \emph{normal} axis, writing $x_t=\theta_{1,t}-a$ and
$\delta=a-c_1$,
\[
x_{t+1}=(1-\lambda_t-\eta_t)\,x_t-\eta_t\,\delta,
\]
so $x_t\to0$ for $\alpha<\tfrac12$ and $x_t\to-\delta$ for $\alpha>\tfrac12$
(Theorem~\ref{thm:quadratic-conflict}). On the \emph{tangential} axis the coordinate is
\emph{unregularized} and descends the convex quartic,
\[
\theta_{2,t+1}=\theta_{2,t}-\eta_t(\theta_{2,t}-c_2)^3\ \longrightarrow\ c_2
\qquad
\bigl(\text{set }y_t=\theta_{2,t}-c_2:\ y_{t+1}=y_t(1-\eta_t y_t^2),\ \ y_t\sim(4\eta_0)^{-1/2}t^{-1/4}\to0\bigr),
\]
so $\delta_\cF(\theta_t,\theta_A)\to\lvert c_2-b\rvert$. Hence the forgetting is
\[
f_A(\theta_t)-f_A(\theta_A)
=\tfrac12(\theta_{1,t}-a)^2+\tfrac14(\theta_{2,t}-b)^4
\ \longrightarrow\
\begin{cases}
\tfrac14(c_2-b)^4,&\alpha<\tfrac12,\\[2pt]
\tfrac12\delta^2+\tfrac14(c_2-b)^4,&\alpha>\tfrac12.
\end{cases}
\]
Even with $\alpha<\tfrac12$, which eliminates the normal drift, forgetting converges to the
\emph{tangential} gap $\tfrac14(c_2-b)^4$, that is, a quartic price of
plasticity, incurred because $f_A$ is not flat on $\cF$.
\end{example}

Example \ref{ex:nonflat-quartic} is a qualitative synthesis of the dilemma, but the floors can be made precise.

\begin{theorem}\label{thm:approx-flat-dilemma}
Let $n$ be a unit vector, $\cF=\{\theta:\ip{n}{\theta-\theta_A}=0\}$, and $u\perp n$ a unit
vector. Let $L_A^\mathcal{F}>0$, $\varepsilon>0$, and $\delta_{\mathrm{tang}}>0$. Under the schedule
\eqref{eq:schedule} there exist a $L_A^\mathcal{F}$-approximately flat $f_A$ and an $L$-smooth $f_C$
with normal interference at level $\varepsilon$ \eqref{eq:interference-general} (possibly
unbounded below, as in Theorem~\ref{thm:dilemma-approx}) such that, along the trajectory of
\eqref{eq:update},
\[
f_A(\theta_t)-f_A(\theta_A)
\;=\;\frac12\Bigl(\frac{\varepsilon\eta_0}{\lambda_0}\Bigr)^2 t^{2\alpha-1}\,(1+o(1))
+L_A^\mathcal{F}\,\delta_{\mathrm{tang}}\,(1+o(1))
\]
deterministically. In particular,
\begin{enumerate}[label=(\roman*),leftmargin=1.6em]
\item the normal floor
$\tfrac12\bigl(\tfrac{\varepsilon\eta_0}{\lambda_0}\bigr)^2t^{2\alpha-1}(1+o(1))$ depends only
on $(\varepsilon,\eta_0,\lambda_0,\alpha)$ --- not on $L_A^\mathcal{F}$ and not on $f_A|_\cF$;
\item the tangential price $L_A^\mathcal{F}\delta_{\mathrm{tang}}(1+o(1))$ depends only on
$(L_A^\mathcal{F},\delta_{\mathrm{tang}})$ --- not on $\varepsilon$ and not on $\alpha$;
\item the tangential price is positive for every $L_A^\mathcal{F}>0$, and it vanishes if and only if
$L_A^\mathcal{F}=0$ (exact flatness).
\end{enumerate}
\end{theorem}

\section{Contents in Appendix}

While we have provided precise theoretical results, for readers who are interested, we have also conducted a numerical verification on some specific examples (see section \ref{sec:numerical}) demonstrating that our theorems also provide precise rates for several examples. The appendix also contains proofs of all theorems presented in this paper (see section \ref{sec:proofs}).

\section{Conclusion}

In our novel unified framework that recovers both projection and regularization methods, we have investigated the stability--plasticity dilemma across both. Our analysis has identified tangential forgetting as a distinct mechanism of forgetting that persists even when displacement from the anchor set is controlled. By introducing the normal interference level \(\epsilon\), the tangential Lipschitz constant \(L_A^\mathcal{F}\), and the projection distance limit \(\delta_{\mathrm{tang}}\), we have classified the problems into four cases—no dilemma, normal dilemma, tangential dilemma, and full dilemma—and establish explicit rates for stability--plasticity and thresholds for each. In the affine setting for $\mathcal{F}$, we have characterized the dilemma via the exponent $\alpha = 1/2$ of the decaying regularization schedule and also derive the selected-coordinate Pareto tradeoff for the quadratic conflict. Overall, our results and definitions have established a unified framework for analyzing the stability--plasticity dilemma in projection and regularization methods.

Promising directions for future research include:
\begin{enumerate}
    \item Developing algorithms explicitly designed to penalize tangential drift, as existing regularization methods fail to mitigate tangential forgetting.
    \item Extending our analysis beyond closed, convex anchor sets $\mathcal{F}$ to more general geometric settings and to multiple task settings.
    \item Generalizing the framework to encompass other continual learning paradigms, such as replay-based methods.
\end{enumerate}

\subsubsection*{Broader Impact Statement}
% Broader impact statement
% If their work carries a significant risk of harm, authors are required to include a Statement of Broader Impact. The statement should include a concise, concrete description of potential positive and negative societal impact, as well as a discussion of possible mitigations. Please read the discussion in the Ethics Guidelines for an in depth discussion of possible risks and mitigating factors.  
Continual learning systems hold the promise of models that accumulate knowledge over time, and their main practical benefit is efficiency: a model that retains what it has learned needs to be retrained far less often, which reduces the compute, energy, and data spent on training. This paper advances that goal by providing a unified framework that explains when previous-task performance can be preserved and what it costs when it cannot, covering the two most widely used families of continual learning methods, projection and regularization. Its results give practitioners concrete guidance: a sharp threshold for the regularizer's decay schedule, exact prices for the two interference mechanisms, and a newly identified source of forgetting, tangential forgetting, that explains why existing regularizers continue to forget. We expect our framework to support the design of more reliable and more efficient continual learning systems across the many applications in which models are updated over time. Our focus is largely on analysis of specific methods, so we expect no direct negative impact to society. 

\bibliography{tmlr}
\bibliographystyle{tmlr}

\appendix
\section{Appendix}
\subsection{Further Examples of the Update}
\label{app:update-examples}

\begin{example}[Gradient Projection Memory \citep{saha2021}]\label{ex:gpm}
GPM applies the same device layer-wise in feature space: it stores the top singular directions
of the anchor-task activations as a core subspace $S$, and projects the current-task gradient
onto its complement,
\[
\theta_{t+1}=\theta_t-\eta_t\,(I-P)\,g_t,
\qquad
P=\Pi_S\ \ (\text{layer-wise}).
\]
The anchor set is again the affine subspace
$\cF=\theta_A+\ker P=\{\theta:\ P(\theta-\theta_A)=0\}$
(layer-wise), with residual $r(\theta)=P(\theta-\theta_A)$; this is \eqref{eq:update} with
$\lambda_t=0$ and the projected gradient $(I-P)g_t$, imposing $P\nabla f_C=0$ exactly on the
possibly truncated core subspace.
\end{example}

\begin{example}[Synaptic Intelligence \citep{zenke2017}]\label{ex:si}
Synaptic Intelligence is the same pull-to-point instance as Example~\ref{ex:ewc}, with the
Fisher weights replaced by a path-integral importance
$\Omega=\operatorname{diag}(\Omega_i)$:
\[
\theta_{t+1}=\theta_t-\eta_t\,g_t-\eta_t c\,\Omega\,(\theta_t-\theta_A),
\]
for fixed $c$; the anchor set is the singleton $\cF=\{\theta_A\}$ and the stability term is
$\eta_t c\,\Omega\,(\theta_t-\theta_A)$.
\end{example}

\begin{example}[Memory Aware Synapses \citep{aljundi2018}]\label{ex:mas}
Memory Aware Synapses is the same pull-to-point instance with the output-sensitivity importance
$\Omega_i=\E\|\partial f_A/\partial\theta_i\|$:
\[
\theta_{t+1}=\theta_t-\eta_t\,g_t-\eta_t\lambda\,\Omega\,(\theta_t-\theta_A),
\]
the anchor set is the singleton $\cF=\{\theta_A\}$, and the stability term is
$\eta_t\lambda\,\Omega\,(\theta_t-\theta_A)$.
\end{example}

\begin{example}[Structural regularization \citep{li2025}]\label{ex:structural}
Structural regularization penalizes the squared distance to the anchor parameter measured
through a low-rank matrix $W$,
\[
\theta_{t+1}=\theta_t-\eta_t\,g_t-\eta_t\lambda\,W^\top W\,(\theta_t-\theta_A),
\]
the explicit-gradient form of the penalty $\|W(\theta-\theta_A)\|^2$. In our framework the
anchor set is the affine subspace
\[
\cF=\theta_A+\ker W=\{\theta:\ W(\theta-\theta_A)=0\},
\]
whose residual is the orthogonal projection
$r(\theta)=\Pi_{\operatorname{row}(W)}(\theta-\theta_A)$; the stability term is the
$W$-weighted residual $\eta_t\lambda\,W^\top W\,(\theta_t-\theta_A)$, which equals
$\eta_t\lambda\,r(\theta_t)$ when $W$ is a partial isometry ($WW^\top=I$). This is the
pull-to-subspace special case of \eqref{eq:update}.
\end{example}

\begin{example}[Moving-anchor ridge and proximal methods \citep{levinstein2025,caidiakonikolas2025}]\label{ex:moving-anchor}
These methods use a singleton anchor at the \emph{previous} iterate,
$\cF_t=\{\theta_{t-1}\}$, with residual $r(\theta)=\theta-\theta_{t-1}$, and take the
\emph{implicit} step (the exact ridge or proximal solution)
\[
\theta_{t+1}
=\operatorname*{arg\,min}_{\theta}\ \tfrac12\|X_t\theta-y_t\|^2+\tfrac{\lambda_t}{2}\|\theta-\theta_t\|^2,
\]
with $\lambda_t$ increasing \citep{levinstein2025} or constant \citep{caidiakonikolas2025}.
This is the implicit and moving-anchor limit of \eqref{eq:update}: our update is a single
explicit step on the same objective, but with a \emph{fixed} anchor set and a \emph{decaying}
$\lambda_t$.
\end{example}

\section{Numerical Verification}
\label{sec:numerical}

In this section, we numerically verify the rates, the floors, and the two axes of forgetting, which are predicted by our theorems. The verification can be summarized in the following table, which shows the pairing of the experiment and the result.

\begin{table}[h]
\caption{Each (numerical) experiment and the result it verifies.}
\label{tab:pairing}
\begin{center}
\begin{tabular}{l|l}
experiment & result verified \\
\hline
drift and convergence rates (flat) & Lemma~\ref{lem:decay}, Theorem~\ref{thm:possibility}\textup{(i),(iii)} \\
the floors are attained (flat) & Theorem~\ref{thm:dilemma-general}, Theorem~\ref{thm:dilemma-approx} \\
the frontier at every iterate (flat) & Proposition~\ref{prop:schedule-free}, Corollary~\ref{cor:pareto} \\
the two axes (non-flat) & Theorem~\ref{thm:nonflat-dilemma} \\
the non-flat price (non-flat) & Lemma~\ref{lem:normal-only}, Theorems~\ref{thm:nonflat}, \ref{thm:approx-flat-impossibility} \\
\end{tabular}
\end{center}
\end{table}

We provide the full setup in Appendix~\ref{app:experiments}. All experiments are
deterministic except the first, whose noise enters a closed-form second moment.

\subsection{Drift and convergence rates (flat case)}

\emph{Setting.} The rotated quadratic pair of Example~\ref{ex:rotated}, with zero-mean noise
and $\alpha\in\{0,0.25,0.5\}$.

\emph{Prediction.} Lemma~\ref{lem:decay} predicts the slope $\alpha-1$ for
$\E[d(\theta_t)^2]$ in the log--log plane, and Theorem~\ref{thm:possibility}\textup{(iii)}
predicts the convergence rate $O(T^{-1/2}\log T)$ for the gradient, independently of
$\alpha$: the convergence curves of the three values of $\alpha$ must coincide, because the
current-task coordinate of the recursion in Example~\ref{ex:rotated} does not involve
$\lambda_t$.

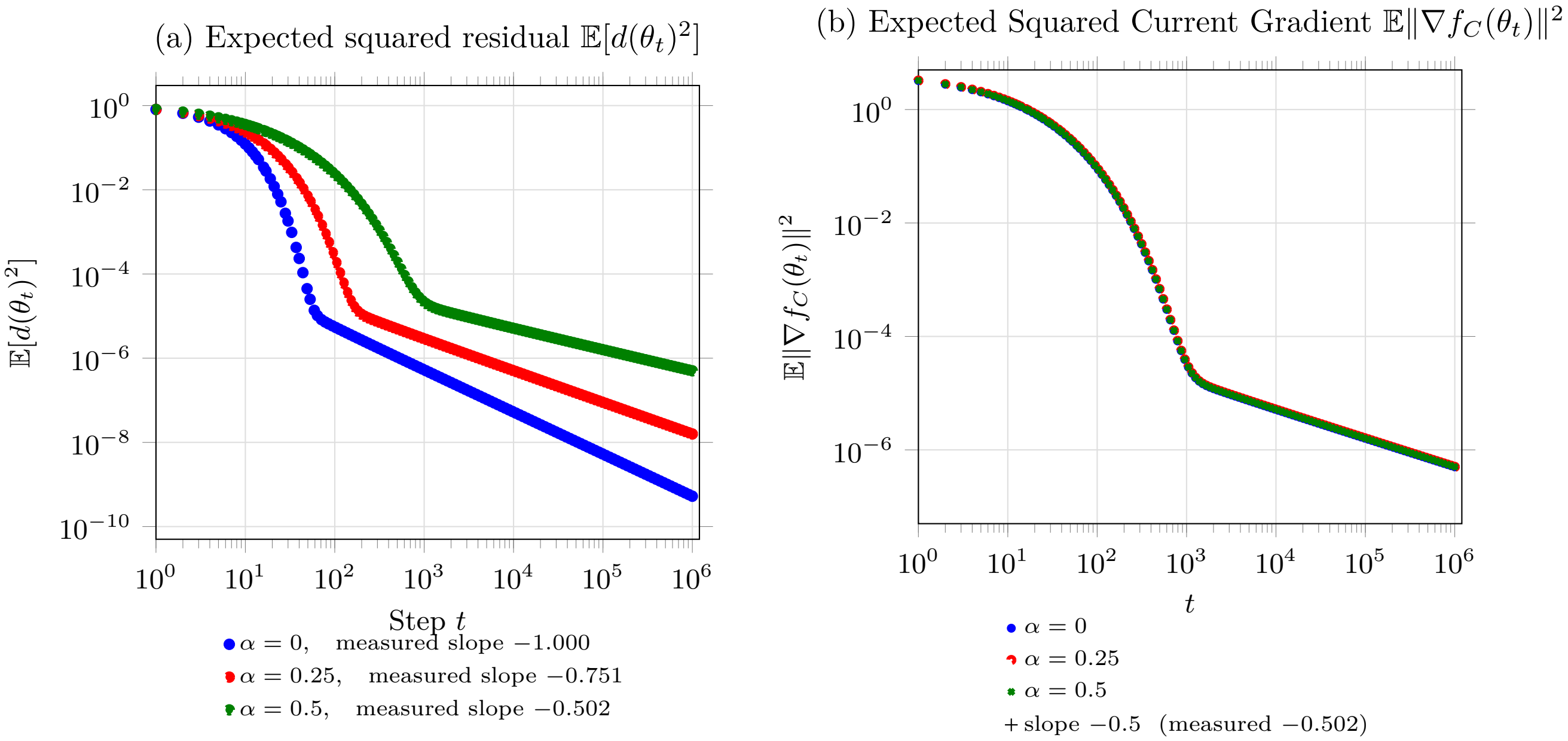
\begin{figure}[h]
\centering
\begin{tikzpicture}
  % Panel (a): second moment of the drift
  \begin{loglogaxis}[
      name=axa, width=0.46\textwidth, height=6.6cm,
      xlabel={Step $t$}, ylabel={$\mathbb{E}[d(\theta_t)^2]$},
      title={(a)  Expected squared residual $\mathbb{E}[d(\theta_t)^2]$},
      xtickten={0,...,6}, xmin=1, xmax=1.2e6,
      ytickten={-10,-8,-6,-4,-2,0}, ymin=5e-11, ymax=3,
      legend style={at={(0.5,-0.18)}, anchor=north},
    ]
    \addplot[myblue,  only marks, mark=*, mark size=1.2pt] table[x=t, y=a2_0]   {figures/data/exp1_a.dat};
    \addlegendentry{$\alpha=0$, \ \ measured slope $-1.000$}
    \addplot[myred,   only marks, mark=*, mark size=1.2pt] table[x=t, y=a2_025] {figures/data/exp1_a.dat};
    \addlegendentry{$\alpha=0.25$, \ \ measured slope $-0.751$}
    \addplot[mygreen, only marks, mark=*, mark size=1.2pt] table[x=t, y=a2_05]  {figures/data/exp1_a.dat};
    \addlegendentry{$\alpha=0.5$, \ \ measured slope $-0.502$}
  \end{loglogaxis}
  % Panel (b): squared gradient norm, alpha-independent (three coincident samples)
  \begin{loglogaxis}[
      at={(axa.outer east)}, anchor=outer west, xshift=14pt,
      width=0.46\textwidth, height=6.6cm,
      xlabel={$t$}, ylabel={$\mathbb{E}\|\nabla f_C(\theta_t)\|^2$},
      title={(b)  Expected Squared Current Gradient $\mathbb{E}\|\nabla f_C(\theta_t)\|^2$},
      xtickten={0,...,6}, xmin=1, xmax=1.2e6,
      ytickten={-6,-4,-2,0}, ymin=5e-8, ymax=5,
      legend style={at={(0.5,-0.18)}, anchor=north},
    ]
    \addplot[myblue,  only marks, mark=*, mark size=0.8pt] table[x=t, y=b2_0]   {figures/data/exp1_b.dat};
    \addlegendentry{$\alpha=0$}
    \addplot[myred,   only marks, mark=o, mark size=1.0pt] table[x=t, y=b2_025] {figures/data/exp1_b.dat};
    \addlegendentry{$\alpha=0.25$}
    \addplot[mygreen, only marks, mark=x, mark size=1.2pt] table[x=t, y=b2_05]  {figures/data/exp1_b.dat};
    \addlegendentry{$\alpha=0.5$}
    \addlegendimage{only marks, mark=+, mark size=2pt, black}
    \addlegendentry{slope $-0.5$ \ (measured $-0.502$)}
  \end{loglogaxis}
\end{tikzpicture}
\caption{Drift and convergence rates in the rotated quadratic pair. We compute the value of the exact second moment. (a) For each graph (blue, red, green), there is a kink at around $\mathbb{E} [d(\theta_t)^2] = 10^{-5}$. This kink is caused by the initial drift. Afterwards, we see each curve's slope converging to the theoretical slope, due to the regularizer contracting the drift; more specifically, this second
moment of the drift follows the power law $t^{\alpha-1}$ of Lemma~\ref{lem:decay} for
$\alpha\in\{0,0.25,0.5\}$. (b) The squared gradient norm decays with slope $-0.5$ and is independent of $\alpha$, as predicted by Theorem~\ref{thm:possibility}\textup{(iii)}; the
three samples coincide because the current-task recursion does not involve the
regularizer.}\label{fig:exp1}
\end{figure}

\emph{Result.} Figure~\ref{fig:exp1} shows both panels. Each marker is one computed value of
the exact second moment; no curve is fitted. The measured drift slopes are the
theory slopes $\alpha-1$ to two decimals ($-1.000$, $-0.751$, $-0.502$ against $-1$,
$-0.75$, $-0.5$), and the second panel confirms the $\alpha$-independence: the three
convergence samples coincide exactly, with the slope $-0.502$ against the $-0.5$ of the
theorem.

For the spherical angular task of Example~\ref{ex:quartic-sphere} with $R=1$, the same
decoupling holds on a curved anchor: the radius converges to $R$ and the angle to $0$,
confirming the radial/angular split used in Section~\ref{sec:stability-plasticity}.

\subsection{The floors are attained (flat case)}

\emph{Setting.} $\cF=\{\theta_1=0\}$ in $\R^2$, $f_A(\theta)=\tfrac12\theta_1^2$,
$f_C(\theta)=-\varepsilon\theta_1+\tfrac12(\theta_2-\delta_{\mathrm{tang}})^2$, deterministic,
$\alpha\in\{0,0.25,0.5,0.75\}$, $\varepsilon\in\{0.01,0.1\}$. This is the example of
Theorem~\ref{thm:dilemma-approx} with the tangential quadratic added.

\emph{Prediction.} Theorem~\ref{thm:dilemma-general} predicts the slope $\alpha-1/2$ for the
drift and the slope $2\alpha-1$ for the forgetting, with the sign change at
$\alpha=\tfrac12$; Theorem~\ref{thm:dilemma-approx} predicts that the gradient decreases to
$\varepsilon$ and never below it.

\begin{figure}[h]
\centering
\begin{tikzpicture}
  % Panel (a): drift, slope alpha - 1/2
  \begin{loglogaxis}[
      name=axa, width=0.31\textwidth, height=6.6cm,
      xlabel={$t$}, title={(a)  $d(\theta_t)$},
      xtickten={0,...,6}, xmin=1e3, xmax=1.2e6,
      ytickten={-4,-3,-2,-1,0}, ymin=2e-5, ymax=5,
    ]
    \addplot[myblue,   only marks, mark=*, mark size=0.8pt, mark repeat=4] table[x=t, y=d0]   {figures/data/exp2_a.dat};
    \addplot[myred,    only marks, mark=*, mark size=0.8pt, mark repeat=4] table[x=t, y=d025] {figures/data/exp2_a.dat};
    \addplot[mygreen,  only marks, mark=*, mark size=0.8pt, mark repeat=4] table[x=t, y=d05]  {figures/data/exp2_a.dat};
    \addplot[myorange, only marks, mark=*, mark size=0.8pt, mark repeat=4] table[x=t, y=d075] {figures/data/exp2_a.dat};
  \end{loglogaxis}

  % Panel (b): forgetting, slope 2*alpha - 1
  \begin{loglogaxis}[
      name=axb, at={(axa.outer east)}, anchor=outer west, xshift=10pt,
      width=0.31\textwidth, height=6.6cm,
      xlabel={$t$}, title={(b)  $f_A(\theta_t)-f_A(\theta_A)$},
      xtickten={0,...,6}, xmin=1e3, xmax=1.2e6,
      ytickten={-8,-6,-4,-2,0}, ymin=5e-10, ymax=8,
    ]
    \addplot[myblue,   only marks, mark=*, mark size=0.8pt, mark repeat=4] table[x=t, y=f0]   {figures/data/exp2_b.dat};
    \addplot[myred,    only marks, mark=*, mark size=0.8pt, mark repeat=4] table[x=t, y=f025] {figures/data/exp2_b.dat};
    \addplot[mygreen,  only marks, mark=*, mark size=0.8pt, mark repeat=4] table[x=t, y=f05]  {figures/data/exp2_b.dat};
    \addplot[myorange, only marks, mark=*, mark size=0.8pt, mark repeat=4] table[x=t, y=f075] {figures/data/exp2_b.dat};
  \end{loglogaxis}

  % Panel (c): gradient, decreasing to epsilon from above (four coincident samples)
  \begin{loglogaxis}[
      name=axc, at={(axb.outer east)}, anchor=outer west, xshift=10pt,
      width=0.31\textwidth, height=6.6cm,
      xlabel={$t$}, title={(c)  $\|\nabla f_C(\theta_t)\|$},
      xtickten={0,...,6}, xmin=1e3, xmax=1.2e6,
      ytickten={-1,0}, yticklabels={$0.1$,$1$}, ymin=0.09, ymax=2.2,
      legend to name=exp2legend,
      legend columns=-1,
      legend style={
          draw=gray!50, fill=white, rounded corners=2pt,
          font=\scriptsize, column sep=8pt,
      },
      legend image post style={mark size=2pt},
    ]
    \addplot[myblue,   only marks, mark=*, mark size=0.7pt, mark repeat=4] table[x=t, y=g0]   {figures/data/exp2_c.dat};
    \addlegendentry{$\alpha=0$}
    \addplot[myred,    only marks, mark=o, mark size=0.9pt, mark repeat=4] table[x=t, y=g025] {figures/data/exp2_c.dat};
    \addlegendentry{$\alpha=0.25$}
    \addplot[mygreen,  only marks, mark=x, mark size=1.1pt, mark repeat=4] table[x=t, y=g05]  {figures/data/exp2_c.dat};
    \addlegendentry{$\alpha=0.5$}
    \addplot[myorange, only marks, mark=triangle, mark size=1.1pt, mark repeat=4] table[x=t, y=g075] {figures/data/exp2_c.dat};
    \addlegendentry{$\alpha=0.75$}
    \addplot[black, thick, dashed, domain=1e3:1.2e6] {0.1};
    \addlegendentry{$\varepsilon=0.1$}
  \end{loglogaxis}
\end{tikzpicture}

\vspace{4pt}
\pgfplotslegendfromname{exp2legend}

\caption{The floors of the dilemma, on the witness
$f_C(\theta)=-\varepsilon\theta_1+\tfrac12(\theta_2-\delta_{\mathrm{tang}})^2$ with
$\varepsilon=0.1$. Each marker is one iterate of the deterministic recursion (every $1000$th
step shown). (a) The drift follows $t^{\alpha-1/2}$. (b) The forgetting follows
$t^{2\alpha-1}$: it decays for $\alpha<0.5$, is constant for $\alpha=0.5$, and grows for
$\alpha=0.75$. (c) The gradient decreases to $\varepsilon$ from above and never drops below
it, for every $\alpha$; the four samples coincide and the dashed line is the predicted floor
$\varepsilon=0.1$.}\label{fig:exp2}
\end{figure}
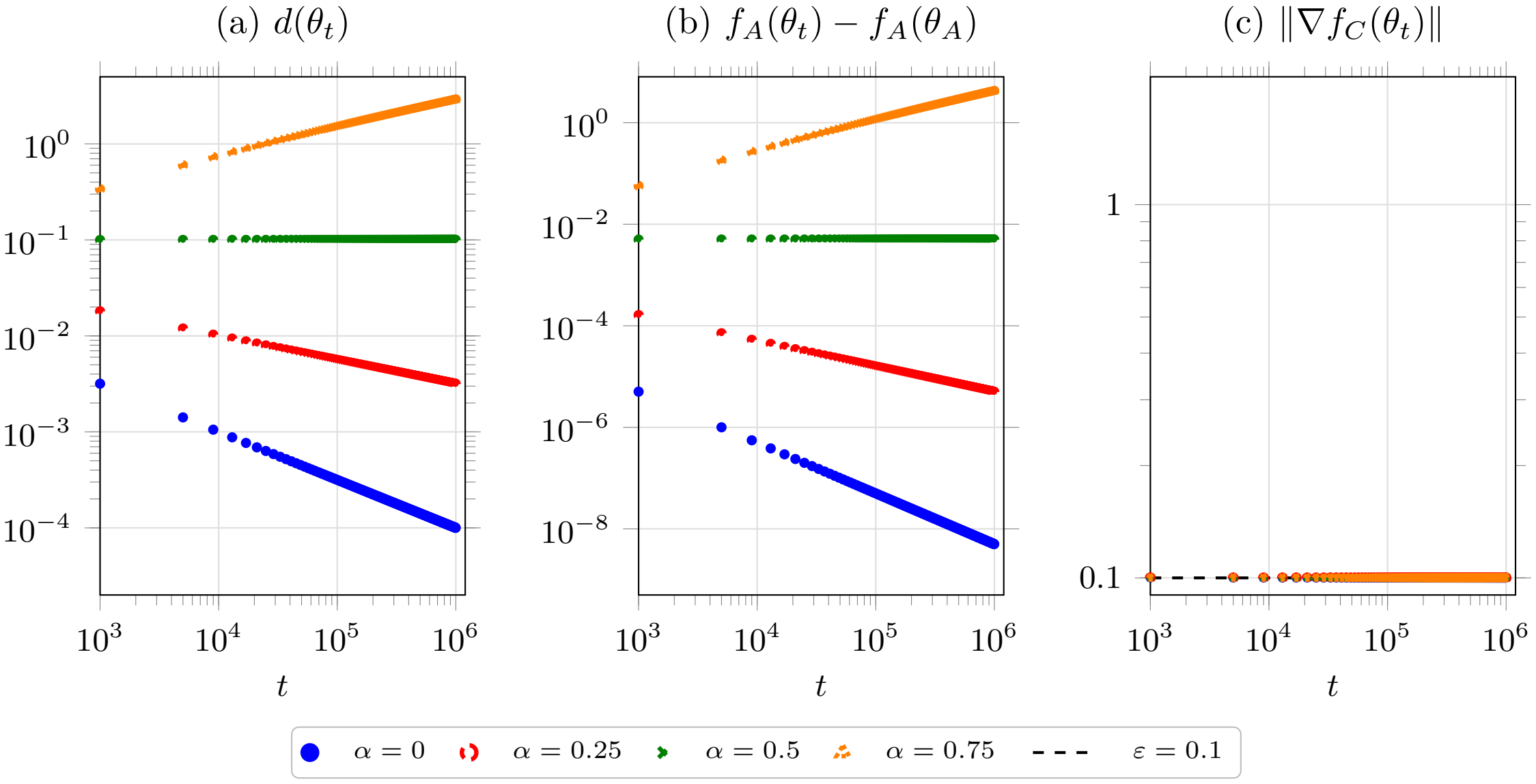

\emph{Result.} Figure~\ref{fig:exp2} shows the three panels for $\varepsilon=0.1$; every
marker is one iterate of the deterministic recursion, shown at every $1000$th step. The
drift follows $t^{\alpha-1/2}$, the forgetting crosses over from decay to growth exactly at
$\alpha=\tfrac12$, and the gradient approaches $\varepsilon=0.1$ from above but never drops
below it, for every $\alpha$. The same holds at $\varepsilon=0.01$. The interference level is
the exact price of giving up gradient-residual orthogonality, in the strongest sense of
Theorem~\ref{thm:dilemma-approx}: the example is $\varepsilon'$-approximately orthogonal for
every $\varepsilon'\ge\varepsilon$ and attains the full floor.

\subsection{The frontier at every iterate (flat case)}

\emph{Setting.} The quadratic conflict of the affine case
(Section~\ref{sec:stability-plasticity}), deterministic, $\delta=1$,
$\alpha\in\{0,0.25,0.5,0.75\}$, two ratios $\lambda_0/\eta_0\in\{1,10\}$, $\eta_0=0.1$,
$T=2\times10^5$. The figure plots every $500$th iterate of each trajectory; the frontier
identity was checked at every iterate and holds exactly.

\emph{Prediction.} Corollary~\ref{cor:pareto} predicts that every iterate lies on
$\text{forgetting}=\tfrac12(\text{gradient}-\delta)^2$, and
Proposition~\ref{prop:schedule-free} predicts that different schedules traverse the same
curve and stop at different points.

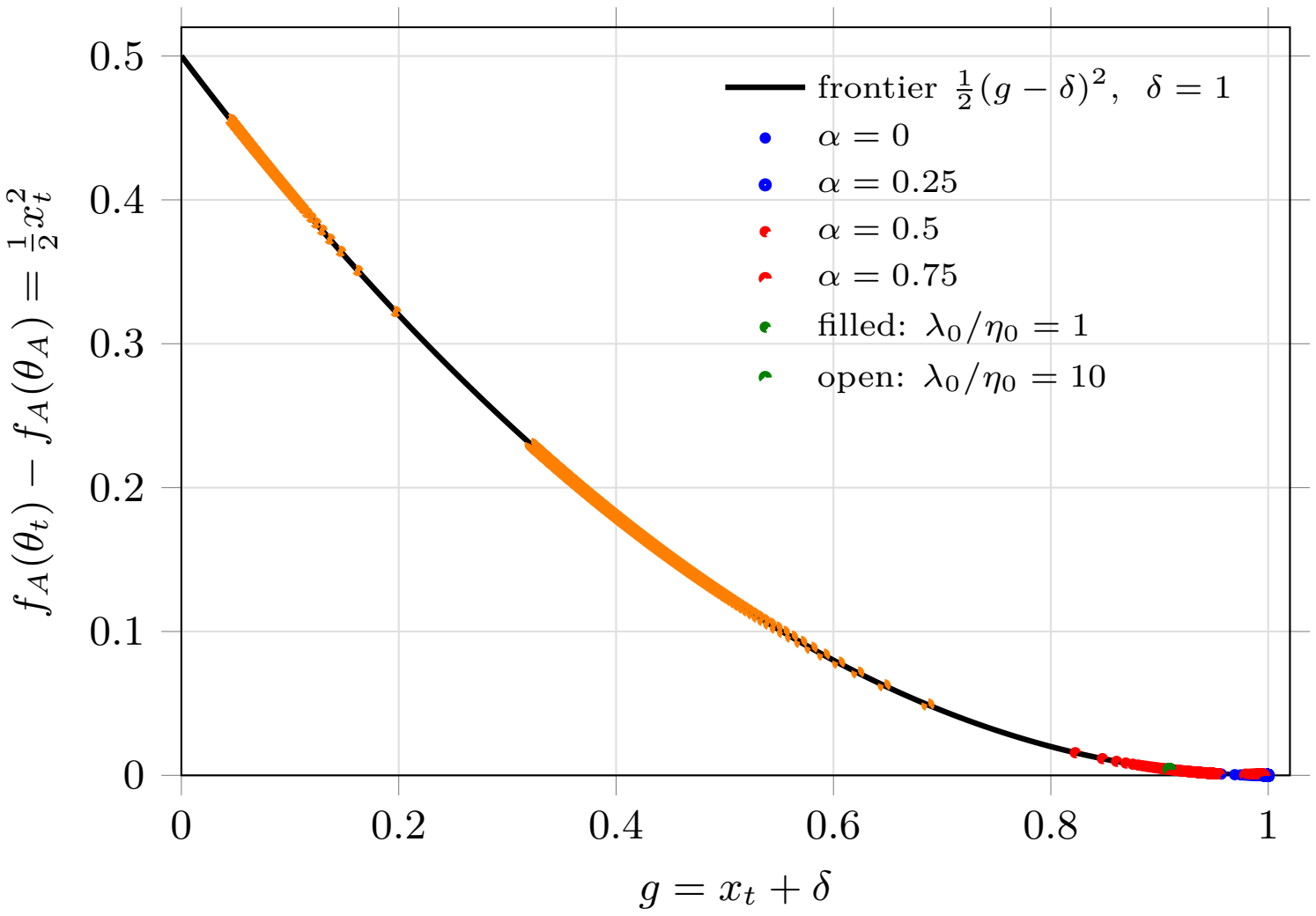
\begin{figure}[h]
\centering
\begin{tikzpicture}
  \begin{axis}[
      width=0.6\textwidth, height=7.2cm,
      xlabel={$g = x_t+\delta$}, ylabel={$f_A(\theta_t)-f_A(\theta_A)=\tfrac12 x_t^2$},
      xmin=0, xmax=1.02, ymin=0, ymax=0.52,
      xtick={0,0.2,...,1}, ytick={0,0.1,...,0.5},
      legend pos=north east,
      legend style={font=\scriptsize, fill=none, draw=none},
    ]
    % the frontier itself is the only line: it is the prediction, not the data
    \addplot[black, very thick, domain=0:1, samples=200] {0.5*(x-1)^2};
    \addlegendentry{frontier $\tfrac12(g-\delta)^2$, \ $\delta=1$}
    % the data: every 500th iterate of each trajectory, filled = ratio 1, open = ratio 10
    \addplot[myblue,   only marks, mark=*, mark size=0.6pt] table[x=g, y=f] {figures/data/exp3_a0_r1.dat};
    \addplot[myblue,   only marks, mark=o, mark size=0.8pt] table[x=g, y=f] {figures/data/exp3_a0_r10.dat};
    \addlegendentry{$\alpha=0$}
    \addplot[myred,    only marks, mark=*, mark size=0.6pt] table[x=g, y=f] {figures/data/exp3_a025_r1.dat};
    \addplot[myred,    only marks, mark=o, mark size=0.8pt] table[x=g, y=f] {figures/data/exp3_a025_r10.dat};
    \addlegendentry{$\alpha=0.25$}
    \addplot[mygreen,  only marks, mark=*, mark size=0.6pt] table[x=g, y=f] {figures/data/exp3_a05_r1.dat};
    \addplot[mygreen,  only marks, mark=o, mark size=0.8pt] table[x=g, y=f] {figures/data/exp3_a05_r10.dat};
    \addlegendentry{$\alpha=0.5$}
    \addplot[myorange, only marks, mark=*, mark size=0.6pt] table[x=g, y=f] {figures/data/exp3_a075_r1.dat};
    \addplot[myorange, only marks, mark=o, mark size=0.8pt] table[x=g, y=f] {figures/data/exp3_a075_r10.dat};
    \addlegendentry{$\alpha=0.75$}
    \addlegendimage{only marks, mark=*, mark size=1.5pt, black}
    \addlegendentry{filled: $\lambda_0/\eta_0=1$}
    \addlegendimage{only marks, mark=o, mark size=1.5pt, black}
    \addlegendentry{open: $\lambda_0/\eta_0=10$}
  \end{axis}
\end{tikzpicture}
\caption{The exact frontier of Corollary~\ref{cor:pareto}. Each marker is one iterate of the
quadratic-conflict recursion (every $500$th iterate of each of the eight runs), and every
plotted point lies exactly on the curve $\text{forgetting}=\tfrac12(g-\delta)^2$; the only
line in the figure is the theoretical frontier itself. Filled markers are
$\lambda_0/\eta_0=1$, open markers are $\lambda_0/\eta_0=10$, and the colors are the four
values of $\alpha$.}\label{fig:exp3}
\end{figure}

\emph{Result.} Figure~\ref{fig:exp3} plots the iterates themselves: every plotted point lies
exactly on the frontier curve, since the identity
$\tfrac12x_t^2=\tfrac12((x_t+\delta)-\delta)^2$ holds exactly at every iterate.
Table~\ref{tab:frontier} reports the terminal points.

\begin{table}[h]
\caption{Terminal points of the quadratic conflict at $T=2\times10^5$: the measured
forgetting equals $\tfrac12(g-\delta)^2$ to five decimals at every operating point, and the
terminal residual $x_T$ equals the predicted limit for $\alpha<\tfrac12$ and
$\alpha=\tfrac12$, and approaches $-\delta$ for $\alpha>\tfrac12$.}
\label{tab:frontier}
\begin{center}
\begin{tabular}{c|c|c|c|c}
$\alpha$ & $\lambda_0/\eta_0$ & $x_T$ & forgetting $\tfrac12x_T^2$ & gradient $g=x_T+\delta$ \\
\hline
$0$    & $1$  & $-0.0022$ & $0.00000$ & $0.9978$ \\
$0.25$ & $1$  & $-0.0452$ & $0.00102$ & $0.9548$ \\
$0.5$  & $1$  & $-0.5000$ & $0.12500$ & $0.5000$ \\
$0.5$  & $10$ & $-0.0909$ & $0.00413$ & $0.9091$ \\
$0.75$ & $1$  & $-0.9546$ & $0.45564$ & $0.0454$ \\
$0.75$ & $10$ & $-0.6781$ & $0.22992$ & $0.3219$ \\
\end{tabular}
\end{center}
\end{table}

At $\alpha=\tfrac12$ the terminal residual is exactly
$-\delta\,\eta_0/(\lambda_0+\eta_0)$ ($-0.5$ and $-0.0909$ for the two ratios), which is the
closed form of Theorem~\ref{thm:quadratic-conflict}; for $\alpha>\tfrac12$ the value
approaches $-\delta$ from below at the finite horizon. Different $\alpha$ traverse the same
curve and stop at different points, which is the schedule-independence of
Proposition~\ref{prop:schedule-free}.

\subsection{The two axes (non-flat case)}

\emph{Setting.} The two-axis conflict of Example~\ref{ex:nonflat-quartic}, with $a=b=0$,
$c_1=-1$, $c_2=1$, $\alpha\in\{0,0.5,0.75\}$, deterministic, $T=10^6$.

\emph{Prediction.} Theorem~\ref{thm:nonflat-dilemma} predicts that the normal coordinate
follows the quadratic-conflict limits ($0$, $-\tfrac12$, $-1$), that the tangential
coordinate converges to $c_2=1$, and that the tangential forgetting stays at
$\tfrac14(c_2-b)^4=0.25$ for every $\alpha$.

\emph{Result.} Table~\ref{tab:twoaxis}. The normal column matches the quadratic-conflict
limits at the stated horizon, and the tangential column is identical across $\alpha$ to all
displayed digits, since the tangential recursion does not involve the regularizer. The
tangential coordinate approaches $c_2=1$ at the slow quartic rate $t^{-1/4}$ of
Example~\ref{ex:nonflat-quartic}, so at $T=10^6$ it reads $0.950$ and the tangential
forgetting reads $0.2037$, approaching the limit $\tfrac14(c_2-b)^4=0.25$ from below.

\begin{table}[h]
\caption{The two-axis conflict at $T=10^6$: the normal coordinate follows the
quadratic-conflict limits ($0$, $-0.5$, $-1$), while the tangential column is identical
across $\alpha$ and approaches the limit $\tfrac14(c_2-b)^4=0.25$.}
\label{tab:twoaxis}
\begin{center}
\begin{tabular}{c|c|c|c|c}
$\alpha$ & $\theta_1$ (normal) & $\theta_2$ (tangential) & normal forgetting & tangential forgetting \\
\hline
$0$    & $-0.001$ & $0.950$ & $0.0000$ & $0.2037$ \\
$0.5$  & $-0.500$ & $0.950$ & $0.1250$ & $0.2037$ \\
$0.75$ & $-0.969$ & $0.950$ & $0.4698$ & $0.2037$ \\
\end{tabular}
\end{center}
\end{table}

\subsection{The non-flat price (non-flat case)}

\emph{Setting.} $V=\R^{20}$; $P$ is the orthogonal projection onto the first $k=5$
coordinates, $\cF=\ker P$ (so $\theta_A=0$), and the residual is $r(\theta)=P\theta$. The
current task is the interfering quadratic
\[
f_C(\theta)=\tfrac12\norm{\theta-\theta_C^\star}^2,
\qquad
\theta_C^\star=(\underbrace{1,\tfrac12,\tfrac12,\tfrac12,\tfrac12}_{5},\underbrace{1,\dots,1}_{15}),
\]
so the normal conflict is $\delta_{\mathrm n}=\norm{P\theta_C^\star}=\sqrt2$ and the
tangential conflict is
$\delta_{\mathrm{tang}}=\norm{(I-P)\theta_C^\star}=\sqrt{15}\approx3.87298$. The anchor loss
(used only for measurement, never in the update) is
\[
f_A(\theta)=\tfrac12\norm{P\theta}^2+\mu\Bigl(\sqrt{\varepsilon+\norm{(I-P)\theta}^2}-\sqrt{\varepsilon}\Bigr),
\qquad\varepsilon=10^{-6},
\]
whose tangential Lipschitz constant of Definition~\ref{def:approx-flat} is $L_A^\mathcal{F}=\mu$
exactly (by the reverse triangle inequality, with equality approached along a ray). The four
methods are fine-tuning, pull-to-set, pull-to-point, and OGD, all with $\eta_0=0.01$,
$\lambda_0=0.1$, $\alpha=0$, deterministic, $T=10^6$.

\emph{Prediction.} \emph{(P1)} the tangential trajectories of fine-tuning, pull-to-set, and
OGD coincide exactly and are $\alpha$- and $\lambda_0$-independent
(Lemma~\ref{lem:normal-only}); \emph{(P2)} pull-to-point over-regularizes the tangential
axis; \emph{(P3)} the normal drift diverges to $\sqrt2$ under fine-tuning, decays as
$t^{-(1-\alpha)/2}$ under the two pulls, and is identically $0$ under OGD; \emph{(P4)} the
forgetting of pull-to-set and OGD plateaus at
$\mu(\sqrt{\varepsilon+15}-\sqrt\varepsilon)\approx\mu\sqrt{15}$, that of pull-to-point at
$0$, and that of fine-tuning at $1+\mu\sqrt{15}$ (the normal gap plus the tangential price).

\emph{Result.} Table~\ref{tab:nonflat-exp} reports the final values; every prediction holds
to machine precision.

\begin{table}[h]
\caption{The non-flat experiment at $T=10^6$, $\mu=1$: the plateau
$\mu(\sqrt{\varepsilon+15}-\sqrt\varepsilon)=3.871983$ is attained by pull-to-set and OGD,
fine-tuning adds the normal gap $1=\tfrac12\norm{P\theta_C^\star}^2$, and pull-to-point
eliminates the tangential drift.}
\label{tab:nonflat-exp}
\begin{center}
\begin{tabular}{l|c|c|c|c}
method & final normal drift & final tangential drift & final forgetting & final $\norm{\nabla f_C}$ \\
\hline
fine-tuning     & $1.414214$ ($=\sqrt2$)  & $3.872983$ ($=\sqrt{15}$) & $4.871983$ & $0.000000$ \\
pull-to-set    & $0.001413$              & $3.872983$ ($=\sqrt{15}$) & $3.871984$ & $1.412801$ \\
pull-to-point  & $0.001413$              & $0.003869$               & $0.002997$ & $4.118987$ \\
OGD            & $0.000000$              & $3.872983$ ($=\sqrt{15}$) & $3.871983$ & $1.414214$
\end{tabular}
\end{center}
\end{table}

The last column shows the tradeoff. The pull-to-point attains the lowest forgetting
($0.0030$) at the highest gradient (approaching $\norm{\theta_C^\star}=\sqrt{17}\approx4.1231$),
while pull-to-set and OGD attain the reverse (forgetting $3.8720$ at gradient
$\sqrt2\approx1.4142$), and fine-tuning attains gradient $0$ at the highest forgetting
($4.8720$). The forgetting of pull-to-set and OGD equals the tangential price
$L_A^\mathcal{F}\delta_{\mathrm{tang}}$ to five decimals, which is the sharpness claim of
Theorem~\ref{thm:approx-flat-impossibility}.

\begin{figure}[h]
\centering
\begin{tikzpicture}
  % Panel (a): normal drift
  \begin{loglogaxis}[
      name=axa, width=0.46\textwidth, height=6.6cm,
      xlabel={$t$}, ylabel={$d(\theta_t)$},
      title={(a)  $d(\theta_t)$},
      xtickten={0,...,6}, xmin=1, xmax=1.2e6,
      ytickten={-4,-2,0}, ymin=1e-5, ymax=3,
      legend style={at={(0.5,-0.22)}, anchor=north, legend columns=-1, font=\footnotesize, /tikz/every even column/.append style={column sep=6pt}},
    ]
    \addplot[myblue,  only marks, mark=*, mark size=0.9pt] table[x=t, y=ft] {figures/data/nf_normal.dat};
    \addlegendentry{fine-tuning}
    \addplot[myred,   only marks, mark=*, mark size=0.9pt] table[x=t, y=ps] {figures/data/nf_normal.dat};
    \addlegendentry{pull-to-set}
    \addplot[mygreen, only marks, mark=*, mark size=0.9pt] table[x=t, y=pp] {figures/data/nf_normal.dat};
    \addlegendentry{pull-to-point}
    \node[anchor=west, orange] at (axis cs:1e2, 2e-4) {OGD: $d(\theta_t)=0$};
  \end{loglogaxis}
  % Panel (b): tangential drift (three coincident samples, one decaying)
  \begin{loglogaxis}[
      at={(axa.outer east)}, anchor=outer west, xshift=14pt,
      width=0.46\textwidth, height=6.6cm,
      xlabel={$t$}, ylabel={$\delta_\cF(\theta_t,\theta_A)$},
      title={(b)  $\delta_\cF(\theta_t,\theta_A)$},
      xtickten={0,...,6}, xmin=1, xmax=1.2e6,
      ytickten={-3,-2,-1,0}, ymin=2e-4, ymax=8,
      legend style={at={(0.5,-0.22)}, anchor=north, legend columns=-1, font=\footnotesize, /tikz/every even column/.append style={column sep=6pt}},
    ]
    \addplot[myblue,   only marks, mark=*, mark size=0.7pt] table[x=t, y=ft] {figures/data/nf_tang.dat};
    \addplot[myred,    only marks, mark=o, mark size=0.9pt] table[x=t, y=ps] {figures/data/nf_tang.dat};
    \addplot[myorange, only marks, mark=x, mark size=1.0pt] table[x=t, y=ogd]{figures/data/nf_tang.dat};
    \addlegendentry{fine-tuning, pull-to-set, OGD}
    \addplot[mygreen,  only marks, mark=triangle, mark size=1.0pt] table[x=t, y=pp] {figures/data/nf_tang.dat};
    \addlegendentry{pull-to-point}
  \end{loglogaxis}
\end{tikzpicture}
\caption{Non-flat experiment, log--log. Each marker is one iterate of the deterministic
$\R^{20}$ update (log-spaced $t$). (a) The residual regularizer acts on the normal
coordinate: the pull-to-set and pull-to-point trajectories decay as $t^{-(1-\alpha)/2}$,
fine-tuning converges to the normal conflict $\sqrt2$, and OGD satisfies $d(\theta_t)=0$ for
all $t$. (b) The regularizer does not act on the tangential coordinate: the tangential
trajectories of fine-tuning, pull-to-set, and OGD coincide exactly and converge to
$\sqrt{15}$, independent of $\alpha$ and $\lambda_0$; pull-to-point over-regularizes and
drives the tangential drift to $0$. This essentially verifies the predictions in Lemma~\ref{lem:normal-only} and Theorem~\ref{thm:nonflat}.}\label{fig:nonflat-drift}.
\end{figure}
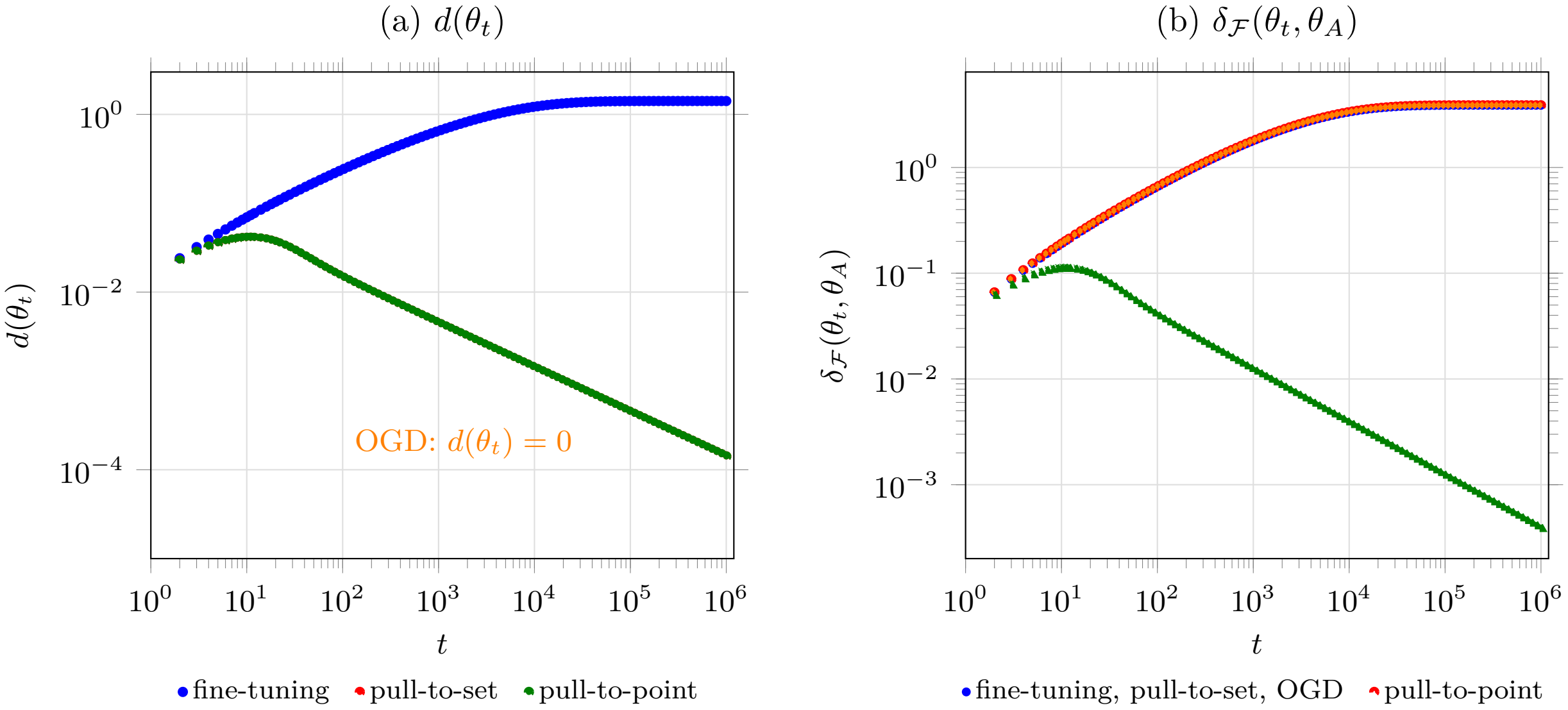

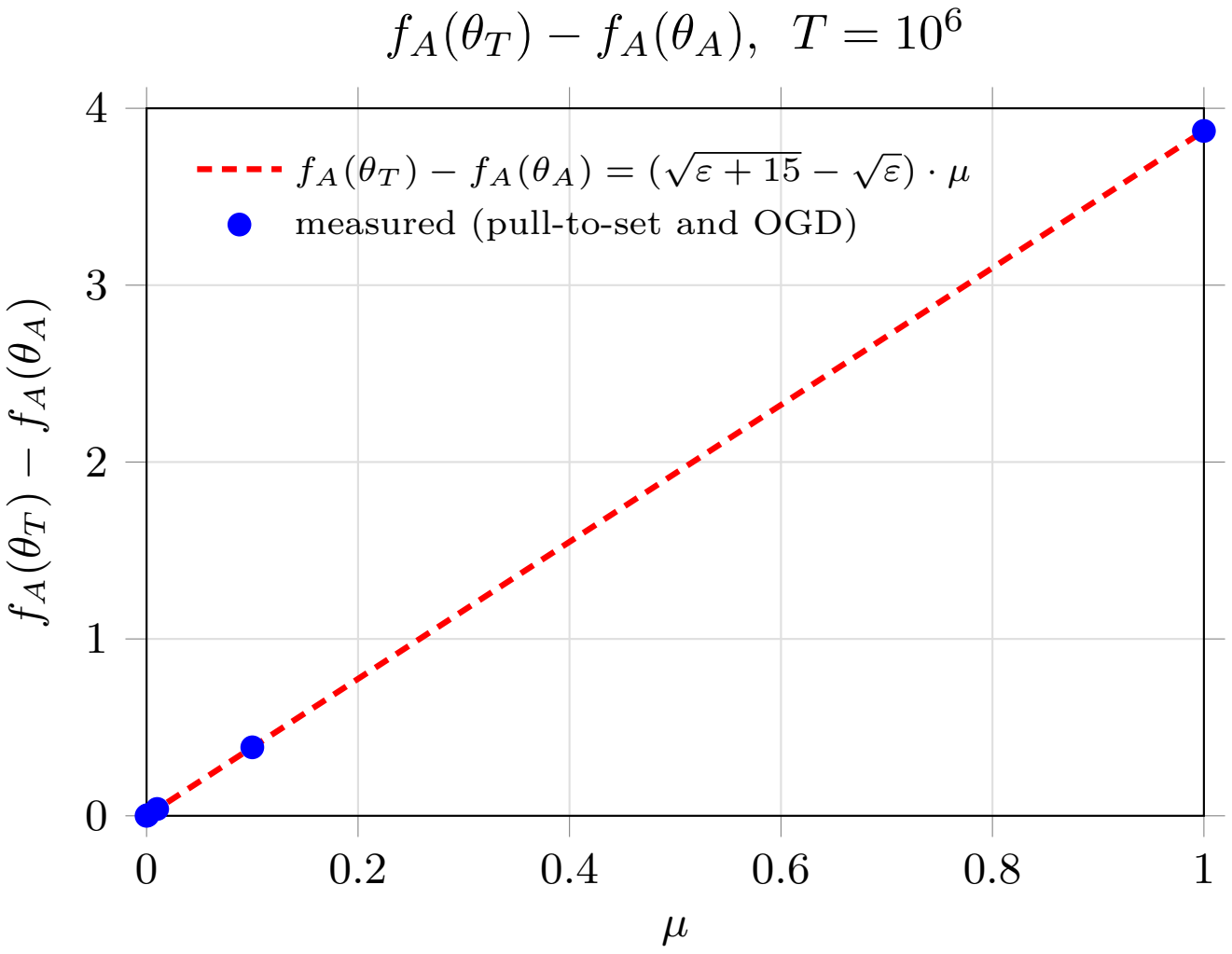
\begin{figure}[h]
\centering
\begin{tikzpicture}
  \begin{axis}[
      width=0.55\textwidth, height=6.6cm,
      xlabel={$\mu$}, ylabel={$f_A(\theta_T)-f_A(\theta_A)$},
      title={$f_A(\theta_T)-f_A(\theta_A)$, \ $T=10^6$},
      xmin=0, xmax=1, ymin=0, ymax=4,
      xtick={0,0.2,...,1}, ytick={0,1,...,4},
      legend pos=north west,
    ]
    \addplot[myred, domain=0:1, samples=2] {3.871983*x};
    \addlegendentry{$f_A(\theta_T)-f_A(\theta_A)=(\sqrt{\varepsilon+15}-\sqrt{\varepsilon})\cdot\mu$}
    \addplot[blue, only marks, mark=*, mark size=2.2pt] table[x=mu, y=forget] {figures/data/mu_sweep.dat};
    \addlegendentry{measured (pull-to-set and OGD)}
  \end{axis}
\end{tikzpicture}
\caption{The tangential price is linear in $\mu$: the final forgetting of pull-to-set and
OGD versus $\mu$ lies on the line through the origin with slope
$\sqrt{\varepsilon+15}-\sqrt{\varepsilon}=3.871983$ (the measured points coincide to $6$
decimals). At $\mu=0$ the forgetting is $0$; for every $\mu>0$ it is positive. This verifies the predictions in Theorems~\ref{thm:approx-flat-possibility}
and~\ref{thm:approx-flat-impossibility}.}\label{fig:nonflat-mu}
\end{figure}

\subsection{Additional Details on Numerical verification}
\label{app:experiments}

\subsubsection{Drift and convergence rates}
This experiment uses the following example, which is omitted in the main text.

\begin{example}[Rotated quadratic pair; $P\nabla f_C=0$ exactly]\label{ex:rotated}
Let $V=\R^2$ and fix $\varphi\in\R$ with $\sin\varphi\cos\varphi\neq0$, so that the two tasks
are coupled in the raw coordinates. Let
$u=\begin{pmatrix}\cos\varphi\\ \sin\varphi\end{pmatrix}$,
$v=\begin{pmatrix}-\sin\varphi\\ \cos\varphi\end{pmatrix}$ be an orthonormal basis, let
$P=uu^\top$ be the orthogonal projection onto $\cS=\operatorname{span}\{u\}$, and define
\[
f_A(\theta)=\tfrac12\bigl(\ip{u}{\theta}-a\bigr)^2,
\qquad
f_C(\theta)=\tfrac12\bigl(\ip{v}{\theta}-c\bigr)^2,
\qquad
a,c\in\R.
\]
Then $f_A$ is flat on the anchor line $\cF=\{\theta:\ip{u}{\theta}=a\}$, and
$\nabla f_C(\theta)=\bigl(\ip{v}{\theta}-c\bigr)v$, so
$P\nabla f_C(\theta)=uu^\top\bigl(\ip{v}{\theta}-c\bigr)v=\bigl(\ip{v}{\theta}-c\bigr)\ip{u}{v}\,u=0$,
because $\ip{u}{v}=0$. Hence gradient-residual orthogonality \eqref{eq:mo} holds \emph{globally
and exactly}, and the update \eqref{eq:update} is
$\theta_{t+1}=\theta_t-\eta_t g_t-\lambda_t\,u\,\bigl(\ip{u}{\theta_t}-a\bigr)$. In the
coordinates $a_t=\ip{u}{\theta_t}-a$ (anchor direction) and $b_t=\ip{v}{\theta_t}-c$
(current direction), a zero-mean stochastic gradient
$g_t=\nabla f_C(\theta_t)+\xi_t=b_t v+\xi_t$ decouples the update into
\[
a_{t+1}=(1-\lambda_t)\,a_t-\eta_t\ip{u}{\xi_t},
\qquad
b_{t+1}=(1-\eta_t)\,b_t-\eta_t\ip{v}{\xi_t},
\]
which is exactly the pair of recursions used in Section~\ref{sec:numerical}.
\end{example}

\emph{Space and projection.} $V=\R^2$, the rotated quadratic pair of
Example~\ref{ex:rotated} with $\varphi=\pi/7$, $a=1$, $c=2$, and $\theta_1=0$, so the
initial drift is $a_1=\ip{u}{\theta_1}-a=-1$ and the initial current coordinate is
$b_1=\ip{v}{\theta_1}-c=-2$. The anchor set is the line
$\cF=\{\theta:\ip{u}{\theta}=a\}$ and the residual is $r(\theta)=u\,(\ip{u}{\theta}-a)$.

\emph{Losses and oracle.} $f_A(\theta)=\tfrac12(\ip{u}{\theta}-a)^2$,
$f_C(\theta)=\tfrac12(\ip{v}{\theta}-c)^2$, with the zero-mean stochastic gradient
$g_t=\nabla f_C(\theta_t)+\xi_t$, $\xi_t\sim\cN(0,\sigma^2 I)$, $\sigma=0.1$.

\emph{Parameters.} $\eta_0=\lambda_0=0.1$, $\alpha\in\{0,0.25,0.5\}$, $T=10^6$.

\emph{Recursions.} Writing $a_t=\ip{u}{\theta_t}-a$ and $b_t=\ip{v}{\theta_t}-c$, the update
decouples into
\[
a_{t+1}=(1-\lambda_t)\,a_t-\eta_t\ip{u}{\xi_t},
\qquad
b_{t+1}=(1-\eta_t)\,b_t-\eta_t\ip{v}{\xi_t},
\]
so the exact second moments obey the closed-form recursions
\[
\E[a_{t+1}^2]=(1-\lambda_t)^2\E[a_t^2]+\eta_t^2\sigma^2,
\qquad
\E[b_{t+1}^2]=(1-\eta_t)^2\E[b_t^2]+\eta_t^2\sigma^2,
\]
which are what the figure plots ($\E[d(\theta_t)^2]=\E[a_t^2]$ and
$\E\norm{\nabla f_C(\theta_t)}^2=\E[b_t^2]$). These recursions are exact and have no seed
dependence; a Monte Carlo version with $20$ seeds and $T=2\times10^4$ reproduces the same
slopes to one decimal. The slopes are fitted by linear least squares on $\log_{10}$ over the
last decade $t\in[T/10,T]$.

\subsubsection{The floors are attained}

\emph{Space and projection.} $V=\R^2$, $\cF=\{\theta_1=0\}$, so $\Pi_\cF(\theta)=(0,\theta_2)$
and $r(\theta)=(\theta_1,0)$.

\emph{Losses and oracle.} $f_A(\theta)=\tfrac12\theta_1^2$ (flat on $\cF$ with
$\theta_A=0$), $f_C(\theta)=-\varepsilon\theta_1+\tfrac12(\theta_2-\delta_{\mathrm{tang}})^2$
with $\delta_{\mathrm{tang}}=1$ and $\varepsilon\in\{0.01,0.1\}$, deterministic gradient
$g_t=\nabla f_C(\theta_t)$. The example is linear in $\theta_1$, hence unbounded below on
$\R^2$; the bounded-below condition of Definition~\ref{def:tasks} is not used in the proofs
of Theorems~\ref{thm:dilemma-general} and~\ref{thm:dilemma-approx}, so the example is
admissible, and the trajectory satisfies $\theta_2\to\delta_{\mathrm{tang}}$ and
$\theta_1\in[0,2.92]$ throughout the run.

\emph{Parameters.} $\eta_0=\lambda_0=0.1$, $\alpha\in\{0,0.25,0.5,0.75\}$, $\theta_1=0$,
$T=10^6$. The figure uses $\varepsilon=0.1$; the run at $\varepsilon=0.01$ gives the same
power laws with the floor rescaled.

\emph{Recursions.} Writing $x_t=\theta_{1,t}$ and $y_t=\theta_{2,t}-\delta_{\mathrm{tang}}$,
\[
x_{t+1}=(1-\lambda_t)\,x_t+\eta_t\,\varepsilon,
\qquad
y_{t+1}=(1-\eta_t)\,y_t,
\]
with the interference condition $\ip{\nabla f_C(\theta_t)}{r(\theta_t)}=-\varepsilon\,d_t$
holding with equality for $x_t>0$. Measured at every iterate: $d_t=\lvert x_t\rvert$,
$f_A(\theta_t)-f_A(\theta_A)=\tfrac12x_t^2$, and
$\norm{\nabla f_C(\theta_t)}=\sqrt{\varepsilon^2+y_t^2}$.

\subsubsection{The frontier at every iterate}

\emph{Space and projection.} The quadratic conflict of the affine case,
$\cF=\theta_A+\ker P$ with $P=uu^\top$ a rank-one projection, $\delta=1$.

\emph{Losses and oracle.} $f_A(\theta)=\tfrac12\norm{P(\theta-\theta_A)}^2$,
$f_C(\theta)=\tfrac12\norm{\theta-\theta_C^\star}^2$ with
$P(\theta_A-\theta_C^\star)=u\delta$, deterministic gradient
$g_t=\nabla f_C(\theta_t)=\theta_t-\theta_C^\star$.

\emph{Parameters.} $\eta_0=0.1$, $\lambda_0\in\{0.1,1.0\}$ (the two ratios
$\lambda_0/\eta_0\in\{1,10\}$), $\alpha\in\{0,0.25,0.5,0.75\}$, $\theta_1=\theta_A+u$ (so
$x_1=1$), $T=2\times10^5$.

\emph{Recursion.} For the scalar coordinate $x_t=\ip{\theta_t-\theta_A}{u}$,
\[
x_{t+1}=(1-\lambda_t-\eta_t)\,x_t-\eta_t\,\delta .
\]
The figure plots every $500$th iterate of each trajectory; the frontier identity
$\tfrac12x_t^2=\tfrac12((x_t+\delta)-\delta)^2$ was checked at every iterate and holds
exactly. The measured quantities are $g=x_t+\delta$ and $\tfrac12x_t^2$.

\subsubsection{The two axes}

\emph{Space and projection.} The two-axis conflict of Example~\ref{ex:nonflat-quartic},
$V=\R^2$, $\cF=\{\theta_1=a\}$ with $a=b=0$, so $\Pi_\cF(\theta)=(0,\theta_2)$ and
$r(\theta)=(\theta_1,0)$.

\emph{Losses and oracle.} $f_A(\theta)=\tfrac12\theta_1^2+\tfrac14\theta_2^4$,
$f_C(\theta)=\tfrac12(\theta_1-c_1)^2+\tfrac14(\theta_2-c_2)^4$ with $c_1=-1$, $c_2=1$,
deterministic gradient.

\emph{Parameters.} $\eta_0=\lambda_0=0.1$, $\alpha\in\{0,0.5,0.75\}$, $\theta_1=0$, $T=10^6$.

\emph{Recursions.} The coordinates decouple:
\[
x_{t+1}=(1-\lambda_t-\eta_t)\,x_t-\eta_t\,\delta,
\qquad
\delta=a-c_1=1,
\qquad
\theta_{2,t+1}=\theta_{2,t}-\eta_t(\theta_{2,t}-c_2)^3 .
\]
Measured: $\theta_1$, $\theta_2$, the normal forgetting $\tfrac12\theta_1^2$, and the
tangential forgetting $\tfrac14\theta_2^4$. The tangential coordinate approaches $c_2$ at the
rate $t^{-1/4}$ derived in Example~\ref{ex:nonflat-quartic}, which is why the table reports
its value at the stated horizon together with the limit.

\subsubsection{The non-flat price}

\emph{Space and projection.} $V=\R^{20}$, $P$ the orthogonal projection onto the first five
coordinates, $\cF=\ker P$, $\theta_A=0$, residual $r(\theta)=P\theta$.

\emph{Losses and oracle.} $f_C(\theta)=\tfrac12\norm{\theta-\theta_C^\star}^2$ with
$\theta_C^\star=(1,\tfrac12,\tfrac12,\tfrac12,\tfrac12,1,\dots,1)$, deterministic gradient
$g_t=\theta_t-\theta_C^\star$. The anchor loss, used only for measurement, is
$f_A(\theta)=\tfrac12\norm{P\theta}^2+\mu(\sqrt{\varepsilon+\norm{(I-P)\theta}^2}-\sqrt{\varepsilon})$
with $\varepsilon=10^{-6}$ and $\mu\in\{0,0.001,0.01,0.1,1\}$.

\emph{Parameters.} $\eta_t=0.01\,t^{-1/2}$, $\lambda_t=0.1\,t^{-\alpha}$ with $\alpha=0$,
$\theta_1=0$, $T=10^6$.

\emph{Recursions.} For the four methods,
\begin{align*}
\text{fine-tuning:}\quad & \theta_{t+1}=\theta_t-\eta_t g_t,\\
\text{pull-to-set:}\quad & \theta_{t+1}=\theta_t-\eta_t g_t-\lambda_t P\theta_t,\\
\text{pull-to-point:}\quad & \theta_{t+1}=\theta_t-\eta_t g_t-\lambda_t \theta_t,\\
\text{OGD:}\quad & \theta_{t+1}=\theta_t-\eta_t (I-P)g_t .
\end{align*}
Measured at every iterate: $\norm{P\theta_t}$, $\norm{(I-P)\theta_t}$,
$f_A(\theta_t)-f_A(0)$, and $\norm{\nabla f_C(\theta_t)}$.

\subsection{Characterisation of Gradient-Residual Orthogonality}\label{app:mo-characterization}

The following characterization of gradient-residual orthogonality is used in Subsection 1 of
Section~\ref{sec:stability-plasticity}.

\begin{proposition}[Characterization of gradient-residual orthogonality]\label{prop:mo-structure}
Let \(\cF\subseteq V\) be nonempty closed convex and let \(f_C\in C^1(V)\).
\begin{enumerate}[label=(\roman*),leftmargin=1.6em]
\item The condition
\[
\langle\nabla f_C(\theta),r(\theta)\rangle=0
\qquad\text{for all }\theta\in V
\]
is equivalent to
\[
f_C\bigl(\Pi_\cF(\theta)+s\,r(\theta)\bigr)=f_C(\theta)
\qquad\text{for all }\theta\in V,\ s>0.
\]

\item \emph{(Pullback is sufficient.)} If
\(f_C=\varphi\circ\Pi_\cF\) for a \(C^1\) function
\(\varphi:\cF\to\mathbb R\), then \(f_C\) is gradient-residual
orthogonal.

\item \emph{(Affine case.)} If \(\cF=\theta_A+\cK\) is affine and \(P\)
is the orthogonal projection onto \(\cS=\cK^\perp\), then the condition
in (i) is equivalent to
\[
P\nabla f_C(\theta)=0
\qquad\text{for all }\theta\in V.
\]

\item \emph{(No ray restriction.)} For every closed convex \(\cF\), the
condition in (i) is equivalent to
\[
f_C(\theta)=f_C\bigl(\Pi_\cF(\theta)\bigr)
\qquad\text{for all }\theta\in V.
\]

\end{enumerate}
\end{proposition}

\begin{proof}
For (i), fix \(\theta\in V\), put \(z=\Pi_\cF(\theta)\) and
\(n=r(\theta)\). For every \(s>0\), the point \(z+s n\) has projection
\(z\) onto \(\cF\), so \(r(z+sn)=sn\). If global gradient-residual
orthogonality holds, then
\[
\frac{d}{ds}f_C(z+sn)
=\langle\nabla f_C(z+sn),n\rangle
=\frac1s\langle\nabla f_C(z+sn),r(z+sn)\rangle=0
\]
for \(s>0\). Hence \(f_C(z+sn)\) is constant in \(s>0\), and taking
\(s=1\) gives the displayed condition. Conversely, if that condition
holds, differentiating at \(s=1\) gives
\(\langle\nabla f_C(\theta),r(\theta)\rangle=0\).

For (iv), the same argument with \(n=r(\theta)\) gives
\(f_C(z+n)=f_C(\theta)\), while the condition gives
\(f_C(z+sn)=f_C(z+n)\) for every \(s>0\). Letting \(s\downarrow0\) and
using \(f_C\in C^1(V)\),
\[
f_C(z)=\lim_{s\downarrow0}f_C(z+sn)=f_C(z+n)=f_C(\theta).
\]
Thus \(f_C=f_C\circ\Pi_\cF\). Conversely, if
\(f_C=f_C\circ\Pi_\cF\), then \(f_C(z+sn)=f_C(z)\) for \(s>0\), and
differentiating at \(s=1\) gives gradient-residual orthogonality.

Part (ii) follows from (iv). For (iii), in the affine case the fibres of
\(\Pi_\cF\) are the affine sets \(\theta_A+k+\cS\), \(k\in\cK\).
Part (iv) says that \(f_C\) is constant on each such fibre. Hence its
derivative in every direction \(u\in\cS\) vanishes:
\[
\langle P\nabla f_C(\theta),u\rangle=0
\qquad\text{for all }\theta\in V,\ u\in\cS,
\]
which is \(P\nabla f_C(\theta)=0\). Conversely, \(P\nabla f_C=0\)
implies constancy along every \(\cS\)-line, hence along every fibre, and
part (iv) gives gradient-residual orthogonality.
\end{proof}

\begin{corollary}[The invariance family]\label{cor:invariance}
Let $L\subseteq V$ be a linear subspace. If $f_C$ is $L$-invariant, i.e.\
$f_C(\theta+\ell)=f_C(\theta)$ for all $\theta\in V$ and all $\ell\in L$, then $f_C$ is
gradient-residual orthogonal with respect to the affine anchor $\cF=\theta_A+L^\perp$, whose residual is
$r(\theta)=P_L(\theta-\theta_A)$, with $P_L$ the orthogonal projection onto $L$. Equivalently,
$f_C=(f_C|_{\cF})\circ\Pi_\cF$ is a pullback through $\Pi_\cF$.
\end{corollary}

\begin{proof}
Here $\Pi_\cF(\theta)=\theta-P_L(\theta-\theta_A)\in\theta+L$, so $L$-invariance gives
$f_C(\theta)=f_C(\Pi_\cF(\theta))$, and Proposition~\ref{prop:mo-structure}\textup{(ii)}
applies. (Directly, $\nabla f_C(\theta)\perp L$, so
$\ip{\nabla f_C(\theta)}{P_L(\theta-\theta_A)}=\ip{P_L\nabla f_C(\theta)}{\theta-\theta_A}=0$.)
\end{proof}

\subsection{Deferred Statements and Warm-up Results}

The following two statements are deferred from the main text and are stated and proved here.

\begin{theorem}[Inevitability of drift without regularization]\label{thm:inevitable}
Let $P$ be an orthogonal projection with $\cS=\operatorname{im}P\neq\{0\}$, let
$\cF=\theta_A+\ker P$, let
$f_A(\theta)=\tfrac12\norm{P(\theta-\theta_A)}^2+\varphi(\Pi_\cF(\theta))$ with
$\varphi$ $L_A$-Lipschitz on $\cF$, and consider the \emph{unregularized} update
$\theta_{t+1}=\theta_t-\eta\,g_t$ with constant step $\eta>0$ and $g_t$ satisfying
Assumption~\ref{ass:oracle}. Write $x_t=P(\theta_t-\theta_A)$.
\begin{enumerate}[label=(\alph*),leftmargin=1.6em]
\item \emph{Persistent bias.} If $\nabla f_C(\theta_t)\equiv b$ is constant with
$Pb\neq0$, then
\[
\norm{x_t}\ge \eta\,\norm{Pb}\,(t-1)-\norm{P(\theta_1-\theta_A)}=\Omega(t),
\]
and
\[
f_A(\theta_t)-f_A(\theta_A)
=\tfrac12\norm{x_t}^2+\varphi\bigl(\Pi_\cF(\theta_t)\bigr)-\varphi(\theta_A)
\;\ge\;\tfrac12\norm{x_t}^2-L_A\norm{\Pi_\cF(\theta_t)-\theta_A}
=\Omega(t^2)-O(t)=\Omega(t^2).
\]
\item \emph{Zero-mean noise.} If $\E[g_t\mid\cF_{t-1}]=0$ and
$0<c\le\E[\norm{Pg_t}^2\mid\cF_{t-1}]\le\sigma^2$, then
\[
\E\norm{x_t}^2=\Theta(t),
\qquad\text{and}\qquad
\E[f_A(\theta_t)-f_A(\theta_A)]
=\tfrac12\E\norm{x_t}^2+O(\sqrt t)=\Theta(t).
\]
Under the additional sub-Gaussian (or uniformly bounded fourth-moment) condition on the
increments one also has $\E\norm{x_t}=\Theta(\sqrt t)$.
\end{enumerate}
\end{theorem}

\begin{proof}[Proof of Theorem \ref{thm:inevitable}]
Project the update: since $P^2=P$ and $P(\theta_t-\theta_A)=r(\theta_t)$,
\begin{equation}\label{eq:projupdate}
P(\theta_{t+1}-\theta_A)=P(\theta_t-\theta_A)-\eta P g_t .
\end{equation}
\emph{(a)} With $g_t=b$, telescoping \eqref{eq:projupdate} gives
$x_t=P(\theta_1-\theta_A)-\eta(t-1)Pb$. Taking norms and using the reverse triangle
inequality,
$\norm{x_t}\ge\eta(t-1)\norm{Pb}-\norm{P(\theta_1-\theta_A)}=\Omega(t)$. The tangential
displacement is
$\Pi_\cF(\theta_t)-\theta_A=(I-P)(\theta_t-\theta_A)=(I-P)(\theta_1-\theta_A)-\eta(t-1)(I-P)b=O(t)$,
so by $L_A$-Lipschitzness of $\varphi$,
$\lvert\varphi(\Pi_\cF(\theta_t))-\varphi(\theta_A)\rvert\le L_A\norm{\Pi_\cF(\theta_t)-\theta_A}=O(t)$.
Since $f_A(\theta_t)-f_A(\theta_A)=\tfrac12\norm{x_t}^2+\varphi(\Pi_\cF(\theta_t))-\varphi(\theta_A)$
(this is directly computed from the explicit form of $f_A$),
\[
f_A(\theta_t)-f_A(\theta_A)\ge\tfrac12\norm{x_t}^2-L_A\norm{\Pi_\cF(\theta_t)-\theta_A}
=\Omega(t^2)-O(t)=\Omega(t^2).
\]

\emph{(b)} From \eqref{eq:projupdate},
\[
\norm{x_{t+1}}^2=\norm{x_t}^2-2\eta\ip{x_t}{Pg_t}+\eta^2\norm{Pg_t}^2 .
\]
Taking conditional expectations and using
$\E[\ip{x_t}{Pg_t}\mid\cF_{t-1}]=\ip{x_t}{P\,\E[g_t\mid\cF_{t-1}]}=0$,
\[
\E[\norm{x_{t+1}}^2\mid\cF_{t-1}]
=\norm{x_t}^2+\eta^2\E[\norm{Pg_t}^2\mid\cF_{t-1}].
\]
Taking full expectations and iterating,
\[
\E\norm{x_t}^2=\norm{x_1}^2+\eta^2\sum_{s=1}^{t-1}\E\norm{Pg_s}^2,
\]
which lies between $\norm{x_1}^2+\eta^2c(t-1)$ and $\norm{x_1}^2+\eta^2\sigma^2(t-1)$. Hence
$\E\norm{x_t}^2=\Theta(t)$. For the forgetting, again compute directly from the explicit form:
\[
\E[f_A(\theta_t)-f_A(\theta_A)]
=\tfrac12\E\norm{x_t}^2+\E\bigl[\varphi(\Pi_\cF(\theta_t))-\varphi(\theta_A)\bigr].
\]
The tangential projection $\Pi_\cF(\theta_t)-\theta_A=(I-P)(\theta_t-\theta_A)$ is also an
unregularized random walk with $\E\norm{(I-P)(\theta_t-\theta_A)}^2=O(t)$, hence by Jensen and
$L_A$-Lipschitzness of $\varphi$,
\[
\Bigl\lvert\E\bigl[\varphi(\Pi_\cF(\theta_t))-\varphi(\theta_A)\bigr]\Bigr\rvert
\le L_A\E\norm{\Pi_\cF(\theta_t)-\theta_A}
\le L_A\sqrt{\E\norm{\Pi_\cF(\theta_t)-\theta_A}^2}=O(\sqrt t).
\]
Therefore $\E[f_A(\theta_t)-f_A(\theta_A)]=\tfrac12\Theta(t)+O(\sqrt t)=\Theta(t)$. Jensen's
inequality yields the upper bound $\E\norm{x_t}\le\sqrt{\E\norm{x_t}^2}=O(\sqrt t)$; the matching
lower bound is established in Remark~\ref{rem:rwlb}.
\end{proof}

\begin{remark}[Lower bound for the $\ell^2$ norm of the random walk]\label{rem:rwlb}
For any nonnegative random variable $X$, H\"older's inequality with exponents
$(\tfrac32,3)$ gives $\E[X^2]=\E[X^{2/3}X^{4/3}]\le\E[X]^{2/3}\,\E[X^4]^{1/3}$, hence
\[
\E[X]\ge\frac{\E[X^2]^{3/2}}{\sqrt{\E[X^4]}}.
\]
Applying this to $X=\norm{x_t}$: under a sub-Gaussian (or bounded-fourth-moment)
condition on the increments $Pg_t$, the Rosenthal-type bound
$\E[\norm{x_t}^4]=O(t^2)$ holds, and combined with $\E\norm{x_t}^2=\Theta(t)$ it yields
\[
\E\norm{x_t}\ge\frac{\Theta(t^{3/2})}{O(t)}=\Omega(\sqrt t).
\]
Together with Jensen's upper bound this gives $\E\norm{x_t}=\Theta(\sqrt t)$, as claimed
in the theorem.
\end{remark}

\begin{proposition}[No residual-pull schedule escapes the dilemma]\label{prop:schedule-free}
In the quadratic conflict (scalar, $\delta\neq0$), let
$\eta_t,\lambda_t\ge0$ be \emph{arbitrary} nonnegative schedules with $\sum_t\eta_t=\infty$.
Then no trajectory of
\[
x_{t+1}=(1-\lambda_t-\eta_t)x_t-\eta_t\delta
\]
can have both $x_t\to0$ and $x_t+\delta\to0$. Consequently there is no residual-pull schedule
achieving both vanishing forgetting and vanishing gradient.
\end{proposition}

\begin{proof}[Proof of Proposition \ref{prop:schedule-free}]
If $x_t$ is unbounded, forgetting $\tfrac12x_t^2$ is unbounded. If $x_t$ is bounded, take a
convergent subsequence $x_{t_k}\to x^\ast$. Along it $\tfrac12x_{t_k}^2\to\tfrac12(x^\ast)^2$
and $x_{t_k}+\delta\to x^\ast+\delta$; for both to vanish one needs $x^\ast=0$ and
$x^\ast=-\delta$, impossible for $\delta\neq0$. Hence at least one of forgetting or gradient
does not vanish.
\end{proof}

\subsection{Proofs}
\label{sec:proofs}
\subsubsection{Proofs in Section \ref{sec:stability-plasticity}}

\textbf{Theorem \ref{thm:possibility}}
To prove Theorem \ref{thm:possibility}, we need the following elementary recurrence lemma:

\begin{lemma}[Decaying contraction]\label{lem:decay}
Let $(u_t)_{t\ge1}$ be nonnegative with $u_1<\infty$ and
\begin{equation}\label{eq:decay-recurrence}
u_{t+1}\le(1-\lambda_t)^2 u_t+\eta_t^2\sigma^2,
\qquad
\lambda_t=\lambda_0 t^{-\alpha},\ \eta_t=\eta_0 t^{-1/2},
\end{equation}
with $0<\lambda_0\le1$, $\eta_0>0$, $\sigma^2\ge0$, and $0\le\alpha<1$. Then
\[
u_t=O(t^{\alpha-1}),
\qquad\text{hence}\qquad
\sqrt{u_t}=O\bigl(t^{-(1-\alpha)/2}\bigr).
\]
\end{lemma}

\begin{proof}
Since $0<\lambda_0 t^{-\alpha}\le1$ for all $t\ge1$, we have
$(1-\lambda_t)^2\le1-\lambda_t$. Let $v_t=t^{1-\alpha}u_t$. For $t$ large enough that
$\lambda_0 t^{-\alpha}\le\tfrac12$ and $(1+\tfrac1t)^{1-\alpha}\le2$,
\[
v_{t+1}=(t+1)^{1-\alpha}u_{t+1}
\le(t+1)^{1-\alpha}\bigl[(1-\lambda_t)u_t+\eta_t^2\sigma^2\bigr]
=\bigl(1+\tfrac1t\bigr)^{1-\alpha}(1-\lambda_t)\,v_t
+\eta_0^2\sigma^2(t+1)^{1-\alpha}t^{-1}.
\]
Now $\bigl(1+\tfrac1t\bigr)^{1-\alpha}=1+\tfrac{1-\alpha}{t}+O(t^{-2})$, so
\[
\bigl(1+\tfrac1t\bigr)^{1-\alpha}(1-\lambda_0 t^{-\alpha})
=1-\lambda_0 t^{-\alpha}+\tfrac{1-\alpha}{t}+O(t^{-\alpha-1})+O(t^{-2}).
\]
Because $\alpha<1$, we have $t^{-\alpha}\gg t^{-1}$, so for $t$ large the coefficient of
$v_t$ is at most $1-\tfrac{\lambda_0}{2}t^{-\alpha}$. Also
$\eta_0^2\sigma^2(t+1)^{1-\alpha}t^{-1}\le C_1 t^{-\alpha}$ for a constant $C_1$. Hence for
all large $t$,
\[
v_{t+1}\le\Bigl(1-\tfrac{\lambda_0}{2}t^{-\alpha}\Bigr)v_t+C_1 t^{-\alpha}.
\]
If $v_t\ge\tfrac{4C_1}{\lambda_0}$ then
$v_{t+1}\le v_t-\tfrac{\lambda_0}{2}t^{-\alpha}v_t+C_1t^{-\alpha}
\le v_t-\tfrac{\lambda_0}{2}t^{-\alpha}\cdot\tfrac{4C_1}{\lambda_0}+C_1t^{-\alpha}
=v_t-C_1t^{-\alpha}<v_t$. Thus $(v_t)$ decreases whenever it exceeds $\tfrac{4C_1}{\lambda_0}$,
and so $v_t\le\max\{v_{t_0},\tfrac{4C_1}{\lambda_0}\}$ for all $t\ge t_0$. Therefore
$v_t=O(1)$, i.e.\ $u_t=O(t^{\alpha-1})$.
\end{proof}

\begin{proof}[Proof of Theorem \ref{thm:possibility}]
Write \(r_t=r(\theta_t)\) and \(d_t=\norm{r_t}=\dist(\theta_t,\cF)\).

\emph{(i) Drift decay.} Because \(\Pi_\cF(\theta_t)\in\cF\),
\[
d_{t+1}=\dist(\theta_{t+1},\cF)
\le\norm{\theta_{t+1}-\Pi_\cF(\theta_t)}
=\norm{(1-\lambda_t)r_t-\eta_t g_t}.
\]
Squaring,
\[
d_{t+1}^2\le(1-\lambda_t)^2 d_t^2+\eta_t^2\norm{g_t}^2
-2(1-\lambda_t)\eta_t\,\ip{r_t}{g_t}.
\]
Taking conditional expectations and using Assumption~\ref{ass:oracle},
\[
\mathbb E[d_{t+1}^2\mid\cF_{t-1}]
\le(1-\lambda_t)^2d_t^2+\eta_t^2\sigma^2
-2(1-\lambda_t)\eta_t\,\ip{r_t}{\nabla f_C(\theta_t)}.
\]
By gradient-residual orthogonality \eqref{eq:mo},
\(\ip{r_t}{\nabla f_C(\theta_t)}=0\), so
\[
\mathbb E[d_{t+1}^2\mid\cF_{t-1}]
\le(1-\lambda_t)^2d_t^2+\eta_t^2\sigma^2.
\]
Put \(u_t:=\mathbb E[d_t^2]\). Iterating gives
\[
u_t\le u_1\prod_{s<t}(1-\lambda_s)^2
+\sum_{s<t}\eta_s^2\sigma^2
\prod_{r=s+1}^{t-1}(1-\lambda_r)^2,
\qquad u_1=d(\theta_1)^2.
\]
The second term is the solution of the recurrence with zero initial
condition, so Lemma~\ref{lem:decay} gives
\[
u_t\le u_1\prod_{s<t}(1-\lambda_s)^2+C\sigma^2t^{\alpha-1}.
\]
Since \(\sum_s\lambda_s=\infty\),
\[
\prod_{s<t}(1-\lambda_s)=O\!\bigl(t^{-(1-\alpha)/2}\bigr).
\]
Taking square roots yields
\[
\mathbb E[d(\theta_t)]
\le d(\theta_1)\prod_{s<t}(1-\lambda_s)
+C\sigma\,t^{-(1-\alpha)/2}.
\]

\emph{(ii) Forgetting.} Since \(f_A\) is flat on \(\cF\),
\[
f_A(\theta_t)-f_A(\theta_A)
=f_A(\theta_t)-f_A\bigl(\Pi_\cF(\theta_t)\bigr)
\le L_A d(\theta_t),
\]
and the same equality gives
\(\lvert f_A(\theta_t)-f_A(\theta_A)\rvert\le L_A d(\theta_t)\).
Therefore
\[
\mathbb E\bigl[(f_A(\theta_t)-f_A(\theta_A))_+\bigr]
\le L_A\,\mathbb E[d(\theta_t)],
\]
and (i) yields the displayed decay.

\emph{(iii) Convergence.} By \(L\)-smoothness,
\[
f_C(\theta_{t+1})\le f_C(\theta_t)
+\ip{\nabla f_C(\theta_t)}{\theta_{t+1}-\theta_t}
+\tfrac{L}{2}\norm{\theta_{t+1}-\theta_t}^2.
\]
From \eqref{eq:update},
\(\theta_{t+1}-\theta_t=-\eta_tg_t-\lambda_tr_t\), so
\[
\ip{\nabla f_C(\theta_t)}{\theta_{t+1}-\theta_t}
=-\eta_t\ip{\nabla f_C(\theta_t)}{g_t}
-\lambda_t\ip{\nabla f_C(\theta_t)}{r_t}
=-\eta_t\ip{\nabla f_C(\theta_t)}{g_t},
\]
the second term vanishing by \eqref{eq:mo}. Also,
\[
\norm{\theta_{t+1}-\theta_t}^2
=\eta_t^2\norm{g_t}^2
+2\eta_t\lambda_t\ip{g_t}{r_t}
+\lambda_t^2d_t^2.
\]
Taking conditional expectations and using
\[
\mathbb E[\ip{\nabla f_C(\theta_t)}{g_t}\mid\cF_{t-1}]
=\norm{\nabla f_C(\theta_t)}^2,\qquad
\mathbb E[\norm{g_t}^2\mid\cF_{t-1}]\le\sigma^2,
\]
\[
\mathbb E[\ip{g_t}{r_t}\mid\cF_{t-1}]
=\ip{\nabla f_C(\theta_t)}{r_t}=0,
\]
gives
\[
\mathbb E[f_C(\theta_{t+1})\mid\cF_{t-1}]
\le f_C(\theta_t)-\eta_t\norm{\nabla f_C(\theta_t)}^2
+\tfrac{L}{2}\eta_t^2\sigma^2
+\tfrac{L}{2}\lambda_t^2d_t^2.
\]
Taking full expectations and summing \(t=1,\dots,T\),
\[
\sum_{t=1}^T\eta_t\,\mathbb E\norm{\nabla f_C(\theta_t)}^2
\le f_C(\theta_1)-f_C^\star
+\tfrac{L\sigma^2}{2}\sum_{t=1}^T\eta_t^2
+\tfrac{L}{2}\sum_{t=1}^T\lambda_t^2\,\mathbb E[d_t^2].
\]
From (i), \(u_t\le u_1\prod_{s<t}(1-\lambda_s)^2+C\sigma^2t^{\alpha-1}\).
Using \(\lambda_t^2\le\lambda_t\le1\) together with the telescoping
estimate for the product term, and
\(\lambda_t^2t^{\alpha-1}\le Ct^{-1-\alpha}\), we obtain
\[
\sum_{t=1}^T\lambda_t^2\,\mathbb E[d_t^2]
=O\!\left(u_1+\sigma^2(1+\log T)\right).
\]
If \(\alpha>0\), the sum \(\sum_{t=1}^Tt^{-1-\alpha}\) is bounded; if
\(\alpha=0\), it is \(O(\log T)\). Also
\(\sum_{t=1}^T\eta_t^2=O(\log T)\) and
\[
\sum_{t=1}^T\eta_t
=\eta_0\sum_{t=1}^Tt^{-1/2}
\ge\eta_0\tfrac{T^{1/2}}{2}.
\]
Dividing by \(\sum_{t=1}^T\eta_t\),
\[
\frac{\sum_{t=1}^T\eta_t\,\mathbb E\norm{\nabla f_C(\theta_t)}^2}
{\sum_{t=1}^T\eta_t}
=O\!\left(
\frac{f_C(\theta_1)-f_C^\star+u_1+\sigma^2\log T}
{\eta_0\,T^{1/2}}
\right),
\]
which is the stated weighted-average bound. Since the weighted average
of the nonnegative sequence
\(\mathbb E\|\nabla f_C(\theta_t)\|^2\) tends to zero, its \(\liminf\)
is zero. For the best-iterate statement, note that if
\(f_C(\theta_1)-f_C^\star>0\), the \(u_1\) term in the weighted-average
bound is absorbed into the \(O(\cdot)\) constant. If
\(f_C(\theta_1)=f_C^\star\), then \(\theta_1\) is a global minimizer and
\(\nabla f_C(\theta_1)=0\), so
\(\min_{1\le t\le T}\mathbb E\|\nabla f_C(\theta_t)\|^2=0\).
Finally, since the weighted average of the nonnegative sequence
\(\mathbb E\|\nabla f_C(\theta_t)\|^2\) tends to zero, its
\(\liminf\) is zero.

\end{proof}

\textbf{Theorem \ref{thm:dilemma-general}}

Before proving Theorem \ref{thm:dilemma-general}, it is important to state the following:
\begin{lemma}[Supporting halfspace lower bound]\label{lem:supp-halfspace}
If $\cF\subseteq V$ is closed convex, $z=\Pi_\cF(x)$, and $n\in\cN_\cF(z)$ is a unit vector,
then for every $y\in V$,
\[
\dist(y,\cF)\;\ge\;\bigl(\ip{y-z}{n}\bigr)_+ .
\]
\end{lemma}
\begin{proof}
Since $n\in\cN_\cF(z)$, one has $\ip{w-z}{n}\le0$ for every $w\in\cF$, hence
$\cF\subseteq H:=\{w:\ip{w-z}{n}\le0\}$, and
$\dist(y,\cF)\ge\dist(y,H)=\bigl(\ip{y-z}{n}\bigr)_+$.
\end{proof}

\begin{lemma}[Asymptotic bias sum]\label{lem:biassum}
For $\lambda_t=\lambda_0 t^{-\alpha}$ with $0\le\alpha<1$ and $\eta_t=\eta_0 t^{-1/2}$,
\[
\sum_{s=1}^{t-1}\eta_s\prod_{r=s+1}^{t-1}(1-\lambda_r)
=\frac{\eta_0}{\lambda_0}\,t^{\alpha-1/2}\,(1+o(1)).
\]
\end{lemma}

\begin{proof}
If \(\alpha=0\), then \(\lambda_t=\lambda_0\) and
\[
\sum_{s=1}^{t-1}\eta_s
\prod_{r=s+1}^{t-1}(1-\lambda_r)
=\eta_0\sum_{u=0}^{t-2}
(t-1-u)^{-1/2}(1-\lambda_0)^u.
\]
If \(\lambda_0=1\), only the \(u=0\) term remains, giving
\(\eta_0(t-1)^{-1/2}=\eta_0t^{-1/2}(1+o(1))\).
If \(0<\lambda_0<1\), split the sum at \(u=\lfloor t/2\rfloor\).
On the main range,
\[
(t-1-u)^{-1/2}=t^{-1/2}(1+o(1))
\]
uniformly in \(u\), and hence
\[
\eta_0t^{-1/2}\sum_{u\ge0}(1-\lambda_0)^u(1+o(1))
=\frac{\eta_0}{\lambda_0}t^{-1/2}(1+o(1)).
\]
The remaining tail is bounded by
\(O\bigl((1-\lambda_0)^{t/2}\bigr)\) and is negligible. Thus
\[
\sum_{s=1}^{t-1}\eta_s
\prod_{r=s+1}^{t-1}(1-\lambda_r)
=\frac{\eta_0}{\lambda_0}t^{-1/2}(1+o(1)).
\]

Now suppose \(\alpha>0\). Fix \(\gamma\in(\alpha,1)\) and split the sum at
\(s=t-t^{\gamma}\).

\emph{Tail (\(s\le t-t^{\gamma}\)): negligible.} For such \(s\),
\[
\sum_{r=s+1}^{t-1}r^{-\alpha}
\ge\sum_{r=t-t^{\gamma}}^{t-1}r^{-\alpha}
\ge t^{\gamma}\cdot t^{-\alpha}=t^{\gamma-\alpha},
\]
hence
\[
\prod_{r=s+1}^{t-1}(1-\lambda_r)
\le e^{-\lambda_0 t^{\gamma-\alpha}}.
\]
Since \(\eta_s=\eta_0s^{-1/2}\le\eta_0\) and there are at most \(t\)
terms,
\[
\sum_{s\le t-t^{\gamma}}\eta_s
\prod_{r=s+1}^{t-1}(1-\lambda_r)
\le\eta_0\,t\,e^{-\lambda_0 t^{\gamma-\alpha}}
=o\bigl(t^{\alpha-1/2}\bigr).
\]

\emph{Main window (\(t-t^{\gamma}<s\le t-1\)).} Here
\(s=t(1+o(1))\), so uniformly
\(\eta_s=\eta_0t^{-1/2}(1+o(1))\). Since \(\lambda_t\to0\),
\(\log(1-x)=-x(1+o(1))\) as \(x\to0\), and
\[
\prod_{r=s+1}^{t-1}(1-\lambda_r)
=\exp\!\Bigl(-\lambda_0\sum_{r=s+1}^{t-1}r^{-\alpha}(1+o(1))\Bigr)
=\exp\!\Bigl(-\lambda_0\,t^{-\alpha}(t-s)(1+o(1))\Bigr),
\]
because \(r^{-\alpha}=t^{-\alpha}(1+o(1))\) uniformly for
\(r\in[t-t^{\gamma},t]\). Setting \(u=t-s\), the main contribution
equals
\[
\eta_0t^{-1/2}(1+o(1))
\sum_{u=1}^{t^{\gamma}}
\exp\!\Bigl(-\lambda_0\,t^{-\alpha}u(1+o(1))\Bigr).
\]
As \(t\to\infty\) the sum is asymptotic to
\[
\sum_{u\ge1}e^{-\lambda_0t^{-\alpha}u}
=\frac{1}{e^{\lambda_0t^{-\alpha}}-1}
=\frac{t^{\alpha}}{\lambda_0}(1+o(1)).
\]
Combining,
\[
\sum_{s=1}^{t-1}\eta_s\prod_{r=s+1}^{t-1}(1-\lambda_r)
=\eta_0t^{-1/2}\cdot\frac{t^{\alpha}}{\lambda_0}(1+o(1))
=\frac{\eta_0}{\lambda_0}t^{\alpha-1/2}(1+o(1)).
\]
\end{proof}

Now we state the proof of the theorem. 

\begin{proof}[Proof of Theorem \ref{thm:dilemma-general}]
Write $r_t=r(\theta_t)$, $z_t=\Pi_\cF(\theta_t)$, and $n_t=r_t/\norm{r_t}$ (well defined
because $r_t\neq0$). Since $n_t\in\cN_\cF(z_t)$ is a unit vector, Lemma~\ref{lem:supp-halfspace}
gives
\[
d_{t+1}=\dist(\theta_{t+1},\cF)
\ge\bigl(\ip{\theta_{t+1}-z_t}{n_t}\bigr)_+
=\bigl((1-\lambda_t)d_t-\eta_t\ip{g_t}{n_t}\bigr)_+ ,
\]
because $\theta_{t+1}-z_t=(1-\lambda_t)r_t-\eta_tg_t$ and $\ip{r_t}{n_t}=d_t$. Taking
conditional expectations and using Jensen's inequality for the convex map $(\cdot)_+$, together
with $\E[g_t\mid\cF_{t-1}]=\nabla f_C(\theta_t)$ and the $\cF_{t-1}$-measurability of $d_t$
and $n_t$,
\[
\E[d_{t+1}\mid\cF_{t-1}]
\ge\bigl((1-\lambda_t)d_t-\eta_t\ip{\nabla f_C(\theta_t)}{n_t}\bigr)_+ .
\]
By \eqref{eq:interference-general}, $\ip{\nabla f_C(\theta_t)}{n_t}\le-\varepsilon$, so
$(1-\lambda_t)d_t-\eta_t\ip{\nabla f_C(\theta_t)}{n_t}\ge(1-\lambda_t)d_t+\eta_t\varepsilon
\ge\eta_t\varepsilon>0$, and the positive part equals the quantity itself:
\[
\E[d_{t+1}\mid\cF_{t-1}]\ge(1-\lambda_t)d_t+\eta_t\varepsilon .
\]
Taking full expectations and iterating,
\[
\E[d_t]\ge d_1\prod_{s=1}^{t-1}(1-\lambda_s)
+\varepsilon\sum_{s=1}^{t-1}\eta_s\prod_{r=s+1}^{t-1}(1-\lambda_r).
\]
The first term tends to $0$ because $\sum_s\lambda_s=\lambda_0\sum_s s^{-\alpha}=\infty$, and
Lemma~\ref{lem:biassum} gives
$\sum_{s=1}^{t-1}\eta_s\prod_{r=s+1}^{t-1}(1-\lambda_r)=\tfrac{\eta_0}{\lambda_0}t^{\alpha-1/2}(1+o(1))$,
yielding \eqref{eq:stability-floor-general}. The forgetting lower bound follows from
$\E[d_t^2]\ge(\E[d_t])^2$. Finally
$\norm{\nabla f_C(\theta_t)}\ge\lvert\ip{\nabla f_C(\theta_t)}{n_t}\rvert\ge\varepsilon$ by
Cauchy--Schwarz and \eqref{eq:interference-general}, giving the plasticity floor.
\end{proof}

\textbf{Proposition \ref{prop:no-supercritical-normal}}

\begin{proof}[Proof of proposition \ref{prop:no-supercritical-normal}]
Put \(\rho_t:=\lambda_t/\eta_t
=(\lambda_0/\eta_0)t^{1/2-\alpha}\). For \(\alpha>1/2\),
\(\rho_{t+1}\le\rho_t\) and \(\rho_t\le\rho_1\). Define
\[
\Phi_t(\theta)=f_C(\theta)+\frac{\rho_t}{2}d(\theta)^2.
\]
Then \(\nabla\Phi_t=\nabla f_C+\rho_t r\) is
\((L+\rho_1)\)-Lipschitz because \(\nabla f_C\) is \(L\)-Lipschitz and
\(r=\nabla(\frac12d^2)\) is \(1\)-Lipschitz.

Write \(g_t=\nabla f_C(\theta_t)+\xi_t\). Then
\[
\theta_{t+1}=\theta_t-\eta_t\nabla\Phi_t(\theta_t)-\eta_t\xi_t,
\]
with \(\mathbb E[\xi_t\mid\cF_{t-1}]=0\) and
\(\mathbb E[\|\xi_t\|^2\mid\cF_{t-1}]\le\sigma^2\). By smoothness,
\[
\mathbb E[\Phi_t(\theta_{t+1})\mid\cF_{t-1}]
\le \Phi_t(\theta_t)-\eta_t\|\nabla\Phi_t(\theta_t)\|^2
+\frac{L+\rho_t}{2}\eta_t^2
\bigl(\sigma^2+\|\nabla\Phi_t(\theta_t)\|^2\bigr).
\]
For all sufficiently large \(t\),
\(\eta_t\le2/(L+\rho_1)\), so
\[
\mathbb E[\Phi_t(\theta_{t+1})\mid\cF_{t-1}]
\le \Phi_t(\theta_t)+C\eta_t^2
\]
for some \(C>0\). Since \(\rho_{t+1}\le\rho_t\),
\(\Phi_{t+1}(\theta_{t+1})\le\Phi_t(\theta_{t+1})\), and hence
\[
\mathbb E\Phi_t(\theta_t)
\le \mathbb E\Phi_1(\theta_1)
+C\sum_{s<t}\eta_s^2
=O(\log t).
\]
On the other hand, because \(f_C\ge f_C^\star\),
\[
\mathbb E\Phi_t(\theta_t)
\ge f_C^\star+\frac{\rho_t}{2}\mathbb E[d(\theta_t)^2]
\ge f_C^\star+\frac{\rho_t}{2}
\bigl(\mathbb E[d(\theta_t)]\bigr)^2.
\]
By the normal-interference floor,
\(\mathbb E[d(\theta_t)]\ge c\,t^{\alpha-1/2}\) for some \(c>0\), so
\[
\mathbb E\Phi_t(\theta_t)-f_C^\star
\ge c' t^{\alpha-1/2}\longrightarrow\infty,
\]
contradicting the \(O(\log t)\) upper bound. Hence such a trajectory
cannot exist.
\end{proof}

\textbf{Theorem \ref{thm:dilemma-approx}}

\begin{proof}[Proof of Theorem \ref{thm:dilemma-approx}]
With $\cF=\{\theta_1=0\}\subseteq\R^d$ one has $\Pi_\cF(\theta)=(0,\theta_2,\dots,\theta_d)$,
$r(\theta)=(\theta_1,0,\dots,0)$, and, for $\theta_1>0$, $n_t=e_1$. For
$f_C(\theta)=-\varepsilon\theta_1+\tfrac12(\theta_2^2+\cdots+\theta_d^2)$ we have
$\nabla f_C=(-\varepsilon,\theta_2,\dots,\theta_d)$, whence
$\ip{\nabla f_C}{n_t}=-\varepsilon$ and \eqref{eq:approx-mo-cond} holds with equality
$\lvert\ip{\nabla f_C}{n_t}\rvert=\varepsilon\le\varepsilon'$. The normal coordinate evolves as
\[
\theta_{1,t+1}=(1-\lambda_t)\,\theta_{1,t}+\eta_t\,\varepsilon,
\]
so Lemma~\ref{lem:biassum} gives $\theta_{1,t}=\tfrac{\varepsilon\eta_0}{\lambda_0}t^{\alpha-1/2}(1+o(1))$;
the tangential coordinates obey $\theta_{j,t+1}=(1-\eta_t)\theta_{j,t}\to0$, hence
$\norm{\nabla f_C(\theta_t)}^2=\varepsilon^2+\sum_{j\ge2}\theta_{j,t}^2\to\varepsilon^2$.
\end{proof}

\textbf{Proposition \ref{prop:schedule-free} and Theorem \ref{thm:quadratic-conflict}}

Before proving either of these, we need the following lemmas.

\begin{lemma}[Slowly varying contraction]\label{lem:slowvar}
Let $(a_t)_{t\ge t_0}$ and $(b_t)_{t\ge t_0}$ be positive sequences with
$0<a_t\le\tfrac12$, $\sum_{t\ge t_0}a_t=\infty$, and suppose the ratio
$c_t^\ast:=b_t/a_t$ converges to some $c\in[0,\infty)$ and is eventually monotone. If a real
sequence $(c_t)_{t\ge t_0}$ satisfies $c_{t+1}=(1-a_t)c_t+b_t$, then $c_t\to c$.
\end{lemma}

\begin{proof}
Set $e_t=c_t-c_t^\ast$. Then
\[
c_{t+1}-c_t^\ast=(1-a_t)c_t+b_t-c_t^\ast
=(1-a_t)(c_t-c_t^\ast)+b_t-a_tc_t^\ast=(1-a_t)e_t,
\]
because $a_t c_t^\ast=b_t$. Hence
\[
e_{t+1}=c_{t+1}-c_{t+1}^\ast=(1-a_t)e_t+(c_t^\ast-c_{t+1}^\ast).
\]
Unrolling,
\[
e_t=e_{t_0}\prod_{s=t_0}^{t-1}(1-a_s)+\sum_{s=t_0}^{t-1}(c_s^\ast-c_{s+1}^\ast)\prod_{r=s+1}^{t-1}(1-a_r).
\]
The first term tends to $0$ because $\sum_s a_s=\infty$. Since $c_t^\ast$ is eventually
monotone and converges to $c$, its total variation is finite:
$\sum_{s\ge t_0}\lvert c_s^\ast-c_{s+1}^\ast\rvert=\lvert c_{t_0}^\ast-c\rvert<\infty$. Given
$\epsilon>0$, choose $S$ with $\sum_{s\ge S}\lvert c_s^\ast-c_{s+1}^\ast\rvert<\epsilon$. Then
\[
\Bigl\lvert\sum_{s\ge S}(c_s^\ast-c_{s+1}^\ast)\prod_{r=s+1}^{t-1}(1-a_r)\Bigr\rvert
\le\sum_{s\ge S}\lvert c_s^\ast-c_{s+1}^\ast\rvert<\epsilon,
\]
while, for the finitely many $s<S$, each $\prod_{r=s+1}^{t-1}(1-a_r)\to0$ as $t\to\infty$,
so that part vanishes. Hence $\limsup_{t}\lvert e_t\rvert\le\epsilon$; since $\epsilon$ is
arbitrary, $e_t\to0$, and $c_t=c_t^\ast+e_t\to c$.
\end{proof}

Hence we may now prove the theorem.

With this, we may now provide the proof of Theorem \ref{thm:quadratic-conflict}.

\begin{proof}[Proof of Theorem \ref{thm:quadratic-conflict}]
The two recurrences follow by projecting
\[
\theta_{t+1}-\theta_A
=\theta_t-\theta_A-\eta_t(\theta_t-\theta_C^\star)
-\lambda_tP(\theta_t-\theta_A)
\]
onto \(\operatorname{im}P\) and its orthogonal complement.

Put \(a_t:=\lambda_t+\eta_t\) and \(u:=v/\|v\|\), and let
\[
\xi_t:=\langle x_t,u\rangle,\qquad
c_t:=-\frac{\xi_t}{\|v\|}.
\]
Then
\[
\xi_{t+1}=(1-a_t)\xi_t-\eta_t\|v\|,
\qquad
c_{t+1}=(1-a_t)c_t+\eta_t.
\]
Define
\[
c_t^\ast:=\frac{\eta_t}{a_t}
=\frac{1}{1+\frac{\lambda_0}{\eta_0}t^{1/2-\alpha}}.
\]
Thus
\[
c_t^\ast\longrightarrow
\begin{cases}
0,&\alpha<\tfrac12,\\[2pt]
\dfrac{\eta_0}{\lambda_0+\eta_0},&\alpha=\tfrac12,\\[4pt]
1,&\alpha>\tfrac12,
\end{cases}
\]
and \(c_t^\ast\) is eventually monotone.

If \(\alpha>0\), then \(a_t\to0\), so \(0<a_t\le1/2\) for all sufficiently
large \(t\). After discarding finitely many terms,
Lemma~\ref{lem:slowvar} gives \(c_t\to c_\infty\), with \(c_\infty\) equal
to the above limit.

If \(\alpha=0\), then \(a_t=\lambda_0+\eta_t\to\lambda_0\). When
\(\lambda_0<1\), eventually \(|1-a_t|\le q<1\) for some \(q\), and the
recursion gives \(c_t\to0\) because \(\eta_t\to0\). When \(\lambda_0=1\),
\[
|c_{t+1}|\le\eta_t|c_t|+\eta_t.
\]
For every \(\varepsilon>0\), eventually \(\eta_t\le\varepsilon\), and
then \(\limsup_t|c_t|\le\varepsilon/(1-\varepsilon)\). Hence
\(c_t\to0\). In both cases \(c_\infty=0\).

It remains to control the component of \(x_t\) orthogonal to \(v\). Put
\[
x_t^\perp:=x_t-\xi_tu.
\]
Since \(v\) is parallel to \(u\),
\[
x_{t+1}^\perp=(1-a_t)x_t^\perp.
\]
We have
\[
\prod_{s<t}(1-a_s)\longrightarrow0.
\]
Indeed, for \(\alpha>0\) this follows from \(a_s\to0\),
\(\sum_s a_s=\infty\), and
\((1-a_s)^2\le1-a_s^2\); for \(\alpha=0\) and \(\lambda_0<1\), from
eventual \(|1-a_s|<1\); and for \(\alpha=0,\lambda_0=1\), from
\(|1-a_s|=\eta_s\) and \(\eta_s\to0\). Hence \(x_t^\perp\to0\).
Also
\[
\prod_{s<t}(1-\eta_s)\longrightarrow0,
\]
so \(y_{t+1}=(1-\eta_t)y_t\) gives \(y_t\to0\).

Therefore
\[
x_t=-\frac{\xi_t}{\|v\|}v+x_t^\perp
=-c_tv+x_t^\perp
\longrightarrow-c_\infty v,
\]
and
\[
\nabla f_C(\theta_t)=x_t+v+y_t
\longrightarrow(1-c_\infty)v.
\]
This yields the desired limits.

For \(\alpha<1/2\), \(\nabla f_C(\theta_t)\to v\neq0\), so
\[
\liminf_{t\to\infty}\|\nabla f_C(\theta_t)\|^2=\|v\|^2>0,
\]
and the plasticity objective fails. For \(\alpha>1/2\),
\(f_A(\theta_t)-f_A(\theta_A)\to\frac12\|v\|^2>0\), so the stability
objective fails. For \(\alpha=1/2\), both limits are nonzero. Hence for
every \(\alpha\in[0,1)\), the two objectives cannot both be attained.
\end{proof}

\subsubsection{Proofs in Section \ref{sec:stability-plasticity} (tangential part)}
\textbf{Theorem \ref{thm:nonflat}}
We need to state this lemma first.
\begin{lemma}[The regularizer is purely normal]\label{lem:normal-only}
For the update \eqref{eq:update}, the projected iterate satisfies
\[
\norm{\Pi_\cF(\theta_{t+1})-\Pi_\cF(\theta_t)}\;\le\;\eta_t\norm{g_t},
\]
so the tangential drift is \emph{not} contracted by the regularizer; it only accumulates the
current-task gradient:
\[
\delta_\cF(\theta_t,\theta_A)\;\le\;\delta_\cF(\theta_1,\theta_A)+\sum_{s=1}^{t-1}\eta_s\norm{g_s}.
\]
\end{lemma}

\begin{proof}
Let $\theta_t'=\theta_t-\lambda_t r(\theta_t)$. Since $r(\theta_t)\in\cN_\cF(\Pi_\cF(\theta_t))$
and $\lambda_t\le1$, we have $\Pi_\cF(\theta_t')=\Pi_\cF(\theta_t)$ (moving along the normal
cone keeps the projection fixed). Then $\theta_{t+1}=\theta_t'-\eta_tg_t$, and nonexpansiveness
of $\Pi_\cF$ gives
$\norm{\Pi_\cF(\theta_{t+1})-\Pi_\cF(\theta_t)}
=\norm{\Pi_\cF(\theta_t'-\eta_tg_t)-\Pi_\cF(\theta_t')}\le\eta_t\norm{g_t}$.
Unrolling by the triangle inequality yields the displayed bound.
\end{proof}

\begin{proof}[Proof of Theorem \ref{thm:nonflat}]
The first inequality is Lemma~\ref{lem:nonflat-decomp}. The bound on $\E[d(\theta_t)]$ is
Theorem~\ref{thm:possibility}\textup{(i)}: $\E[d(\theta_t)]\le\sqrt{\E[d(\theta_t)^2]}
=O(\sigma t^{-(1-\alpha)/2})$. The bound on $\E[\delta_\cF(\theta_t,\theta_A)]$ is
Lemma~\ref{lem:normal-only} with $\E\norm{g_s}\le\sigma$ and
$\sum_{s<t}\eta_s=\Theta(\sqrt t)$. The limit statement follows by the triangle inequality:
\[
\E\bigl[f_A(\theta_t)-f_A(\theta_A)\bigr]
\le L_A\E[d(\theta_t)]
+L_A\Bigl(\E[\delta_\cF(\theta_t,\theta_C^\cF)]+\delta_\cF(\theta_C^\cF,\theta_A)\Bigr)
\;\longrightarrow\;L_A\,\delta_\cF(\theta_C^\cF,\theta_A).
\]
\end{proof}

\textbf{Theorem \ref{thm:nonflat-dilemma}}

\begin{proof}[Proof of Theorem \ref{thm:nonflat-dilemma}]
\emph{(i)} This is Theorem~\ref{thm:dilemma-general}(a). The
normal-forgetting floor follows by taking expectations in
\[
f_A(\theta_t)-f_A(\Pi_\cF(\theta_t))
\ge c_{\mathrm n}d(\theta_t).
\]

\emph{(ii)} Write \(z_t=\Pi_\cF(\theta_t)\). If
\(z_t\to z_\infty\) in \(L^1\), then
\[
\mathbb E\bigl[f_A(z_t)-f_A(z_\infty)\bigr]
\le L_A\mathbb E\|z_t-z_\infty\|\longrightarrow0,
\]
and hence
\[
\mathbb E\bigl[f_A(z_t)-f_A(\theta_A)\bigr]
\longrightarrow f_A(z_\infty)-f_A(\theta_A).
\]
The strong-convexity estimate is the standard quadratic lower bound at
the minimizer.

\emph{(iii)} Cauchy--Schwarz and normal interference give
\[
\|\nabla f_C(\theta_t)\|
\ge\bigl|\langle\nabla f_C(\theta_t),n_t\rangle\bigr|
\ge\varepsilon,
\]
so the stated minimum is at least \(\varepsilon\).

Finally, the pointwise gradient floor implies that the plasticity
objective in Definition~\ref{def:dilemma} fails for every
\(\alpha\in[0,1)\). Therefore the two tail-window objectives cannot both
be attained.
\end{proof}

\textbf{Theorem \ref{thm:approx-flat-possibility} and Corollary \ref{cor:approx-flat-limit}}
\begin{proof}[Proof of Theorem \ref{thm:approx-flat-possibility}]
The first inequality is Proposition~\ref{prop:sharp-decomp}. The normal term is
Theorem~\ref{thm:possibility}\textup{(i)}:
$\E[d(\theta_t)]\le\sqrt{\E[d(\theta_t)^2]}=O(\sigma t^{-(1-\alpha)/2})$. The tangential term
is Lemma~\ref{lem:normal-only} together with
$\E\norm{g_s}\le\sqrt{\E\norm{g_s}^2}\le\sigma$:
\[
\E[\delta_\cF(\theta_t,\theta_A)]
\le\delta_\cF(\theta_1,\theta_A)+\sum_{s<t}\eta_s\E\norm{g_s}
\le\delta_\cF(\theta_1,\theta_A)+\sigma\sum_{s<t}\eta_s .
\]
\end{proof}

\begin{proof}[Proof of Corollary \ref{cor:approx-flat-limit}]
By Proposition~\ref{prop:sharp-decomp} and the triangle inequality,
\[
\E\bigl[f_A(\theta_t)-f_A(\theta_A)\bigr]
\;\le\;L_A\,\E[d(\theta_t)]
+L_A^\mathcal{F}\Bigl(\E[\delta_\cF(\theta_t,\theta_C^\cF)]+\delta_\cF(\theta_C^\cF,\theta_A)\Bigr)
\;\longrightarrow\;L_A^\mathcal{F}\,\delta_\cF(\theta_C^\cF,\theta_A),
\]
since $\E[d(\theta_t)]\to0$ (Theorem~\ref{thm:possibility}\textup{(i)}) and
$\E[\delta_\cF(\theta_t,\theta_C^\cF)]\to0$ by hypothesis.
\end{proof}

\textbf{Theorem \ref{thm:approx-flat-impossibility}}
We need the following lemma for this theorem.

\begin{lemma}[Tangential convergence; affine anchor, pullback current task]\label{lem:tangential-convergence}
Let \(\cF=\theta_A+\cK\) be an affine subspace, and let
\(f_C=\varphi\circ\Pi_\cF\) with \(\varphi=f_C|_\cF\) being
\(L\)-smooth and \(\mu_C\)-strongly convex (\(\mu_C>0\)) with minimizer
\(\theta_C^\cF=\operatorname*{arg\,min}_{y\in\cF}f_C(y)\). Suppose the
oracle is deterministic (\(g_t=\nabla f_C(\theta_t)\)), and suppose
\(\eta_t\to0\), \(\sum_t\eta_t=\infty\), and
\(\eta_t\le2/(\mu_C+L)\) for all sufficiently large \(t\). Then the
projected iterates satisfy the exact recursion
\[
\Pi_\cF(\theta_{t+1})
=\Pi_\cF(\theta_t)-\eta_t\nabla f_C(\Pi_\cF(\theta_t)),
\]
which is independent of \(\lambda_t\) and of the residual. Moreover, if
\(t_0\ge1\) is such that
\(\eta_t\le2/(\mu_C+L)\) for all \(t\ge t_0\), then for every \(t>t_0\),
\[
\delta_\cF(\theta_t,\theta_C^\cF)
\le\delta_\cF(\theta_{t_0},\theta_C^\cF)
\prod_{s=t_0}^{t-1}
\left(1-\frac{\mu_C\eta_s}{2}\right)
\longrightarrow0.
\]
\end{lemma}

\begin{proof}
For affine \(\cF\), \(\Pi_\cF(\theta)=\theta_A+P_\cK(\theta-\theta_A)\),
so \(r(\theta)=P_{\cK^\perp}(\theta-\theta_A)\in\cK^\perp\). For
\(f_C=\varphi\circ\Pi_\cF\),
\[
\nabla f_C(\theta)
=P_\cK\nabla\varphi(\Pi_\cF(\theta))\in\cK.
\]
Writing \(z_t=\Pi_\cF(\theta_t)\),
\[
z_{t+1}
=\Pi_\cF\bigl(z_t+r(\theta_t)-\eta_t\nabla f_C(\theta_t)
-\lambda_t r(\theta_t)\bigr)
=z_t-\eta_t\nabla f_C(\theta_t)
=z_t-\eta_t\nabla\varphi(z_t),
\]
because \((1-\lambda_t)r(\theta_t)\in\cK^\perp\) is removed by the
projection. Thus \(z_t\) performs exact gradient descent on the
\(\mu_C\)-strongly convex \(L\)-smooth function \(\varphi\).

For \(t\ge t_0\), the step condition \(\eta_t\le2/(L+\mu_C)\) gives the
standard contraction
\[
\|z_{t+1}-\theta_C^\cF\|
\le\left(1-\mu_C\eta_t\right)\|z_t-\theta_C^\cF\|
\le\left(1-\frac{\mu_C\eta_t}{2}\right)
\|z_t-\theta_C^\cF\|.
\]
Iterating gives the displayed product. Its factors are positive under the
step condition and strictly less than \(1\), and
\(\sum_t\eta_t=\infty\), so the product tends to \(0\).
\end{proof}

\begin{proof}[Proof of Theorem \ref{thm:approx-flat-impossibility}]
For a hyperplane $\cF$ one has $\Pi_\cF(\theta)=\theta-\ip{n}{\theta-\theta_A}n$, hence
$r(\theta)=\ip{n}{\theta-\theta_A}n$ and $d(\theta)=\lvert\ip{n}{\theta-\theta_A}\rvert$. Define
\[
f_A(\theta)=\tfrac12\ip{n}{\theta-\theta_A}^2+\mu\,\ip{u}{\theta-\theta_A},
\qquad
f_C(\theta)=\tfrac12\bigl(\ip{u}{\theta-\theta_A}-\delta_{\mathrm{tang}}\bigr)^2 .
\]
For $x,y\in\cF$,
$\lvert f_A(x)-f_A(y)\rvert=\mu\lvert\ip{u}{x-y}\rvert\le\mu\norm{x-y}$, with equality when
$x-y$ is a positive multiple of $u$; hence the tangential Lipschitz constant of $f_A$ on
$\cF$ is exactly $\mu$ (Definition~\ref{def:approx-flat}), i.e.\ $f_A$ is $\mu$-approximately
flat. Moreover
$\nabla f_C(\theta)=\bigl(\ip{u}{\theta-\theta_A}-\delta_{\mathrm{tang}}\bigr)u\perp n$ while
$r(\theta)\parallel n$, so $\ip{\nabla f_C(\theta)}{r(\theta)}=0$ for every $\theta$:
gradient-residual orthogonality \eqref{eq:mo} holds. Writing
$x_t=\ip{n}{\theta_t-\theta_A}$ and $y_t=\ip{u}{\theta_t-\theta_A}$, the update decouples:
$x_{t+1}=(1-\lambda_t)x_t$ and $y_{t+1}=y_t-\eta_t(y_t-\delta_{\mathrm{tang}})$. Since
$\sum_t\lambda_t=\infty$, $x_t=x_1\prod_{s<t}(1-\lambda_s)\to0$, so
$d(\theta_t)=\lvert x_t\rvert\to0$. Since $\sum_t\eta_t=\infty$ and $\eta_t\to0$,
$y_t=\delta_{\mathrm{tang}}+(y_1-\delta_{\mathrm{tang}})\prod_{s<t}(1-\eta_s)
\to\delta_{\mathrm{tang}}$, so
$\delta_\cF(\theta_t,\theta_A)=\norm{\Pi_\cF(\theta_t)-\theta_A}=\lvert y_t\rvert
\to\delta_{\mathrm{tang}}$. Finally
$f_A(\theta_t)-f_A(\theta_A)=\tfrac12x_t^2+\mu y_t\to\mu\delta_{\mathrm{tang}}$.
\end{proof}

\textbf{Theorem \ref{thm:approx-flat-dilemma}}
\begin{proof}[Proof of Theorem \ref{thm:approx-flat-dilemma}]
Take
\[
f_A(\theta)=\tfrac12\ip{n}{\theta-\theta_A}^2+L_A^\mathcal{F}\ip{u}{\theta-\theta_A},
\qquad
f_C(\theta)=-\varepsilon\,\ip{n}{\theta-\theta_A}
+\tfrac12\bigl(\ip{u}{\theta-\theta_A}-\delta_{\mathrm{tang}}\bigr)^2 .
\]
The tangential Lipschitz constant of $f_A$ on $\cF$ is exactly $L_A^\mathcal{F}$ (as in the proof of
Theorem~\ref{thm:approx-flat-impossibility}). Writing
$x_t=\ip{n}{\theta_t-\theta_A}$ and $y_t=\ip{u}{\theta_t-\theta_A}$, the recursion
$x_{t+1}=(1-\lambda_t)x_t+\eta_t\varepsilon$ gives $x_t>0$ for all $t\ge2$, so the outward
unit normal is $n_t=n$, and $\ip{\nabla f_C(\theta_t)}{n_t}=-\varepsilon$: the interference
condition \eqref{eq:interference-general} holds with equality for all $t\ge2$. The coordinates
decouple:
\[
x_{t+1}=(1-\lambda_t)x_t+\eta_t\varepsilon,
\qquad
y_{t+1}=y_t-\eta_t(y_t-\delta_{\mathrm{tang}}).
\]
By Lemma~\ref{lem:biassum} (with $x_1\prod_{s<t}(1-\lambda_s)\to0$ because
$\sum_t\lambda_t=\infty$),
$x_t=\tfrac{\varepsilon\eta_0}{\lambda_0}t^{\alpha-1/2}(1+o(1))$; and
$y_t=\delta_{\mathrm{tang}}+(y_1-\delta_{\mathrm{tang}})\prod_{s<t}(1-\eta_s)
\to\delta_{\mathrm{tang}}$ because $\sum_t\eta_t=\infty$ and $\eta_t\to0$. Hence
\[
f_A(\theta_t)-f_A(\theta_A)
=\tfrac12x_t^2+L_A^\mathcal{F} y_t
=\frac12\Bigl(\frac{\varepsilon\eta_0}{\lambda_0}\Bigr)^2 t^{2\alpha-1}(1+o(1))
+L_A^\mathcal{F}\delta_{\mathrm{tang}}(1+o(1)).
\]
\end{proof}

\end{document}